\documentclass[11pt]{article}
\usepackage[T1]{fontenc}
\usepackage[utf8]{inputenc}
\usepackage{lmodern}
\usepackage[margin=1in]{geometry}
\usepackage[nopatch=footnote]{microtype}
\usepackage{amsmath,amssymb,amsthm,mathtools}
\usepackage{booktabs,tabularx,array}
\usepackage{graphicx}
\usepackage{float}
\usepackage[authoryear,round,sort]{natbib}
\usepackage{enumitem}
\usepackage{xurl}
\usepackage[colorlinks=true,linkcolor=blue,citecolor=blue,urlcolor=blue]{hyperref}
\usepackage{cleveref}
\usepackage{bookmark}
\usepackage{setspace}
\setlist{nosep,leftmargin=*}
\numberwithin{equation}{section}

\usepackage{etoc}

\newtheoremstyle{readable}{8pt}{8pt}{\normalfont}{}{\bfseries}{.}{0.5em}{}
\theoremstyle{readable}
\newtheorem{theorem}{Theorem}[section]

\newtheorem{corollary}[theorem]{Corollary}
\newtheorem{lemma}[theorem]{Lemma}
\newtheorem{definition}[theorem]{Definition}

\newcounter{remark}

\crefname{remark}{remark}{remarks}
\Crefname{remark}{Remark}{Remarks}
\crefformat{remark}{#2remark#3}
\Crefformat{remark}{#2Remark#3}

\newenvironment{remark}
{\refstepcounter{remark}\par\medskip\noindent\textbf{Remark.}\ }
{\par\medskip}

\newcounter{assumption}
\crefname{assumption}{assumption}{assumptions}
\Crefname{assumption}{Assumption}{Assumptions}
\crefname{remark}{remark}{remarks}
\Crefname{remark}{Remark}{Remarks}

\newcommand{\assumptionlabel}[2]{%
  \begingroup
  \renewcommand{\theassumption}{#1}%
  \refstepcounter{assumption}%
  \label{#2}%
  \endgroup}

\newcommand{\E}{\mathbb E}

\newcommand{\Var}{\operatorname{Var}}
\newcommand{\Cov}{\operatorname{Cov}}
\newcommand{\Lip}{\operatorname{Lip}}
\newcommand{\TV}{\operatorname{TV}}

\newcommand{\manuscriptfigure}[2][]{%
  \IfFileExists{#2}{\includegraphics[#1]{#2}}{%
    \fbox{\parbox[c][1.05in][c]{0.90\linewidth}{\centering
      Figure file not supplied with this revision\\[0.4em]
      \texttt{\detokenize{#2}}}}}}

\title{Semiparametric Regression with Synthetic Data: \\When Does Distributional Accuracy Suffice?}
\author{Kevin Wang, Fei Zou, Baiming Zou\footnote{bzou@email.unc.edu, $^\dagger$didongli@unc.edu}, Didong Li$^\dagger$\\
Department of Biostatistics, University of North Carolina at Chapel Hill}
\date{}
\begin{document}
\maketitle

\begin{abstract}
Generative models are increasingly used to produce synthetic data that closely resemble real data, expanding opportunities for data sharing and scientific analysis. One prominent application is digital twins: synthetic versions of individuals or datasets designed to preserve important features of the original data while reducing barriers to access. Despite theoretical advances in understanding how well generative models approximate the underlying data distribution, it remains unclear whether this accuracy carries over to downstream statistical analyses. We study this question in a common semiparametric setting. We show that a learned distribution can become arbitrarily close to the true distribution under commonly used metrics while the downstream estimate remains inconsistent. We identify the additional structure needed to avoid this failure and derive sharp rates linking distributional error to downstream estimation error. We provide three remedies: (i) preserving the relevant relationships during generation, (ii) calibrating synthetic data using information from the real data, or (iii) restricting the downstream analysis. The third remedy changes only how the released synthetic data are analyzed, without requiring any change to the upstream generator or synthetic data. Extensive simulations and real data applications support the theoretical results and the three remedies.

\end{abstract}


{\singlespacing
\tableofcontents
}
\section{Introduction}\label{sec:intro}

Generative models have become increasingly capable and are now applied across a wide range of biomedical tasks, including clinical decision support, research design, and synthetic data generation \citep{teo2025generative}. In particular, synthetic medical data are already being generated from electronic health records, clinical trials, population-health data, and medical images, often to enable research when the original patient-level data cannot be readily shared \citep{yoon2023ehr,theodorou2023synthesize,thangaraj2026novel,mwigereri2025synthetic,dumont2021overcoming}. A prominent example is the growing use of digital twins, in which synthetic versions of patients or clinical datasets are constructed from real data for data sharing and downstream scientific analysis \citep{marino2025medical,jean2024unlocking,thangaraj2026novel}. Thus, the use of synthetic observations as substitutes for real observations in downstream analysis is no longer hypothetical, but is an explicit goal of current biomedical data-sharing pipelines \citep{beaulieu2019privacy,marino2025medical,theodorou2023synthesize}.

These applications make downstream analysis of synthetic data a real practical concern. When digital twins are released in place of confidential patient-level data, researchers may use them much as they would use the original data: to estimate associations, treatment effects, regression coefficients, and other scientific quantities \citep{beaulieu2019privacy,marino2025medical,thangaraj2026novel,theodorou2023synthesize}. A natural way to judge the quality of such a release is by how closely the synthetic distribution matches the real distribution. This makes the relationship between distributional accuracy and downstream statistical accuracy central to the usefulness of synthetic data for scientific research and discovery.

A large and growing theoretical literature studies how well generative models learn the distributions underlying their training data. This literature provides rigorous guarantees that learned laws approach their population targets as the amount of training data increases, including for Generative Adversarial Networks (GANs), variational autoencoders (VAEs), and diffusion models \citep{liang2021well,mbacke2023statistical,oko2023,stephanovitch2024wasserstein}. Depending on the method and assumptions, convergence may be measured in total variation ($\TV$), a Wasserstein-$p$ distance ($W_p$), maximum mean discrepancy (MMD), Jensen--Shannon divergence, or other integral probability metrics, often with explicit finite-sample or minimax rates \citep{liu2022optimal,huang2022error,oko2023,puchkin2024rates}. Much less is known, however, about what these distributional guarantees imply for the quantities researchers estimate from the synthetic data. If a learned law is increasingly close to the real law, does it also preserve the particular relationships that determine downstream statistical quantities? More generally, when does distributional accuracy translate into accurate downstream statistical analysis? 

We study this question in the following semiparametric regression model
\[
Y = X^\top\beta + g(Z) + \varepsilon,
\qquad \E[\varepsilon\mid X,Z]=0,
\]
where $Y$ is the outcome, $X$ is the predictor of interest, and $Z$ denotes the adjustment covariates. The target is the coefficient $\beta$, and $g$ is an unknown function. There are three main reasons for considering this model in our setting. First, its widespread use with rich, complex data \citep{henderson2015applied, bach2022doubleml}, where concerns about anonymity motivate the use of digital twins, makes it a practically relevant setting for evaluation. Second, it balances simplicity, interpretability, and computational efficiency in estimating the parametric component with flexibility in modeling complex nuisance relationships nonparametrically \citep{chernozhukov2018, robinson1988}. Finally, by combining a simple linear effect with flexible nonparametric adjustment, it provides a richer setting for exploring where regression with synthetic data can go wrong and which relationships need to be preserved for accurate estimation. We first show that the usual estimator of $\beta$ based on synthetic data can be inconsistent even when the learned distribution converges to the true distribution in $W_\infty$.

To address this failure, we develop three remedies for estimating $\beta$ from synthetic data. The first is to use a conditional generator designed to preserve the relationships relevant to the downstream target. We show that this approach succeeds when the generator accurately reproduces either the joint conditional distribution of $(X,Y)\mid Z$ or the conditional mean $\E[Y\mid X,Z]$. The second remedy is to calibrate the synthetic data using summaries from the real data. The third remedy is to constrain the downstream analysis so that the fitted conditional means reflect the regularity of the real conditional means. 

\Cref{sec:background} reviews related work.
\Cref{sec:theory} presents the main theoretical results and the three remedies. \Cref{sec:simulations} presents the simulation studies, and \Cref{sec:applications} presents the real data analysis. \Cref{sec:discussion} discusses the limitations and future work. All proofs and additional experimental details are in the appendix.

\section{Related Work and Problem Setup}\label{sec:background}
\subsection{Related Work}\label{subsec:related_work}

A growing literature studies whether synthetic data preserve the statistical conclusions that would be obtained from the original data. Existing work has shown that good agreement between real and synthetic data does not necessarily imply accurate downstream analysis. \citet{snoke2018general} study the utility of synthetic data for statistical inference, while \citet{decruyenaere2025} demonstrate that synthetic data can yield biased estimates of regression parameters. \citet{tao2026beyond} similarly give an example in which small differences between distributions can lead to incorrect causal effects. These studies establish that distributional fidelity and downstream statistical validity are distinct objectives.

A related theoretical literature studies statistical estimation when the observed distribution differs from a target distribution by a controlled amount. \citet{chao2023statistical} consider observations from a perturbed distribution $Q$ satisfying a Wasserstein bound relative to a target distribution $P_0$. They derive minimax rates for several statistical problems, including population mean estimation, linear regression, and density estimation. This line of work provides a general framework for studying how distributional perturbations affect statistical estimation, but has primarily focused on classical targets whose behavior under perturbation can be analyzed directly.

Another line of work seeks to preserve particular downstream quantities during synthetic-data generation. \citet{jackson2026reward} consider linear and logistic regression and show that regression coefficients can be preserved when the generated conditional outcome means or probabilities exactly match those predicted by models fitted to the real data. Their results illustrate an alternative to requiring global distributional fidelity: the generator can instead be designed to preserve conditional relationships that are directly relevant to a downstream analysis.

Post-generation correction provides another approach to improving the statistical validity of synthetic data. Calibration methods have a long history in statistics, particularly in survey sampling, where observations are adjusted to reproduce known population quantities \citep{deming1940least}. In the synthetic-data setting, \citet{decruyenaere2025} develop a debiasing procedure for the partially linear regression coefficient. Their method adjusts synthetic outcomes using an influence-function correction involving conditional quantities estimated from the generator, and they derive an asymptotic expansion under conditions on the convergence of the corresponding nuisance functions.

There is also a broader literature on statistical learning under distributional uncertainty. Of particular relevance, \citet{liu2025wasserstein} study nonparametric regression when the data-generating distribution is subject to Wasserstein perturbations. They show how distributional robustness leads to regularization and derive nonasymptotic prediction-risk guarantees for constrained neural-network estimators. More generally, this line of work demonstrates that restrictions on the fitted regression function can stabilize prediction when the distribution used for fitting differs from the target distribution.

Taken together, these literatures identify several important pieces of the downstream-validity problem, but they leave a number of questions unresolved for synthetic-data analysis. Existing failure examples show that distributional accuracy need not guarantee downstream accuracy, but do not characterize when such transfer is possible or the rate at which distributional error propagates to a semiparametric target. Perturbation results provide sharp theory for several classical estimands, but do not cover the partially linear coefficient, whose behavior depends on nonparametric conditional relationships. Existing approaches based on conditional generation, calibration, and robust regression address different parts of the problem, but have not been studied within a common framework that clarifies when each can restore downstream validity and what information each requires. \Cref{sec:theory} addresses these gaps. We first characterize when distributional accuracy does and does not transfer to the partially linear coefficient and derive sharp transfer rates. We then study three corresponding remedies that intervene at distinct stages of the synthetic-data pipeline: preserving relevant conditional structure during generation, calibrating the synthetic data after generation using information from the real data, and restricting the downstream analysis of the released synthetic data.

\subsection{Problem setup}\label{sec:setup}

We now introduce the statistical setup and the population coefficient studied throughout the paper. Let
\[
(X_i,Y_i,Z_i)_{i=1}^n \stackrel{\mathrm{iid}}{\sim} P_0
\]
denote the real sample. We write $X_i$ for the $i$th observation of $X$ and $X_{(j)}$ for the $j$th coordinate of $X$. A generative model trained on these data induces a random learned law $\widehat P_n$. Conditional on $\widehat P_n$, let
\[
(\widetilde X_i,\widetilde Y_i,\widetilde Z_i)_{i=1}^m
\stackrel{\mathrm{iid}}{\sim}\widehat P_n
\]
denote the synthetic sample released to the downstream analyst. Here $n$ is the real training-sample size and $m$ is the synthetic sample size.

We consider the partially linear model
\begin{equation}\label{eq:plm}
Y=X^\top\beta_0+g_0(Z)+\varepsilon,
\qquad
\E_{P_0}[\varepsilon\mid X,Z]=0.
\end{equation}
Here $X,\beta_0\in\mathbb R^{d_X}$, with $d_X$ fixed, and $Y\in\mathbb R$; $\beta_0$ is the coefficient of $X$ after flexibly accounting for $Z$. Orders for vectors are understood in the Euclidean norm, and those for matrices in the operator norm. Constants may depend on $d_X$. For vector-valued $f$, we write
\[
\|f\|_{L^2(P_Z)}^2
=\int\|f(z)\|_2^2\,dP_Z(z).
\]

\begin{definition}[Population coefficient]\label{def:population-coefficient}
For any law $P$, let
\[
\Sigma(P)
=
\E_P[\{X-\E_P[X\mid Z]\}\{X-\E_P[X\mid Z]\}^{\top}]
\]
be the residual covariance matrix. If $\Sigma(P)$ is positive definite, define
\begin{equation}
\beta(P)
=
\Sigma(P)^{-1}
\E_P[
\{X-\E_P[X\mid Z]\}
\{Y-\E_P[Y\mid Z]\}].
\end{equation}

Under~\Cref{eq:plm}, $\beta(P_0)=\beta_0$. We refer to $\beta(\widehat P_n)$ as the coefficient under $\widehat P_n$.

\end{definition}

\begin{definition}[H\"older class]\label{def:holder-class}
For $\alpha>0$, write
\[
\alpha=s+\gamma,
\qquad
s=\lfloor\alpha\rfloor,
\qquad
\gamma\in(0,1],
\]
with the convention that if $\alpha$ is an integer, then $s=\alpha-1$ and $\gamma=1$. A function $f:\mathcal Z\to\mathbb R$ belongs to $C^\alpha(\mathcal Z)$ if all partial derivatives $D^q f$ with $|q|\leq s$ exist and are bounded, and
\[
\sup_{|q|=s}\sup_{z\neq z'}
\frac{|D^q f(z)-D^q f(z')|}
{\|z-z'\|_2^\gamma}
<\infty.
\]
We write $\|f\|_{C^\alpha}$ for the corresponding H\"older norm. When a theorem assumes a uniform $C^\alpha$ bound, it requires $\|f\|_{C^\alpha}\leq L$ for a common constant $L$. For vector-valued conditional means, this requirement applies to each coordinate.
\end{definition}

Our baseline estimator of the coefficient under $\widehat P_n$, $\beta(\widehat P_n)$, is a two-fold cross-fitted residual-regression estimator. Partition the synthetic observations into two folds $\mathcal I_1$ and $\mathcal I_2$ of comparable size. Using only observations in $\mathcal I_2$, fit estimators of the conditional means $\E_{\widehat P_n}[X\mid Z]$ and $\E_{\widehat P_n}[Y\mid Z]$, and evaluate the fitted functions at $\widetilde Z_i$ for every $i\in\mathcal I_1$. Likewise, using only observations in $\mathcal I_1$, fit the two conditional-mean estimators and evaluate the fitted functions at $\widetilde Z_i$ for every $i\in\mathcal I_2$. We denote the resulting cross-fitted predictions in both cases by

\[
\widehat\E_{-i}(X\mid\widetilde Z_i),
\qquad
\widehat\E_{-i}(Y\mid\widetilde Z_i),
\]
where the subscript $-i$ indicates that observation $i$ is not used to fit either conditional-mean estimator.

\begin{definition}[Synthetic-data estimator]\label{def:synthetic-estimator}
Define
\begin{equation}\label{eq:beta-synthetic}
\begin{aligned}
\widetilde\beta_{n,m}
={}&
\left\{
\sum_{i=1}^m
[\widetilde X_i-\widehat\E_{-i}(X\mid\widetilde Z_i)]
[\widetilde X_i-\widehat\E_{-i}(X\mid\widetilde Z_i)]^{\top}
\right\}^{-1}
\sum_{i=1}^m
[\widetilde X_i-\widehat\E_{-i}(X\mid\widetilde Z_i)]
[\widetilde Y_i-\widehat\E_{-i}(Y\mid\widetilde Z_i)].
\end{aligned}
\end{equation}
If the matrix in~\Cref{eq:beta-synthetic} is singular, we define $\widetilde\beta_{n,m}=0$.
\end{definition}

The estimator in~\Cref{eq:beta-synthetic} does not require a particular method for estimating $\E_{\widehat P_n}[X\mid Z]$ or $\E_{\widehat P_n}[Y\mid Z]$. The theorems below instead impose conditions directly on the errors of these two fitted conditional means.

\begin{definition}[Real-data estimator]\label{def:real-estimator}
For comparison, let $\widehat\beta_n$ be the estimator obtained by applying the same two-fold cross-fitted residual-regression procedure to the real observations $(X_i,Y_i,Z_i)_{i=1}^n$. The corresponding conditional-mean estimators target $\E_{P_0}[X\mid Z]$ and $\E_{P_0}[Y\mid Z]$.
\end{definition}

If $\lambda_{\min}\{\Sigma(P_0)\}$ is bounded away from zero and the two fitted conditional means are sufficiently accurate, then
\begin{equation}\label{eq:real-beta-rate}
\widehat\beta_n-\beta_0=O_p(n^{-1/2}).
\end{equation}
In particular, if the root-mean-square errors of the estimators of $\E_{P_0}[X\mid Z]$ and $\E_{P_0}[Y\mid Z]$ are both $o_p(n^{-1/4})$, their contribution to the coefficient error is negligible at the $n^{-1/2}$ scale \citep{robinson1988,chernozhukov2018}. We use~\Cref{eq:real-beta-rate} as the real-data benchmark.

\subsection{Distributional metrics}\label{sec:metrics}

We now define three common distributional distances: total variation distance ($\TV$), Wasserstein distance $W_p$, and maximum mean discrepancy (MMD).

\begin{definition}[Total variation]\label{def:total-variation}
For probability laws $P$ and $Q$ on a common measurable space,
\[
\TV(P,Q)
=
\sup_A |P(A)-Q(A)|,
\]
where the supremum is over measurable sets.
\end{definition}

\begin{definition}[Wasserstein distance]\label{def:wasserstein}
Let $d$ be a metric on the observation space, and let $\Pi(P,Q)$ denote the set of joint laws of $(U,V)$ such that $U\sim P$ and $V\sim Q$. We use the Wasserstein distances
\[
W_p(P,Q)
=
\inf_{\pi\in\Pi(P,Q)}
\E_\pi[d(U,V)^p]^{\frac1p}
\]
and
\[
W_\infty(P,Q)
=
\inf_{\pi\in\Pi(P,Q)}
\operatorname*{ess\,sup}_{(U,V)\sim\pi}
d(U,V).
\]
For observations $(X,Y,Z)$, the ground metric is
\begin{equation}\label{eq:ground-distance}
d\bigl((x,y,z),(x',y',z')\bigr)
=
\|x-x'\|_2+|y-y'|+\|z-z'\|_2.
\end{equation}
\end{definition}

\begin{definition}[Maximum mean discrepancy]\label{def:mmd}
Let $k$ be a positive-definite kernel with reproducing kernel Hilbert space $\mathcal H_k$. The maximum mean discrepancy between probability laws $P$ and $Q$ is
\[
\operatorname{MMD}_k(P,Q)
=
\sup_{\substack{f\in\mathcal H_k\\
\|f\|_{\mathcal H_k}\leq1}}
\left|
\E_P[f]-\E_Q[f]
\right|.
\]
\end{definition}


\section{Main Theory}\label{sec:theory}

We now ask when accuracy of the learned joint law $\widehat P_n$ is sufficient for accurate estimation of the real coefficient $\beta_0$. The key distinction is between error from analyzing a finite synthetic sample and error already present in the learned law. Since $\beta(P_0)=\beta_0$,
\begin{equation}
\widetilde\beta_{n,m}-\beta_0
=
\underbrace{
\widetilde\beta_{n,m}-\beta(\widehat P_n)
}_{\text{synthetic-sample error}}
+
\underbrace{
\beta(\widehat P_n)-\beta(P_0)
}_{\text{distribution-transfer error}}.
\end{equation}

The synthetic-sample error is governed by the size $m$ of the synthetic sample and the accuracy of the fitted conditional means. The distribution-transfer error depends instead on how changes in the joint law affect the population coefficient $\beta(P)$ and therefore cannot generally be reduced by increasing $m$.

The subsections below study these two sources of error in turn. We first show that even arbitrarily small distributional error need not imply a small distribution-transfer error: $\widehat P_n$ can converge to $P_0$ while $\beta(\widehat P_n)$ remains separated from $\beta(P_0)$. We then give conditions under which distributional accuracy does control the coefficient and derive the resulting rates under total variation and Wasserstein distance. These results separate what must be learned correctly by the generator from the additional sampling error incurred when $\beta(\widehat P_n)$ is estimated from a finite synthetic sample.

\subsection{Joint guarantees are not sufficient}\label{sec:plm-failure}

The first result shows that arbitrarily accurate recovery of the joint distribution need not imply accurate recovery of the coefficient.

\begin{theorem}[]\label{thm:failure}
For every deterministic sequence of distributional errors $r_n\downarrow0$, there exist a fixed law $P_0$ and laws $\widehat P_n$ such that
\[
W_\infty(P_0,\widehat P_n)\leq r_n,
\qquad
\beta(P_0)=\beta_0,\quad\|\beta_0\|_2>0,
\qquad
\beta(\widehat P_n)=0.
\]
Consequently, if
\[
\widetilde\beta_{n,m}-\beta(\widehat P_n)=o_p(1),
\]
then
\[
\widetilde\beta_{n,m}-\beta_0
\longrightarrow_p
-\beta_0.
\]
\end{theorem}


We remark that this construction also satisfies the regularity conditions needed to rule out degenerate examples: $X$ and $Y$ are bounded, each law satisfies a partially linear model, and the smallest eigenvalues of the residual covariance matrices and the conditional cell probabilities are uniformly bounded away from zero. \Cref{app:failure} gives the construction and proof.

\subsection{Sufficient guarantees for downstream consistency}\label{sec:plm-general}

We now give conditions under which a rate of convergence for the learned joint law yields a rate for the synthetic-data estimator. We refer to the discrepancy between $\widehat P_n$ and $P_0$ as the \textbf{generator error}, and to its rate $r_n$ as the \textbf{generator rate}. The assumptions separate two distinct problems. First, the synthetic sample must be large enough, and its fitted conditional means estimated accurately enough, for $\widetilde\beta_{n,m}$ to estimate the coefficient under $\widehat P_n$, $\beta(\widehat P_n)$. These are standard requirements for residual regression in the partially linear model \citep{robinson1988,chernozhukov2018}. Second, the learned law $\widehat P_n$ must be sufficiently close to $P_0$ for $\beta(\widehat P_n)$ to approximate $\beta(P_0)$. This second step is specific to downstream analysis of synthetic data.

Let $\mathcal P$ be a class of real laws $P_0$ satisfying~\Cref{eq:plm}. \Crefrange{ass:A1}{ass:A3} control estimation of $\beta(\widehat P_n)$ from the finite synthetic sample. \Cref{ass:A4a,ass:A4b} are alternative conditions controlling transfer from $\widehat P_n$ to $P_0$: \Cref{ass:A4a} gives the total-variation result, while \Cref{ass:A4b} gives the Wasserstein result. \Cref{ass:A1} is also used in this transfer step.

\begin{enumerate}[label=\textbf{A\arabic*.},leftmargin=*]

\item\assumptionlabel{A1}{ass:A1} \textbf{Boundedness and identification.}
There exist fixed constants $B<\infty$ and $\kappa>0$ such that, uniformly over $P_0\in\mathcal P$,
\[
\max_{1\leq j\leq d_X}|X_{(j)}|,|Y|\leq B
\]
almost surely under both $P_0$ and $\widehat P_n$, and
\[
\lambda_{\min}\{\Sigma(P_0)\}\geq\kappa,
\qquad
\lambda_{\min}\{\Sigma(\widehat P_n)\}\geq\kappa.
\]

\item\assumptionlabel{A2}{ass:A2} \textbf{Bounded conditional-mean estimators.}
There exists a fixed constant $M<\infty$ such that every fitted conditional-mean estimator used in~\Cref{eq:beta-synthetic} satisfies
\[
\max_{1\leq j\leq d_X}|\widehat\E(X_{(j)}\mid z)|\leq M,
\qquad
|\widehat\E(Y\mid z)|\leq M
\]
for every $z$, almost surely.

\item\assumptionlabel{A3}{ass:A3} \textbf{Nuisance accuracy.}
For each of the two cross-fitting folds,
\[
\|\widehat\E(X\mid Z)-\E_{\widehat P_n}[X\mid Z]\|_{L^2(\widehat P_{n,Z})}
=o_p(m^{-1/4}),
\qquad
\|\widehat\E(Y\mid Z)-\E_{\widehat P_n}[Y\mid Z]\|_{L^2(\widehat P_{n,Z})}
=o_p(m^{-1/4}),
\]
uniformly over $P_0\in\mathcal P$, where $\widehat P_{n,Z}$ denotes the $Z$ marginal of $\widehat P_n$.


\item[\textbf{A4a.}]\assumptionlabel{A4a}{ass:A4a} \textbf{Total-variation accuracy.}
For the deterministic sequence $r_n\downarrow0$, there exists a constant $C$ independent of $P_0$ such that
\[
\TV(P_0,\widehat P_n)\leq C r_n,
\]
for all sufficiently large $n$.


\item[\textbf{A4b.}]\assumptionlabel{A4b}{ass:A4b} \textbf{Wasserstein accuracy and smoothness.}
Fix $\alpha>0$. There exist a fixed compact box $\mathcal Z$ and a constant $L<\infty$ such that the supports of $Z$ under $P_0$ and $\widehat P_n$ lie in $\mathcal Z$, and
\[
\E_{P_0}[X\mid Z=\cdot],\qquad
\E_{P_0}[Y\mid Z=\cdot],\qquad
\E_{\widehat P_n}[X\mid Z=\cdot],\qquad
\E_{\widehat P_n}[Y\mid Z=\cdot]
\]
admit versions whose coordinates belong to $C^\alpha(\mathcal Z)$ with $C^\alpha$ norm at most $L$, uniformly over $P_0\in\mathcal P$ and $n$. For some deterministic sequence $r_n\downarrow0$, there exists a constant $C<\infty$, independent of $P_0$, such that
\[
W_1(P_0,\widehat P_n)\leq C r_n
\]
for all sufficiently large $n$.

\end{enumerate}

Under \Crefrange{ass:A1}{ass:A3}, the synthetic-data estimator has the standard semiparametric sampling error
\[
\widetilde\beta_{n,m}-\beta(\widehat P_n)
=
O_p(m^{-1/2}).
\]

The remaining question is therefore how the distributional error of $\widehat P_n$ controls $\beta(\widehat P_n)-\beta(P_0)$.

\begin{theorem}[]\label{thm:sharp-plm}
Under \Crefrange{ass:A1}{ass:A3} and \Cref{ass:A4a},
\[
\widetilde\beta_{n,m}-\beta_0
=
O_p(r_n+m^{-1/2})
\]
uniformly over $P_0\in\mathcal P$. Under \Crefrange{ass:A1}{ass:A3} and \Cref{ass:A4b},
\[
\widetilde\beta_{n,m}-\beta_0
=
\begin{cases}
O_p\!\left(r_n^{2\alpha/(1+\alpha)}+m^{-1/2}\right),
&0<\alpha\leq1,\\[2pt]
O_p(r_n+m^{-1/2}),
&\alpha>1,
\end{cases}
\]
uniformly over $P_0\in\mathcal P$.

The dependence on $r_n$ is sharp as a uniform distribution-to-coefficient guarantee. Under total variation, the linear order cannot generally be improved. Under $W_1$, the sharp order is
\[
\varepsilon^{2\alpha/(1+\alpha)}
\quad\text{for }0<\alpha\leq1,
\qquad
\varepsilon
\quad\text{for }\alpha>1,
\]
when $W_1(P_0,\widehat P_n)\leq\varepsilon$.
\end{theorem}

\Cref{thm:sharp-plm} separates the two contributions to the final rate. The $m^{-1/2}$ term is the sampling error from estimating $\beta(\widehat P_n)$ using a finite synthetic sample. The term involving $r_n$ is the distribution-transfer error generated by replacing $P_0$ with $\widehat P_n$. In particular, increasing $m$ can eliminate the former but not the latter.
For example, if $r_n=n^{-\xi}$, then matching the usual root-$n$ real-data rate requires
\[
\xi\geq\frac{1+\alpha}{4\alpha}
\quad\text{for }0<\alpha\leq1,
\qquad
\xi\geq\frac12
\quad\text{for }\alpha>1,
\]
provided the synthetic-sample error $m^{-1/2}$ is negligible.

The Wasserstein result exhibits a phase transition at $\alpha=1$. For $0<\alpha<1$, the coefficient rate
\[
r_n^{2\alpha/(1+\alpha)}
\]
is slower than the generator rate $r_n$, reflecting the additional difficulty of transferring Wasserstein accuracy to the coefficient. At $\alpha=1$, the two rates coincide: Lipschitz conditional means are sufficient to preserve the generator rate $r_n$. Further smoothness cannot produce a coefficient rate faster than $r_n$, since even with infinitely differentiable conditional means, a perturbation of order $r_n$ in Wasserstein distance can change $\beta(P)$ by order $r_n$. Thus the dependence on smoothness improves the transfer rate up to $\alpha=1$ and then saturates at the generator rate.

Having characterized sufficient conditions for when distributional accuracy can provide downstream guarantees, we next consider three ways to restore downstream guarantees when those conditions are not fully met.

\subsection{Remedy 1: conditional generation}\label{sec:conditional}

The failure in \Cref{sec:plm-failure} shows that accurately learning the joint distribution is not enough to preserve $\beta_0$: the generator may reproduce the observed data distribution closely while changing the conditional relationship between $X$ and $Y$ given $Z$. Remedy 1 addresses this problem at the generation stage. If the intended downstream analysis is known in advance, the data owner can require the generator to preserve the conditional relationship that identifies $\beta_0$ rather than relying on joint distributional accuracy alone.

There are two natural ways to do this. The data owner can approximate the joint conditional law of $(X,Y)$ given $Z$, which preserves their dependence after conditioning on $Z$, or can directly approximate the conditional mean $\E[Y\mid X,Z]$, which is sufficient for the partially linear coefficient. Either approach targets the part of the data-generating process that determines $\beta_0$.

In this section, \Crefrange{ass:A1}{ass:A3} continue to control estimation of the coefficient under $\widehat P_n$ from the finite synthetic sample. To control the distribution-transfer error, the theorem requires either \Cref{ass:A5a}, which controls the learned conditional law of $(X,Y)$ given $Z$, or \Cref{ass:A5b}, which controls the learned conditional mean of $Y$ given $(X,Z)$. Let $r_n\downarrow0$.

\begin{enumerate}[leftmargin=*]

\item[\textbf{A5a.}]\assumptionlabel{A5a}{ass:A5a} \textbf{Conditional-pair accuracy.}
Assume $\widehat P_{n,Z}\ll P_{0,Z}$ and
\begin{equation}\label{eq:conditional-distance}
\int
W_1\!\left(
P_{0,(X,Y)\mid Z=z},
\widehat P_{n,(X,Y)\mid Z=z}
\right)
\,d\widehat P_{n,Z}(z)
=
O_p(r_n),
\end{equation}
where the conditional Wasserstein distance uses the ground metric
$\|x-x'\|_2+|y-y'|$. 

\item[\textbf{A5b.}]\assumptionlabel{A5b}{ass:A5b} \textbf{Conditional-mean accuracy.}
Assume that the real conditional mean
\[
\E_{P_0}[Y\mid X=x,Z=z]
=
x^\top\beta_0+g_0(z)
\]
is defined on the support of $(X,Z)$ under $\widehat P_n$, and
\begin{equation}
\left\|
\E_{\widehat P_n}[Y\mid X,Z]
-
\{X^\top\beta_0+g_0(Z)\}
\right\|_{L^2(\widehat P_{n,XZ})}
=
O_p(r_n),
\end{equation}
where $\widehat P_{n,XZ}$ denotes the $(X,Z)$ marginal of $\widehat P_n$.

\end{enumerate}

\begin{theorem}[Coefficient accuracy under conditional generation]\label{thm:conditional}
Let $\widetilde\beta^{\rm cond}_{n,m}$ denote the estimator in~\Cref{eq:beta-synthetic} applied to the conditionally generated synthetic sample. Under \Crefrange{ass:A1}{ass:A3} and either \Cref{ass:A5a} or \Cref{ass:A5b},
\begin{equation}
\widetilde\beta^{\rm cond}_{n,m}-\beta_0
=
O_p(r_n+m^{-1/2}).
\end{equation}
\end{theorem}

Thus targeting the relevant conditional relationship transfers the conditional-generation rate directly to the coefficient, without the smoothness-dependent loss in \Cref{thm:sharp-plm}. \Cref{ass:A5a} requires preservation of the joint conditional law of $(X,Y)$ given $Z$, whereas \Cref{ass:A5b} shows that reproducing the full conditional distribution is unnecessary when only $\beta_0$ is of interest: accuracy of $\E[Y\mid X,Z]$ is sufficient.


We note that preserving $X\mid Z$ and $Y\mid Z$ separately is not sufficient to preserve $\beta_0$. Thus generating $X$ and $Y$ independently from accurate models for their respective conditional distributions given $Z$ does not provide the guarantee in \Cref{thm:conditional}; the generator must preserve the relationship between $X$ and $Y$ conditional on $Z$.

\Cref{app:exp-sim3} gives a counterexample in which the conditional marginals $X\mid Z$ and $Y\mid Z$ are reproduced exactly, while the resulting coefficient is incorrectly zero. \Cref{app:conditional-proof} gives the proof of \Cref{thm:conditional}.

\subsection{Remedy 2: calibration}\label{sec:calibration}

Conditional generation addresses the distribution-transfer error by requiring the generator to preserve the relationship that identifies $\beta_0$. This may not be feasible when the generator has already been trained, or when the data owner does not want to impose a downstream-specific constraint on the generative model itself. Another approach, which has gained significant attention in other applications \citep{angelopoulos2023prediction} and recently been adapted to synthetic data \citep{decruyenaere2024debiasing}, is to use the real data to correct the coefficient after generation. We provide a technique similar to \citet{decruyenaere2024debiasing}, though ours corrects only using the difference in the parameter, whereas they also use the estimated conditional means. This allows the calibration to be effective even when the generator is not consistent.

The data owner first computes $\widehat\beta_n$ from the real sample and uses an independent synthetic pilot sample to estimate the coefficient under $\widehat P_n$, $\beta(\widehat P_n)$. The difference between these two estimates measures the coefficient error that calibration seeks to remove. The data owner then modifies the outcomes in a fresh synthetic sample so that its population coefficient is shifted from $\beta(\widehat P_n)$ toward $\widehat\beta_n$. This procedure does not require $\widehat P_n$ itself to approximate $\beta_0$ accurately; instead, it transfers the information in the real-data estimate to the synthetic data.

\noindent\textbf{Step 1: estimate the coefficient from the real data.}
Compute the real-data estimator $\widehat\beta_n$. This is the coefficient that the calibrated synthetic sample will target.

\noindent\textbf{Step 2: estimate the coefficient under $\widehat P_n$.}
Draw an independent pilot sample of size $m_{\rm cal}$ from $\widehat P_n$ and compute the residual-regression estimator in~\Cref{eq:beta-synthetic}. Denote the resulting estimate by
\[
\widehat\beta^{\rm pilot}_{n,m_{\rm cal}}.
\]
The pilot estimates $\beta(\widehat P_n)$, so
\[
\widehat\beta_n-\widehat\beta^{\rm pilot}_{n,m_{\rm cal}}
\]
estimates the difference between the real-data coefficient and the coefficient under $\widehat P_n$.

\noindent\textbf{Step 3: calibrate a fresh synthetic sample.}
Independently of the pilot sample, draw
\[
(\widetilde X_i,\widetilde Y_i,\widetilde Z_i)_{i=1}^m
\stackrel{\mathrm{iid}}{\sim}\widehat P_n
\]
and define
\begin{equation}\label{eq:calibration-map}
\widetilde Y_i^{\rm cal}
=
\widetilde Y_i
+
\left(
\widehat\beta_n
-
\widehat\beta^{\rm pilot}_{n,m_{\rm cal}}
\right)^\top
\{\widetilde X_i-b(\widetilde Z_i)\},
\qquad i=1,\ldots,m,
\end{equation}
where $b:\mathcal Z\to\mathbb R^{d_X}$ is any function satisfying $\E_{\widehat P_n}\|b(Z)\|_2^2<\infty$. The choice $b=0$ is valid. If
\[
b(z)=\E_{\widehat P_n}[X\mid Z=z],
\]
then the calibration also preserves the conditional mean of $Y$ given $Z$ under $\widehat P_n$.

Let $\widehat P_n^{\rm cal}$ denote the law obtained by applying~\Cref{eq:calibration-map} to a fresh draw from $\widehat P_n$, conditional on $\widehat\beta_n$ and $\widehat\beta^{\rm pilot}_{n,m_{\rm cal}}$. Because $b(Z)$ is a function of $Z$, the calibration changes the population coefficient by exactly the amount added in~\Cref{eq:calibration-map}:
\begin{equation}
\beta(\widehat P_n^{\rm cal})
=
\beta(\widehat P_n)
+
\widehat\beta_n
-
\widehat\beta^{\rm pilot}_{n,m_{\rm cal}}.
\end{equation}
Hence an accurate pilot estimate of $\beta(\widehat P_n)$ makes the calibrated population coefficient close to $\widehat\beta_n$, even if $\beta(\widehat P_n)$ itself is far from $\beta_0$.

Assume \Crefrange{ass:A1}{ass:A3} for both the pilot sample under $\widehat P_n$ and the final calibrated synthetic sample under $\widehat P_n^{\rm cal}$, with $m_{\rm cal}$ and $m$ as their respective sample sizes. In addition, assume:

\begin{enumerate}[leftmargin=*]

\item[\textbf{A6}]\assumptionlabel{A6}{ass:A6} \textbf{Real-data coefficient accuracy.}
The real-data estimator satisfies
\[
\widehat\beta_n-\beta_0
=
O_p(n^{-1/2}).
\]

\end{enumerate}

Under \Crefrange{ass:A1}{ass:A3}, the pilot estimates $\beta(\widehat P_n)$ at rate $m_{\rm cal}^{-1/2}$ and the final synthetic sample estimates $\beta(\widehat P_n^{\rm cal})$ at rate $m^{-1/2}$. \Cref{ass:A6} controls the remaining error between $\widehat\beta_n$ and $\beta_0$. Combining these three errors gives the following result.

\begin{theorem}[Calibration transfers the real-data rate]\label{thm:calibration}
Under \Crefrange{ass:A1}{ass:A3} and \Cref{ass:A6},
\begin{equation}
\widetilde\beta^{\rm cal}_{n,m}-\beta_0
=
O_p\!\left(
n^{-1/2}
+
m_{\rm cal}^{-1/2}
+
m^{-1/2}
\right).
\end{equation}
Moreover,
\[
\widetilde\beta^{\rm cal}_{n,m}
-
\widehat\beta_n
=
O_p\!\left(
m_{\rm cal}^{-1/2}
+
m^{-1/2}
\right).
\]
\end{theorem}

The distinction from the preceding remedies is that calibration does not require the generator to preserve $\beta_0$. Instead, it transfers the real-data estimate $\widehat\beta_n$ to the synthetic sample. If the pilot and final-dataset errors are $o_p(n^{-1/2})$, then
\[
\widetilde\beta^{\rm cal}_{n,m}
-
\widehat\beta_n
=
o_p(n^{-1/2}),
\]
so the calibrated estimator inherits the first-order behavior of the real-data estimator.

\begin{remark}\label{rem:calibration-rates}
The square-root rates in \Cref{thm:calibration} can be relaxed. More generally, if
\[
\widehat\beta_n-\beta_0=O_p(\rho_n),\qquad
\widehat\beta^{\rm pilot}_{n,m_{\rm cal}}-\beta(\widehat P_n)=O_p(\rho^{\rm pilot}_{n,m_{\rm cal}}),\qquad
\widetilde\beta^{\rm cal}_{n,m}-\beta(\widehat P_n^{\rm cal})=O_p(\rho^{\rm cal}_{n,m}),
\]
for deterministic rates tending to zero, then
\[
\widetilde\beta^{\rm cal}_{n,m}-\beta_0
=
O_p\!\left(
\rho_n+\rho^{\rm pilot}_{n,m_{\rm cal}}+\rho^{\rm cal}_{n,m}
\right),
\qquad
\widetilde\beta^{\rm cal}_{n,m}-\widehat\beta_n
=
O_p\!\left(
\rho^{\rm pilot}_{n,m_{\rm cal}}+\rho^{\rm cal}_{n,m}
\right).
\]
\end{remark}

\subsection{Remedy 3: constrained regression}\label{sec:regularization}

Calibration requires the data owner to remain involved, because each new regression target requires a coefficient estimate computed from the real data. There are many reasons why a data owner or downstream analyst may wish to avoid this continued dependence. For example, target-by-target calibration can become burdensome when many analysts request many different quantities, while an automated calibration service would create a new mechanism for repeatedly querying information derived from the real data and would require its own disclosure, governance, and implementation safeguards.

Our third remedy instead allows the downstream analyst to obtain a downstream guarantee using only the synthetic data. Rather than modifying the generator or the dataset, the downstream analyst constrains the conditional-mean regressions used in the downstream analysis to a function class reflecting the assumed regularity of the real conditional means. This prevents the fitted regressions from following arbitrarily irregular relationships that can arise under a learned law that is close to $P_0$ in Wasserstein distance. The result therefore does not require the conditional means under $\widehat P_n$ to be smooth or consistently estimated, and it does not require the residual covariance matrix under $\widehat P_n$ to be positive definite.

\noindent\textbf{Constrained synthetic-data estimator.}
Use the same two-fold cross-fitting scheme as in~\Cref{eq:beta-synthetic}, except that the conditional means of $X$ and $Y$ are fitted over a prespecified restricted class. Denote the resulting cross-fitted predictions by
\[
\widehat\E^{\rm reg}_{-i}(X\mid\widetilde Z_i),
\qquad
\widehat\E^{\rm reg}_{-i}(Y\mid\widetilde Z_i),
\]
and define
\begin{equation}\label{eq:beta-regularized}
\begin{aligned}
\widetilde\beta^{\rm reg}_{n,m}
={}&
\left\{
\sum_{i=1}^m
[\widetilde X_i-\widehat\E^{\rm reg}_{-i}(X\mid\widetilde Z_i)]
[\widetilde X_i-\widehat\E^{\rm reg}_{-i}(X\mid\widetilde Z_i)]^\top
\right\}^{-1}
\sum_{i=1}^m
[\widetilde X_i-\widehat\E^{\rm reg}_{-i}(X\mid\widetilde Z_i)]
[\widetilde Y_i-\widehat\E^{\rm reg}_{-i}(Y\mid\widetilde Z_i)].
\end{aligned}
\end{equation}
If the matrix in~\Cref{eq:beta-regularized} is singular, set $\widetilde\beta^{\rm reg}_{n,m}=0$.

Fix a covariate dimension $d_Z$, a smoothness order $\alpha>0$, and constants $B,L<\infty$ and $\kappa>0$. Unlike \Cref{thm:sharp-plm}, the assumptions below impose regularity only on the real conditional means; no smoothness or consistent estimation of the conditional means under $\widehat P_n$ is required.

\begin{enumerate}[leftmargin=*]

\item[\textbf{A7}]\assumptionlabel{A7}{ass:A7} \textbf{Boundedness and real-law identification.}
Under both $P_0$ and $\widehat P_n$,
\[
\max_{1\leq j\leq d_X}|X_{(j)}|,|Y|\leq B,
\qquad
Z\in[0,1]^{d_Z}
\]
almost surely, and
\[
\lambda_{\min}\{\Sigma(P_0)\}
\geq\kappa.
\]

\item[\textbf{A8}]\assumptionlabel{A8}{ass:A8} \textbf{Real conditional-mean regularity.}
The coordinates of the real conditional mean
\[
z\mapsto\E_{P_0}[X\mid Z=z]
\]
and the real conditional mean
\[
z\mapsto\E_{P_0}[Y\mid Z=z]
\]
belong to $C^\alpha([0,1]^{d_Z})$ with $C^\alpha$ norm at most $L$.

\item[\textbf{A9}]\assumptionlabel{A9}{ass:A9} \textbf{Joint Wasserstein accuracy.}
For a deterministic sequence $r_n\downarrow0$,
\[
W_1(P_0,\widehat P_n)=O_p(r_n),
\]
where $W_1$ uses the ground metric in~\Cref{eq:ground-distance}.

\end{enumerate}

Thus the learned law is required to approximate $P_0$ in joint Wasserstein distance, but its own conditional means may be arbitrarily irregular. The remaining requirements are imposed on the regressions chosen by the downstream analyst.

\begin{definition}[Constrained regression]\label{def:constrained-regression}
We call a fitted conditional mean $\widehat\E(V\mid Z)$, for $V\in\{X_{(1)},\ldots,X_{(d_X)},Y\}$, a constrained regression if it belongs to a prespecified class $\mathcal F_{n,m}$ and the class and fitted regressions satisfy the conditions below. Let $a_{n,m}$ denote the approximation error of this class for the real conditional means, let $\Lambda_{n,m}$ bound the Lipschitz constants of functions in the class, and let $e_{n,m}$ denote the excess prediction risk of the fitted regressions within the class.

\begin{enumerate}
\item[\textbf{A10}]\assumptionlabel{A10}{ass:A10} \textbf{Boundedness and controlled variation.}
Every $f\in\mathcal F_{n,m}$ satisfies
\begin{equation}
\|f\|_\infty\leq2B,
\qquad
\Lip(f)\leq\Lambda_{n,m}.
\end{equation}

\item[\textbf{A11}]\assumptionlabel{A11}{ass:A11} \textbf{Approximation of the real conditional means.}
For $V\in\{X_{(1)},\ldots,X_{(d_X)},Y\}$,
\begin{equation}
\inf_{f\in\mathcal F_{n,m}}
\|f-\E_{P_0}[V\mid Z]\|_{L^2(P_{0,Z})}
\leq a_{n,m}.
\end{equation}

\item[\textbf{A12}]\assumptionlabel{A12}{ass:A12} \textbf{Accurate fitting within the class.}
For each training fold and $V\in\{X_{(1)},\ldots,X_{(d_X)},Y\}$,
\begin{equation}
\E_{\widehat P_n}
[(V-\widehat\E(V\mid Z))^2]
-
\inf_{f\in\mathcal F_{n,m}}
\E_{\widehat P_n}[(V-f(Z))^2]
=
O_p(e_{n,m}),
\end{equation}
where the expectations evaluate the fitted regression on an independent draw from $\widehat P_n$.

\end{enumerate}
\end{definition}

\Cref{ass:A10} limits how much the prediction loss can change under a small Wasserstein perturbation. \Cref{ass:A11} ensures that the restricted class can approximate the real conditional means. \Cref{ass:A12} requires the downstream analyst to fit nearly the best predictor available within that class; it does not require estimation of the unrestricted conditional mean under $\widehat P_n$.

\begin{theorem}[Synthetic-only recovery with constrained conditional-mean regressions]\label{thm:finite-plm}
Suppose \Crefrange{ass:A7}{ass:A9} hold and the downstream conditional means are fitted using constrained regressions as defined above. If
\[
a_{n,m}\to0,
\qquad
(1+\Lambda_{n,m})r_n\to0,
\qquad
e_{n,m}\to0,
\]
then
\begin{equation}\label{eq:generic-regularized-rate}
\widetilde\beta^{\rm reg}_{n,m}-\beta_0
=
O_p\!\left\{
a_{n,m}^2
+
(1+\Lambda_{n,m})r_n
+
e_{n,m}
+
m^{-1/2}
\right\}.
\end{equation}
Moreover, the smallest eigenvalue of $m^{-1}$ times the matrix inside the inverse in~\Cref{eq:beta-regularized} is at least $\kappa/2$ with probability tending to one.
\end{theorem}

\Cref{thm:finite-plm} shows how the approximation error, Lipschitz bound, and excess prediction risk of the constrained regressions control the coefficient error. Unlike the first two remedies, this remedy requires no additional work by the data owner. The downstream analyst fits constrained regressions to the existing synthetic sample. We close this section by giving constrained spline and constrained NN classes that can be used for these regressions.

\begin{corollary}[Constrained spline and constrained NN implementations of Remedy~3]
\label{cor:remedy3-implementations}
Constrained regressions can be fitted using either of the following classes.

\noindent\textup{(i) Constrained spline.}
Under \Crefrange{ass:A7}{ass:A9}, we can choose compact convex classes of bounded continuous piecewise-polynomial splines so that least-squares fitting gives
\begin{equation}\label{eq:finite-plm-opt}
\widetilde\beta^{\rm reg}_{n,m}-\beta_0
=
\begin{cases}
O_p\!\left[
r_n^{2\alpha/(1+\alpha)}
+
m^{-2\alpha/(2\alpha+d_Z)}
+
m^{-1/2}
\right],
&0<\alpha\leq1,\\[4pt]
O_p\!\left[
r_n
+
m^{-2\alpha/(2\alpha+d_Z)}
+
m^{-1/2}
\right],
&\alpha>1.
\end{cases}
\end{equation}

\noindent\textup{(ii) Constrained NN.}
Under \Crefrange{ass:A7}{ass:A9}, suppose further that each coordinate of $\E_{P_0}[X\mid Z=\cdot]$ and $\E_{P_0}[Y\mid Z=\cdot]$ is $L$-Lipschitz for a fixed $0<L<\infty$. We can choose compact classes of bounded constrained NNs with GroupSort activations using the construction of \citet{anil2019sorting} and fit them by least squares to obtain
\begin{equation}
\widetilde\beta^{\rm reg}_{n,m}-\beta_0
=
O_p\!\left[
a_{n,m}^2
+r_n
+e_{n,m}
+m^{-1/2}
\right].
\end{equation}
The constrained NN classes can be chosen so that $a_{n,m}\to0$ and $e_{n,m}\to0$, provided the error from approximately minimizing the empirical squared loss also tends to zero. The coefficient estimate is then consistent when $r_n\to0$ and $m\to\infty$. \Cref{app:finite-plm,app:nn-construction} give the classes, fitting requirements, and proofs.
\end{corollary}


\section{Simulation studies}\label{sec:simulations}

The preceding theory showed that joint distributional accuracy need not imply coefficient accuracy, gave conditions under which it does, and provided three remedies. We examine these conclusions in five simulation studies. Simulation~1 illustrates the failure in \Cref{thm:failure}. Simulation~2 examines how smoothness affects the positive guarantee in \Cref{thm:sharp-plm}. Simulations~3--5 examine conditional generation, calibration, and constrained regression, respectively.

\subsection{Simulation 1 for \Cref{thm:failure}}\label{sec:sim1}

\Cref{thm:failure} proves that convergence of the joint distribution need not imply convergence of the regression coefficient. We now use simulations to study how this failure appears in simulated data, drawing samples from $P_0$ and $\widehat P_n$ and fitting regressions to estimate the coefficient.

Under $\widehat P_n$, draw $Z\sim\operatorname{Unif}[0,1]$. Given $Z=z$, draw $X$ and $Y$ independently from $\{-1,1\}$, each equal to $1$ with probability
\[
\frac12+\frac14\sin(2\pi k_nz+\phi_n).
\]
Here $k_n$ is the number of oscillations over $[0,1]$, and $\phi_n$ is a uniform random phase on $[0,2\pi)$, held fixed when drawing observations from $\widehat P_n$. As $n$ grows, we increase the number of oscillations while keeping their amplitude fixed. We choose $k_n$ numerically so that
\[
W_\infty(P_0,\widehat P_n)\leq n^{-1/2}.
\]
\Cref{app:exp-sim1} gives the coupling calculation used to select $k_n$. When this probability is above $1/2$, both variables favor $+1$; when it is below $1/2$, both favor $-1$. This shared dependence on $Z$ gives them covariance $1/8$. Conditional on $Z$, they are independent, so $\beta(\widehat P_n)=0$.

The limit of these distributions is $P_0$, where we draw $Z\sim\operatorname{Unif}[0,1]$ and independently draw $X$ uniformly from $\{-1,1\}$, then set $Y=X$ with probability $9/16$ and $Y=-X$ otherwise. Since $Z$ is independent of $(X,Y)$, adjusting for it leaves their covariance unchanged, giving $\beta(P_0)=1/8$. Thus
\[
W_\infty(\widehat P_n,P_0)\leq \frac{1}{\sqrt n}\to0,
\qquad
\beta(\widehat P_n)=0,
\qquad
\beta(P_0)=\frac18.
\]

For each $n$, we draw $n$ observations from $P_0$ and $m=10n$ observations from $\widehat P_n$, and also use $m=100n$ for $n\leq2^{14}$. We estimate the coefficient in each sample using~\Cref{eq:beta-synthetic}, fitting the conditional means of $X$ and $Y$ given $Z$ with cross-fitted piecewise-linear splines and choosing the number of knots by prediction error. We repeat this procedure 30 times for each $n$.

\begin{figure}[!ht]
\centering
\manuscriptfigure[width=0.88\textwidth]{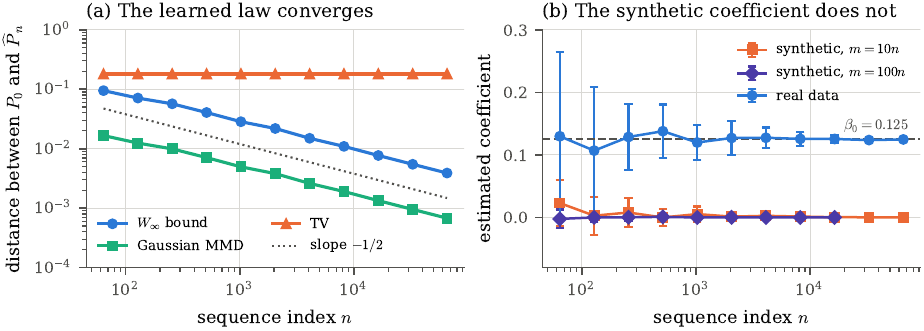}
\caption{Simulation 1 - (a) $W_\infty$ bound, Gaussian-kernel MMD, and total variation between $P_0$ and $\widehat P_n$; (b) mean $\pm$ one standard deviation over 30 replications of the synthetic data estimate and the real-data estimate. Both plots use $n\in\{2^{6},\ldots,2^{16}\}$.}
\label{fig:plm-failure}
\end{figure}

\Cref{fig:plm-failure}(a) shows that the Wasserstein bound and Gaussian-kernel MMD decrease as $n$ grows, while total variation stays constant. \Cref{fig:plm-failure}(b) shows that the real-data estimates approach $1/8$, while the synthetic estimates approach zero. The error bars show one standard deviation across the 30 replications. As the samples grow, the synthetic estimates vary less from sample to sample but remain centered at zero rather than $1/8$.

\subsection{Simulation 2 for \Cref{thm:sharp-plm}}\label{sec:sim2}

\begin{figure}
    \centering
    \includegraphics[width=0.7\linewidth]{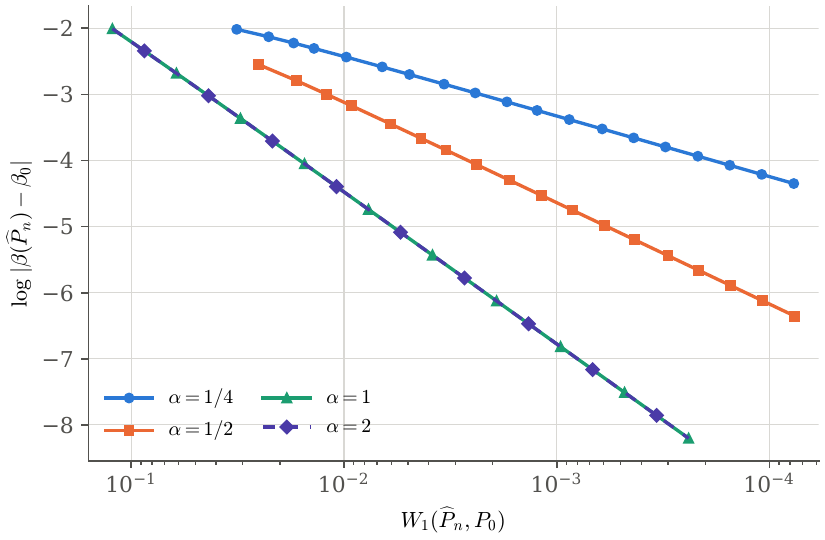}
    \caption{Simulation 2 - log population coefficient error against $W_1(\widehat P_n, P_0)$ for various $\alpha$. For $\alpha \in \{1/4,1/2,1,2\}$, the predicted rates given by \Cref{thm:sharp-plm} are $\{2/5,\,2/3,\,1,\,1\}$ and the observed rates are $\{0.391,0.658,0.995,0.995\}$ respectively. The observed rate is the least-squares slope of $\log|\beta(\widehat P_n)-\beta_0|$ against $\log W_1(\widehat P_n, P_0)$, fitted over $n\in\{2^{6},\ldots,2^{24}\}$.}
    \label{fig:sim2-main}
\end{figure}

\Cref{thm:sharp-plm} bounds the coefficient error in terms of the distance between $\widehat P_n$ and $P_0$ and the smoothness of their conditional means. We now construct distributions with conditional means of varying smoothness and calculate their population coefficient errors. We also draw synthetic samples and fit regressions to estimate the coefficients. \Cref{fig:sim2-main} below reports rates calculated from the population errors; \Cref{app:exp-sim2} gives the explicit constructions for $P_0$ and $\widehat P_n$ for each $\alpha$.

For Simulations~2--4, the baseline real population has $Z\sim\operatorname{Unif}[0,1]$ and $X,Y\in\{-1,1\}$, with conditional means
\begin{equation}\label{eq:sim-binary-law}
\E_{P_0}[X\mid Z]=\tfrac12\sin(2\pi Z),
\qquad
\E_{P_0}[Y\mid X,Z]=\tfrac14X+0.4\cos(2\pi Z).
\end{equation}
Thus $\beta(P_0)=1/4$. 

We consider smoothness levels $\alpha\in\{1/4,1/2,1,2\}$. For each $\alpha$, we construct distributions $\widehat P_n$ whose conditional means have uniformly bounded $C^\alpha$ norms and whose Wasserstein distance from $P_0$ is at most $r_n=n^{-1/2}$. We calculate the population coefficient error $|\beta(\widehat P_n)-\beta_0|$ for $n=2^6,\ldots,2^{24}$ as well as the distance $W_1(\widehat P_n, P_0)$ and compare its rate of decrease with the bound in \Cref{thm:sharp-plm}. Details of the distributions are given in \Cref{app:exp-sim2}.


\Cref{fig:sim2-main} shows that the observed exponents are close to those predicted by \Cref{thm:sharp-plm}. For $\alpha=1/4$ and $\alpha=1/2$, the coefficient error decreases more slowly than $r_n$, with observed exponents of $0.391$ and $0.658$, respectively. For $\alpha=1$ and $\alpha=2$, the observed exponent is $0.995$, showing that greater smoothness does not improve the rate beyond $r_n$ in these examples.

\subsection{Simulation 3 for Remedy 1}\label{sec:sim3}

We examine the two sufficient conditions in \Cref{thm:conditional} for stability and convergence of the downstream estimate: accurate generation of $(X,Y)$ jointly given $Z$, and accuracy of the outcome conditional mean $\E[Y\mid X,Z]$. We now examine those conditions in simulations, and we also examine whether accurately generating $X\mid Z$ and $Y\mid Z$ independently is sufficient.

We use the same population $P_0$ as in \Cref{eq:sim-binary-law}, with $\beta_0=1/4$, and define three sequences of generated distributions.
\begin{itemize}
\item $\widehat P_n^{(1)}$: We first ask whether accurately reproducing the joint conditional distribution of $(X,Y)$ given $Z$ preserves the coefficient. To answer this, we construct $\widehat P_n^{(1)}$ so that the $W_1$ distance between the generated and real distributions of $(X,Y)\mid Z=z$, averaged over $z\in[0,1]$, decreases at rate $n^{-1/2}$.
\item $\widehat P_n^{(2)}$: We next ask whether accurately reproducing $\E[Y\mid X,Z]$ is sufficient even when $X\mid Z$ remains inaccurate. We therefore construct $\widehat P_n^{(2)}$ so that the $L^2(\widehat P_{n,XZ}^{(2)})$ distance between the generated and real conditional means of $Y$ given $(X,Z)$ decreases at rate $n^{-1/2}$, while the same averaged conditional $W_1$ distance does not tend to zero.
\item $\widehat P_n^{(3)}$: Finally, we ask whether matching the conditional distributions of $X\mid Z$ and $Y\mid Z$ separately is sufficient. For $\widehat P_n^{(3)}$, we draw $X$ and $Y$ independently given $Z$ from their exact conditional distributions under $P_0$, preserving each conditional distribution but removing their dependence given $Z$.
\end{itemize}
Due to their complexity, we defer the exact constructions of $\widehat P_n^{(i)}$ to \Cref{app:exp-sim3}. For each sequence, we calculate $|\beta(\widehat P_n^{(i)})-\beta_0|$ over $n=2^6,\ldots,2^{20}$ to see whether, and how quickly, the coefficient converges to $\beta_0$. We then fit a log-linear regression to the errors to calculate the observed slopes, and compare them to the slopes predicted by \Cref{thm:conditional}. 

\begin{figure}
    \centering
    \includegraphics[width=0.7\linewidth]{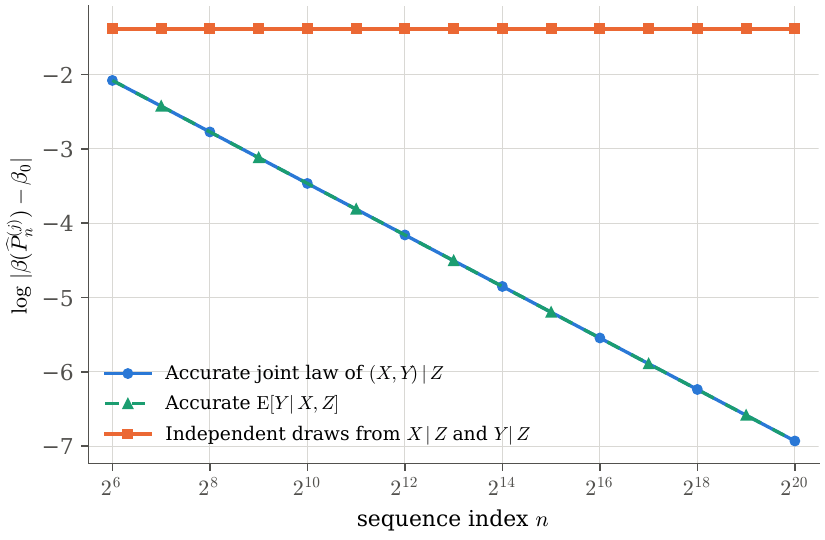}
    \caption{Simulation 3 - log population coefficient error against $n$ under upstream guarantees for the joint conditional law $(X,Y)\mid Z,$ the conditional mean $\E[Y\mid X,Z]$, and the univariate conditional laws $X\mid Z, Y\mid Z$. For $\{\widehat P_n^{(1)},\widehat P_n^{(2)},\widehat P_n^{(3)}\}$, the predicted rates are $\{\frac{1}{2},\frac{1}{2},\text{None}\}$ respectively, and the observed rates are $\{0.500,0.500,0\}$ respectively. The observed rate is the least-squares rate of $\log|\beta(\widehat P_n^{(i)})-\beta_0|$ against $\log n$, fitted over $n\in\{2^{6},\ldots,2^{20}\}$.}
    \label{fig:sim3-main}
\end{figure}

From \Cref{fig:sim3-main}, we see that in the first case, the upstream guarantee on the conditional distribution of $(X,Y)$ given $Z$ gives the predicted coefficient-error rate of $n^{-1/2}$. In the second case, the upstream guarantee on the accuracy of $\E[Y\mid X,Z]$ gives the same predicted rate. Finally, matching the conditional distributions of $X\mid Z$ and $Y\mid Z$ exactly given $Z$, but not the joint $(X,Y)\mid Z$, leaves the coefficient error constant. This suggests that matching the conditional distributions of $X\mid Z$ and $Y\mid Z$ separately is insufficient, in agreement with the theory.

\subsection{Simulation 4 for Remedy 2}\label{sec:sim4}

In Simulation 4, we examine Remedy 2, which uses a coefficient estimate from real data to calibrate the synthetic distribution. We use the same real population $P_0$ with $\beta_0=0.25$ as in~\Cref{eq:sim-binary-law}. To assess calibration independently of generator quality, we fix the synthetic distribution $\widehat P=0.7P_0+0.3R$, where $R$ draws $Z\sim\operatorname{Unif}[0,1]$ and independently sets $(X,Y)$ to $(1,1)$ or $(-1,-1)$ with equal probability, giving $\beta(\widehat P)\approx0.490$. We keep this distribution fixed as the real sample size $n$ increases, so the generator bias remains unchanged. We then check whether calibration toward an estimate from observations drawn from $P_0$ moves the synthetic coefficient estimate closer to $0.25$.

We recall that \Cref{thm:calibration} separates the calibration error into three contributions: the error in $\widehat\beta_n$, the synthetic pilot, and the final synthetic sample:
\[
\widetilde\beta^{\rm cal}_{n,m}-\beta_0
=
\underbrace{\widehat\beta_n-\beta_0}_{\text{real data: }O_p(n^{-1/2})}
+
\underbrace{\beta(\widehat P)-\widehat\beta^{\rm pilot}_{n,m_{\rm cal}}}_{\text{pilot: }O_p(m_{\rm cal}^{-1/2})}
+
\underbrace{\widetilde\beta^{\rm cal}_{n,m}-\beta(\widehat P^{\rm cal})}_{\text{final synthetic sample: }O_p(m^{-1/2})}.
\]

We examine these three contributions by increasing one sample size at a time over $\{2^8,2^{10},\ldots,2^{20}\}$ while holding the other two at $2^{20}$ to keep their contributions small. We fit slopes via log-linear regression over $\{2^8,2^{10},\ldots,2^{18}\}$, excluding the largest setting to reduce the effect of this floor. Each comparison uses 30 replications per setting.


\begin{figure}
    \centering
    \includegraphics[width=0.9\linewidth]{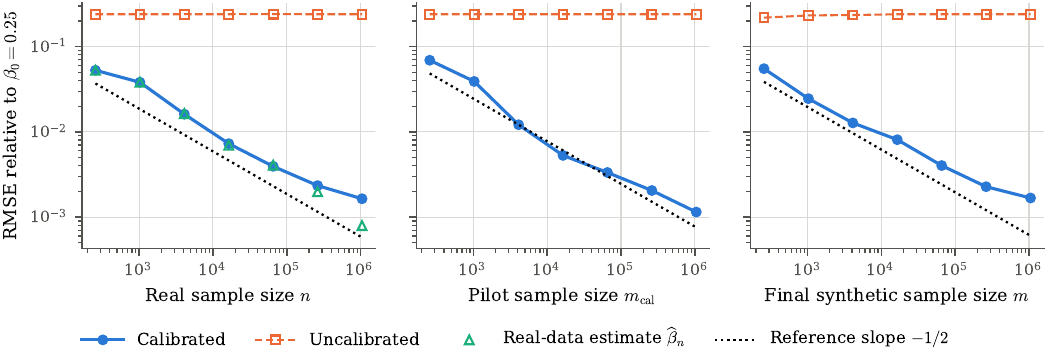}
    \caption{Simulation 4 - RMSE relative to $\beta_0$ against the sample size being increased, with both axes on logarithmic scales. The theoretical slope for the calibrated RMSE is $-1/2$ in each panel, and the observed slopes for $n$, $m_{\text{cal}}$, and $m$ are $-0.48$, $-0.53$, and $-0.45$, respectively.}
    \label{fig:sim4-main}
\end{figure}

\Cref{fig:sim4-main} shows that increasing the real sample size improves calibration by providing a more accurate target. Increasing the pilot size helps us estimate the adjustment needed to reach that target, while increasing the final synthetic sample size helps us estimate the coefficient of the calibrated distribution more accurately. The observed slopes are close to $-1/2$ in all three comparisons, consistent with the rates in \Cref{thm:calibration}.

\subsection{Simulation 5 for Remedy 3}\label{sec:sim5}

\Cref{thm:finite-plm} stated that if the real conditional means are sufficiently smooth, then Remedy~3 can smooth out irregular patterns in the generator's conditional means by constraining the downstream regressions. In Simulation 5, we assess this result for $\alpha\in\{1/4,1/2,1,2\}$, using real populations with the corresponding smoothness.

For each $\alpha$, we define a real population whose conditional means are $\alpha$-H\"older. Define $h_\alpha\in C^\alpha([0,1])$ by
\[
h_\alpha(z)=
\begin{cases}
|2z-1|^\alpha,&\alpha\in\{1/4,1/2,1\},\\
(2z-1)|2z-1|,&\alpha=2.
\end{cases}
\]
We draw $Z\sim\operatorname{Unif}[0,1]$ and, independently of $Z$, a residual pair $(U_X,U_Y)$ equal to $(1,-1)$ or $(-1,1)$ with equal probability. We also draw a random sign $S$, equal to $1$ or $-1$ with equal probability and independent of $(U_X,U_Y,Z)$. The real population $P_0^{(\alpha)}$ is defined by
\[
X=h_\alpha(Z)+U_X+S,\qquad
Y=h_\alpha(Z)+U_Y+S.
\]
Its conditional means are both $h_\alpha(Z)$. The opposite-sign residual pair contributes covariance $-1$, while the shared sign contributes covariance $1$, giving $\beta_0=0$. The synthetic population replaces $S$ in both coordinates with
\[
d_k(Z)=\operatorname{sign}\{\sin(2\pi kZ)\},
\]
so its observations are
\[
\widetilde X=h_\alpha(Z)+U_X+d_k(Z),\qquad
\widetilde Y=h_\alpha(Z)+U_Y+d_k(Z).
\]
As $k$ increases, the synthetic distribution approaches the real population in Wasserstein distance. \Cref{app:sim5-support} gives the coupling bound.

\begin{figure}
    \centering
    \includegraphics[width=0.7\linewidth]{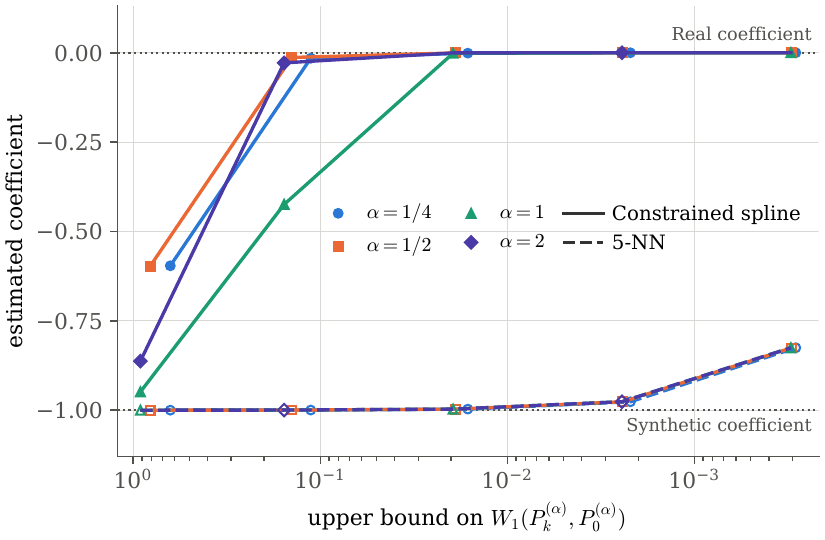}
    \caption{Simulation 5 - Mean estimated $\widetilde\beta$ against the upper bound on $W_1(P_k^{(\alpha)},P_0^{(\alpha)})$ under ``5-NN'' and ``constrained spline'' regressions.}
    \label{fig:sim5-main}
\end{figure}

We use frequencies $k\in\{1,8,64,512,4096\}$, with $m=400{,}000$ synthetic observations and 30 replications at every frequency. In each replication, we apply the 5-Nearest-Neighbor (5-NN) estimator~\Cref{eq:beta-synthetic} and the constrained spline estimator~\Cref{eq:beta-regularized} to the same synthetic sample. For the 5-NN estimator, we estimate both conditional means using equal-weight 5-NN regression. For the constrained spline estimator, we fit the piecewise-linear spline class defined in \Cref{app:nn-construction}, using $B=3$, $L=13$, and $C=2$. \Cref{fig:sim5-main} reports the mean coefficient estimates and Wasserstein coupling bounds. \Cref{app:sim5-support} gives the choice of $K$ and the fitting details.

\Cref{fig:sim5-main} shows that even when the generator introduces a genuine pattern in the synthetic data and a sufficiently adaptive regression learns this pattern, affecting the downstream coefficient estimate, using a constrained regression instead can recover the real coefficient, consistent with Remedy~3 and \Cref{thm:finite-plm}. We also note that greater smoothness of the real conditional means allows stronger restrictions on the fitted regressions, helping prevent them from following the generator's irregular patterns.

\section{Applications}\label{sec:applications}
We now examine the same failure and the effectiveness of the remedies in experiments based on real data from the California Housing dataset and the NHANES dataset.

\subsection{California Housing}\label{sec:housing}

The California Housing dataset consists of 20,640 census block groups from the 1990 U.S. Census, with each observation describing an area rather than an individual household. We take median house value as the outcome $Y$, median income as the predictor $X$, and latitude, longitude, and median house age as the covariates $Z$, and study whether the association between $X$ and $Y$ in the real data is preserved in the synthetic data.

For each real-data sample size $n\in\{500,2000,8000\}$, we draw a training sample. For No remedy, Remedy 2, and Remedy 3, we fit a joint denoising diffusion probabilistic model (DDPM; \citealp{ho2020}) and use the same synthetic sample. In Remedy 1, we fit a DDPM for $Z$, use boosted regression trees to estimate the conditional means of $X$ and $Y$ given $Z$, and a conditional DDPM for the residuals of $X$ and $Y$ given $Z$. In Remedy 2, we additionally apply the calibration procedure in \Cref{sec:calibration}, targeting $\widehat\beta_n$ with an independent synthetic pilot of size $m_{\rm cal}=m$ and using $b=0$ in~\Cref{eq:calibration-map}.

For No remedy, Remedy 1, and Remedy 2, we estimate the fitted conditional means using boosted regression trees fitted with scikit-learn's \texttt{HistGradientBoostingRegressor}, with settings given in \Cref{tab:housing-analysis-regression-settings}. For Remedy~3, the constrained spline and constrained NN implementations are defined in \Cref{cor:remedy3-implementations}. For Remedy 3, constraint parameters are selected from real development data using validation prediction MSE, so as to mimic expert understanding. In each case, we estimate the coefficient by residual regression as in~\Cref{eq:beta-synthetic} or~\Cref{eq:beta-regularized}, using five-fold cross-fitting and pooling the out-of-fold residuals. Since the population coefficient is unknown, we compare these estimates with $\widehat\beta_n$, the coefficient estimated from the $n$ real observations used to train the generator using the same boosted-tree regressions and five-fold procedure.

\begin{figure}[!h]
\centering
\includegraphics[width=0.9\linewidth]{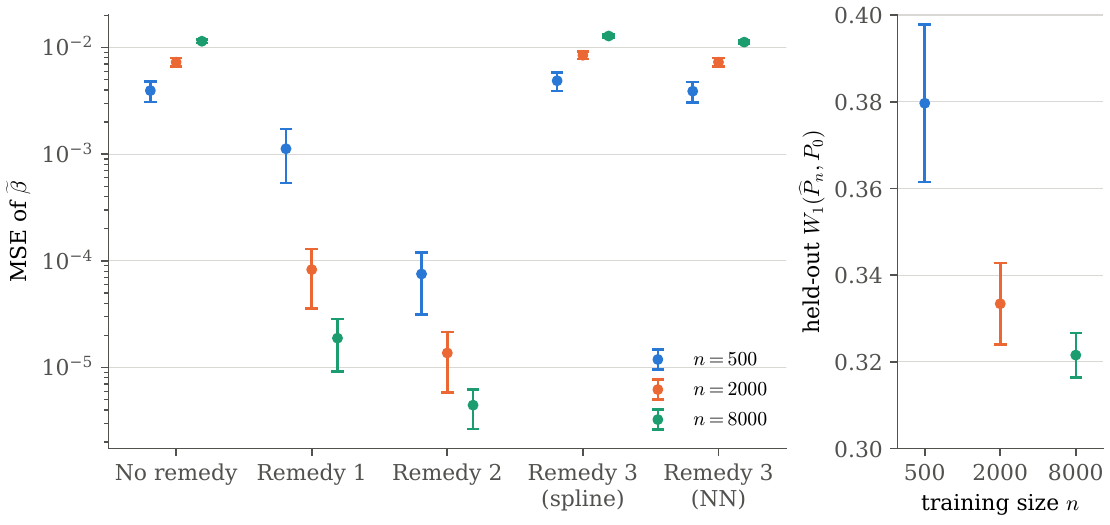}
\caption{California Housing, 30 replications at each training size $n$, with $m=20n$. In the left panel, each dot gives the mean of $(\widetilde\beta_{n,m}-\widehat\beta_n)^2$ across replications, plotted on a logarithmic vertical axis. In the right panel, each dot gives the mean held-out $W_1(\widehat P_n, P_0)$ for the joint generator at that training size. In both panels, bars show 95\% Monte Carlo intervals for the means and colors indicate training size.}
\label{fig:housing-observed}
\end{figure}

We repeat this procedure for 30 replications at each $n$. \Cref{fig:housing-observed} reports empirical $W_1$ between 5,000 observations generated by the uncalibrated joint DDPM and 5,000 held-out real observations, averaged over three comparisons per fitted model, and mean-square differences between synthetic-data coefficient estimates and $\widehat\beta_n$ at $m=20n$. The $W_1$ panel measures the joint DDPM, not the separate conditional generator or the calibrated distribution. 
\Cref{app:housing} gives the sampling, preprocessing, fitting, and evaluation details. Due to the possibility of memorization, we also perform checks to ensure performance of the downstream estimate is not simply due to overfitting in \Cref{app:housing_memorization}.

\Cref{fig:housing-observed} reports joint distributional discrepancy, measured by empirical $W_1$ against held-out real observations, and the mean squared difference between synthetic-data and real-data coefficient estimates, using $m=20n$. We observe that joint distributional discrepancy decreases as the training sample grows, while the No remedy analysis moves further from the corresponding real-data estimate. Thus, improved distributional accuracy is not accompanied by better preservation of the coefficient in this experiment. Meanwhile conditional generation substantially improves agreement for all sample sizes. Additionally, calibration comes closest to its intended target, $\widehat\beta_n$, due to its direct use of the real data estimate $\widehat \beta_n$. The constrained NN implementation of Remedy~3 gives a modest improvement over No remedy in the $n=500$ and $8000$ cases, whereas the constrained spline implementation increases the discrepancy, with both degrading with larger $n$. This may indicate that either the model used in the No remedy case was already sufficiently robust or that the type of bias Remedy~3 addresses was not the cause of the error. These results concern agreement with the real-data estimate, whose population accuracy is unknown.


\subsection{NHANES}\label{sec:nhanes}

The NHANES analysis cohort consists of 16,412 adults from the 2007--2018 survey cycles, with each observation describing an individual participant, which we take to be unweighted. We take HDL cholesterol and systolic blood pressure as the outcome $Y$ in separate analyses, body mass index and waist circumference as the predictors $X$, and age, sex, race/ethnicity, poverty-income ratio, physical activity, smoking, alcohol consumption, and survey cycle as the covariates $Z$, and study whether the associations between $X$ and $Y$ in the real data are preserved in the synthetic data. We repeat the procedure from \Cref{sec:housing}, with the only difference being the use of $4,000$ samples of synthetic and real data to evaluate $W_1$ distances and selected hyperparameters. Like before, additional details are available in \Cref{app:nhanes} and evaluations of memorization are in \Cref{app:nhanes-memorization}.

\begin{figure}[!h]
\centering
\includegraphics[width=0.9\linewidth]{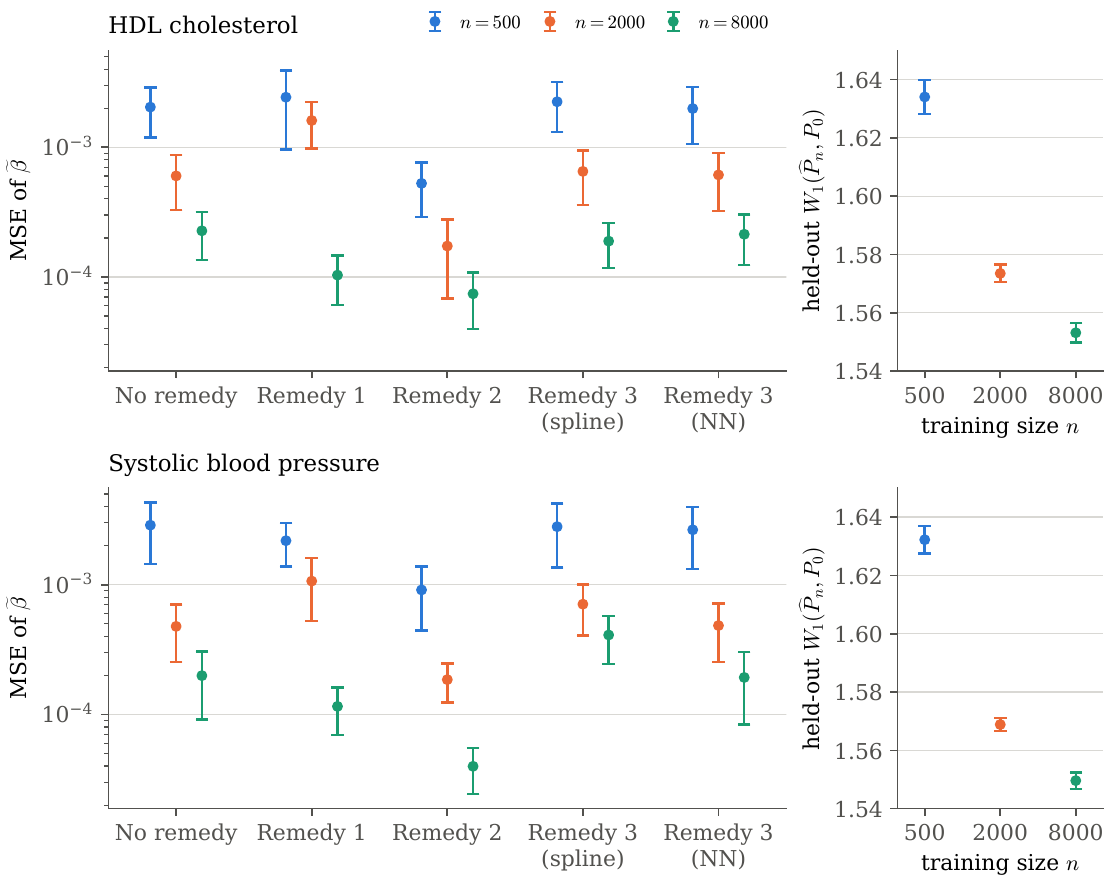}
\caption{NHANES, 30 replications at each training size $n$, with $m=20n$. The top row shows HDL cholesterol and the bottom row shows systolic blood pressure. In the left panels, each dot gives the mean of $\tfrac{1}{2}\|\widetilde\beta_{n,m}-\widehat\beta_n\|_2^2$ across replications, plotted on a logarithmic vertical axis. The factor of $1/2$ averages the squared errors of the BMI and waist circumference coefficients. In the right panels, each dot gives the mean held-out $W_1(\widehat P_n,P_0)$ for the joint generator, comparing 4,000 generated observations with 4,000 held-out real observations. Bars show 95\% Monte Carlo intervals for the means, and colors indicate training size.}
\label{fig:nhanes-observed}
\end{figure}

\Cref{fig:nhanes-observed} reports joint distributional discrepancy, measured by empirical $W_1$ against held-out real observations, and the mean squared difference between synthetic-data and real-data coefficient estimates, using $m=20n$. Unlike the Housing case, we observe that joint distributional discrepancy decreases between $n=500$ and $n=2000$ and then decreases slightly, while the No remedy analysis moves closer to the corresponding real-data estimate for both outcomes. Unlike Housing, conditional generation does not consistently improve agreement, with improvements at $n=8000$, but not uniformly at smaller sample sizes. Calibration again comes closest to its intended target, $\widehat\beta_n,$ due to its direct use of $\widehat\beta_n$ itself. Constrained NN regression improves agreement for both outcomes at $n=500$ and $n=8000$, but worsens it at $n=2000$; constrained spline regression also gives mixed results.

\section{Discussion}\label{sec:discussion}

We show that accurate recovery of the true data distribution need not necessarily lead to a valid downstream semiparametric regression, derive sharp rates translating distributional rate into parameter estimate rate under additional regularity, and study three remedies: conditional generation, calibration, and constrained regression. The three remedies intervene at different points in the synthetic-data pipeline and require different information from the data owner and downstream analyst.

Several limitations motivate future work. First, we focus the theory on continuous confounders. Extending the theory to categorical covariates would be greatly beneficial for the type of demographic data that involve privacy concerns. Second, we focus on point estimation. An important next step is to develop confidence intervals that account for both the uncertainty from fitting the generator to the original data and the variability from analyzing a finite synthetic sample. Third, the partially linear model is widely used in causal inference. When $X$ is a treatment, $\beta_0$ represents a treatment effect. A natural next step is to determine when causal analyses based on synthetic data yield the same conclusions as analyses of the original data. Finally, extending the analysis to fully nonparametric models would allow us to study function-valued targets, such as nonlinear exposure--response curves. A broader goal is to develop a unified framework that relates the distributional accuracy required of a generator to the statistical target being estimated.

\bibliographystyle{plainnat}
\bibliography{ref}

@article{zust2011integration,
  title={Integration of H{\"o}lder forms and currents in snowflake spaces},
  author={Z{\"u}st, Roger},
  journal={Calculus of variations and partial differential equations},
  volume={40},
  number={1},
  pages={99--124},
  year={2011},
  publisher={Springer}
}

@book{ledoux1991probability,
  title={Probability in Banach Spaces: isoperimetry and processes},
  author={Ledoux, Michel and Talagrand, Michel},
  volume={23},
  year={1991},
  publisher={Springer}
}

@article{bach2022doubleml,
  title={Doubleml-an object-oriented implementation of double machine learning in python},
  author={Bach, Philipp and Chernozhukov, Victor and Kurz, Malte S and Spindler, Martin},
  journal={Journal of Machine Learning Research},
  volume={23},
  number={53},
  pages={1--6},
  year={2022}
}

@article{angelopoulos2023prediction,
  title={Prediction-powered inference},
  author={Angelopoulos, Anastasios N and Bates, Stephen and Fannjiang, Clara and Jordan, Michael I and Zrnic, Tijana},
  journal={Science},
  volume={382},
  number={6671},
  pages={669--674},
  year={2023},
  publisher={American Association for the Advancement of Science}
}

@inproceedings{meehan2020non,
  title={A non-parametric test to detect data-copying in generative models},
  author={Meehan, Casey and Chaudhuri, Kamalika and Dasgupta, Sanjoy},
  booktitle={International conference on artificial intelligence and statistics},
  year={2020}
}

@article{snoke2018general,
  title={General and specific utility measures for synthetic data},
  author={Snoke, Joshua and Raab, Gillian M and Nowok, Beata and Dibben, Chris and Slavkovic, Aleksandra},
  journal={Journal of the Royal Statistical Society Series A: Statistics in Society},
  volume={181},
  number={3},
  pages={663--688},
  year={2018},
  publisher={Oxford University Press}
}

@article{tao2026beyond,
  title={Beyond Distributional Fidelity: Causal-Penalized Diffusion for Synthetic Tabular Data},
  author={Tao, Lan and He, Yongxian and Xu, Shirong and Ouyang, Yidong and Cheng, Guang},
  journal={arXiv preprint arXiv:2610.11407},
  year={2026}
}

@article{chao2023statistical,
  title={Statistical estimation under distribution shift: Wasserstein perturbations and minimax theory},
  author={Chao, Patrick and Dobriban, Edgar},
  journal={arXiv e-prints},
  pages={arXiv--2308},
  year={2023}
}

@article{jackson2026reward,
  title={Reward-Guided Generation Improves the Scientific Utility of Synthetic Biomedical Data},
  author={Jackson, Nicholas J and Espinosa-Dice, Natalia and Yan, Chao and Malin, Bradley A},
  journal={medRxiv},
  year={2026}
}

@article{decruyenaere2024debiasing,
  title={Debiasing synthetic data generated by deep generative models},
  author={Decruyenaere, Alexander and Dehaene, Heidelinde and Rabaey, Paloma and Polet, Christiaan and Decruyenaere, Johan and Demeester, Thomas and Vansteelandt, Stijn},
  journal={Advances in Neural Information Processing Systems},
  volume={37},
  pages={41539--41576},
  year={2024}
}

@article{liu2025wasserstein,
  title={Wasserstein distributionally robust nonparametric regression},
  author={Liu, Changyu and Jiao, Yuling and Wang, Junhui and Huang, Jian},
  journal={arXiv preprint arXiv:2505.07967},
  year={2025}
}

@article{teo2025generative,
  title={Generative artificial intelligence in medicine},
  author={Teo, Zhen Ling and Thirunavukarasu, Arun James and Elangovan, Kabilan and Cheng, Haoran and Moova, Prasanth and Soetikno, Brian and Nielsen, Christopher and Pollreisz, Andreas and Ting, Darren Shu Jeng and Morris, Robert JT and others},
  journal={Nature medicine},
  volume={31},
  number={10},
  pages={3270--3282},
  year={2025},
  publisher={Nature Publishing Group US, New York}
}

@article{beaulieu2019privacy,
  title={Privacy-preserving generative deep neural networks support clinical data sharing},
  author={Beaulieu-Jones, Brett K and Wu, Zhiwei Steven and Williams, Chris and Lee, Ran and Bhavnani, Sanjeev P and Byrd, James Brian and Greene, Casey S},
  journal={Circulation: Cardiovascular Quality and Outcomes},
  volume={12},
  number={7},
  pages={e005122},
  year={2019},
  publisher={Lippincott Williams \& Wilkins, Hagerstown, MD}
}

@article{yoon2023ehr,
  title={EHR-Safe: generating high-fidelity and privacy-preserving synthetic electronic health records},
  author={Yoon, Jinsung and Mizrahi, Michel and Ghalaty, Nahid Farhady and Jarvinen, Thomas and Ravi, Ashwin S and Brune, Peter and Kong, Fanyu and Anderson, Dave and Lee, George and Meir, Arie and others},
  journal={NPJ digital medicine},
  volume={6},
  number={1},
  pages={141},
  year={2023},
  publisher={Nature Publishing Group UK, London}
}

@article{theodorou2023synthesize,
  title={Synthesize high-dimensional longitudinal electronic health records via hierarchical autoregressive language model},
  author={Theodorou, Brandon and Xiao, Cao and Sun, Jimeng},
  journal={Nature communications},
  volume={14},
  number={1},
  pages={5305},
  year={2023},
  publisher={Nature Publishing Group UK, London}
}

@article{marino2025medical,
  title={Medical data sharing and synthetic clinical data generation--maximizing biomedical resource utilization and minimizing participant re-identification risks},
  author={Marino, Simeone and Cassidy, Ruth and Nanni, Joseph and Wang, Yuxuan and Liu, Yipeng and Tang, Mingyi and Yuan, Yuan and Chen, Toby and Sinha, Anik and Pandian, Balaji and others},
  journal={NPJ digital medicine},
  volume={8},
  number={1},
  pages={526},
  year={2025},
  publisher={Nature Publishing Group UK, London}
}

@article{jean2024unlocking,
  title={Unlocking biomedical data sharing: A structured approach with digital twins and artificial intelligence (AI) for open health sciences},
  author={Jean-Quartier, Claire and Stryeck, Sarah and Thien, Alexander and Vrella, Burim and Kleinschuster, Jeremias and Spreitzer, Emil and Wali, Mojib and Mueller, Heimo and Holzinger, Andreas and Jeanquartier, Fleur},
  journal={Digital Health},
  volume={10},
  pages={20552076241271769},
  year={2024},
  publisher={SAGE Publications, Sage UK: London, England}
}

@article{thangaraj2026novel,
  title={A novel digital twin strategy to examine the implications of randomized clinical trials for real-world populations},
  author={Thangaraj, Phyllis M and Shankar, Sumukh Vasisht and Huang, Sicong and Nadkarni, Girish N and Mortazavi, Bobak J and Oikonomou, Evangelos K and Khera, Rohan},
  journal={npj Digital Medicine},
  volume={9},
  number={1},
  pages={329},
  year={2026},
  publisher={Nature Publishing Group UK, London}
}

@article{dumont2021overcoming,
  title={Overcoming barriers to data sharing with medical image generation: a comprehensive evaluation},
  author={DuMont Sch{\"u}tte, August and Hetzel, J{\"u}rgen and Gatidis, Sergios and Hepp, Tobias and Dietz, Benedikt and Bauer, Stefan and Schwab, Patrick},
  journal={NPJ digital medicine},
  volume={4},
  number={1},
  pages={141},
  year={2021},
  publisher={Nature Publishing Group UK, London}
}

@article{mwigereri2025synthetic,
  title={Synthetic data generation of health and demographic surveillance systems data: a case study in a low-and middle-income country},
  author={Mwigereri, Dorcas G and Kamotho, Nigel T and Waljee, Akbar K and Rego, Ryan T and Weinheimer-Haus, Eileen M and Alarakhiya, Farhana and Ngugi, Anthony K and Price, W Nicholson and Zhu, Ji and Wong, Stephen Peter and others},
  journal={JAMIA open},
  volume={8},
  number={6},
  pages={ooaf137},
  year={2025},
  publisher={Oxford University Press}
}

@article{deming1940least,
  title={On a least squares adjustment of a sampled frequency table when the expected marginal totals are known},
  author={Deming, W Edwards and Stephan, Frederick F},
  journal={The Annals of Mathematical Statistics},
  volume={11},
  number={4},
  pages={427--444},
  year={1940},
  publisher={JSTOR}
}

@article{bartlett2021deep,
  title={Deep learning: a statistical viewpoint},
  author={Bartlett, Peter L. and Montanari, Andrea and Rakhlin, Alexander},
  journal={Acta Numerica},
  volume={30},
  pages={87--201},
  year={2021},
  doi={10.1017/S0962492921000027}
}

@inproceedings{anil2019sorting,
  title={Sorting out Lipschitz function approximation},
  author={Anil, Cem and Lucas, James and Grosse, Roger},
  booktitle={International conference on machine learning},
  pages={291--301},
  year={2019},
  organization={PMLR}
}

@article{liang2021well,
  title={How well generative adversarial networks learn distributions},
  author={Liang, Tengyuan},
  journal={Journal of Machine Learning Research},
  volume={22},
  number={228},
  pages={1--41},
  year={2021}
}

@article{huang2022error,
  title={An error analysis of generative adversarial networks for learning distributions},
  author={Huang, Jian and Jiao, Yuling and Li, Zhen and Liu, Shiao and Wang, Yang and Yang, Yunfei},
  journal={Journal of machine learning research},
  volume={23},
  number={116},
  pages={1--43},
  year={2022}
}

@article{mbacke2023statistical,
  title={Statistical guarantees for variational autoencoders using pac-bayesian theory},
  author={Mbacke, Sokhna Diarra and Clerc, Florence and Germain, Pascal},
  journal={Advances in Neural Information Processing Systems},
  volume={36},
  pages={56903--56915},
  year={2023}
}

@article{stephanovitch2024wasserstein,
  title={Wasserstein generative adversarial networks are minimax optimal distribution estimators},
  author={St{\'e}phanovitch, Arthur and Aamari, Eddie and Levrard, Cl{\'e}ment},
  journal={The Annals of Statistics},
  volume={52},
  number={5},
  pages={2167--2193},
  year={2024},
  publisher={Institute of Mathematical Statistics}
}

@article{puchkin2024rates,
  title={Rates of convergence for density estimation with generative adversarial networks},
  author={Puchkin, Nikita and Samsonov, Sergey and Belomestny, Denis and Moulines, Eric and Naumov, Alexey},
  journal={Journal of Machine Learning Research},
  volume={25},
  number={29},
  pages={1--47},
  year={2024}
}

@book{koltchinskii2011oracle,
  title={Oracle inequalities in empirical risk minimization and sparse recovery problems: Ecole D’Et{\'e} de Probabilit{\'e}s de Saint-Flour XXXVIII-2008},
  author={Koltchinskii, Vladimir},
  year={2011},
  publisher={Springer}
}

@book{de1978practical,
  title={A practical guide to splines},
  author={De Boor, Carl},
  volume={27},
  year={1978},
  publisher={springer, New York}
}

@article{liu2022optimal,
  title={Optimal nonparametric inference via deep neural network},
  author={Liu, Ruiqi and Boukai, Ben and Shang, Zuofeng},
  journal={Journal of Mathematical Analysis and Applications},
  volume={505},
  number={2},
  pages={125561},
  year={2022},
  publisher={Elsevier}
}

@inproceedings{ho2020,
  author = {Ho, Jonathan and Jain, Ajay and Abbeel, Pieter},
  title = {Denoising Diffusion Probabilistic Models},
  booktitle = {Advances in Neural Information Processing Systems},
  volume = {33},
  pages = {6840--6851},
  year = {2020},
  url = {https://arxiv.org/abs/2006.11239}
}

@inproceedings{oko2023,
  author = {Oko, Kazusato and Akiyama, Shunta and Suzuki, Taiji},
  title = {Diffusion Models Are Minimax Optimal Distribution Estimators},
  booktitle = {Proceedings of the 40th International Conference on Machine Learning},
  series = {Proceedings of Machine Learning Research},
  volume = {202},
  pages = {26517--26582},
  year = {2023},
  url = {https://proceedings.mlr.press/v202/oko23a.html}
}

@article{robinson1988,
  author = {Robinson, Peter M.},
  title = {Root-{$N$}-Consistent Semiparametric Regression},
  journal = {Econometrica},
  volume = {56},
  number = {4},
  pages = {931--954},
  year = {1988},
  doi = {10.2307/1912705}
}

@article{chernozhukov2018,
  author = {Chernozhukov, Victor and Chetverikov, Denis and Demirer, Mert and Duflo, Esther and Hansen, Christian and Newey, Whitney and Robins, James},
  title = {Double/Debiased Machine Learning for Treatment and Structural Parameters},
  journal = {The Econometrics Journal},
  volume = {21},
  number = {1},
  pages = {C1--C68},
  year = {2018},
  doi = {10.1111/ectj.12097}
}

@misc{decruyenaere2025,
  author = {Decruyenaere, Alexander and Dehaene, Heidelinde and Rabaey, Paloma and Polet, Christiaan and Decruyenaere, Johan and Demeester, Thomas and Vansteelandt, Stijn},
  title = {Debiasing Synthetic Data Generated by Deep Generative Models},
  year = {2025},
  howpublished = {arXiv:2411.04216, version 2},
  note = {Revised January 15, 2025. Conference version in Advances in Neural Information Processing Systems 37 (2024)},
  url = {https://arxiv.org/abs/2411.04216}
}

@book{henderson2015applied,
  title={Applied nonparametric econometrics},
  author={Henderson, Daniel J and Parmeter, Christopher F},
  year={2015},
  publisher={Cambridge University Press}
}

\appendix
\crefalias{section}{appendix}
\crefalias{subsection}{appendix}


\section*{Appendix}
\setcounter{table}{0}
\renewcommand{\thetable}{S\arabic{table}}

\section{Code Availability}\label{apdx:code}

    All code for running the simulations and experiments and generating all figures is available at: \url{https://github.com/kcwang11/DownstreamSynthetic}.

\section{Proofs}\label{app:plm}

Throughout this appendix, $P_0$ denotes the real law and $\widehat P_n$ denotes the learned law based on $n$ samples. Population arguments involving the trained generator are applied conditionally on the training data, and the conditioning is removed at the end.

A fitted conditional expectation is written as $\widehat\E(X\mid Z)$ or $\widehat\E(Y\mid Z)$; when cross-fitting is relevant, the fold is stated in the proof. Recall that for any law $R$ with positive definite residual covariance matrix $\Sigma(R)$,
\begin{equation}
\beta(R)=
\Sigma(R)^{-1}\E_R[(X-\E_R[X\mid Z])(Y-\E_R[Y\mid Z])].
\end{equation}
The bounds below are uniform whenever the constants in the assumptions and $d_X$ are fixed. We also repeatedly use the following elementary consequence of boundedness: if
$\lambda_{\min}\{\Sigma(R)\}\geq\kappa$ and $|Y|\leq B$, then Cauchy--Schwarz and the least-squares property give
\[
\kappa\|\beta(R)\|_2^2
\leq\beta(R)^\top\Sigma(R)\beta(R)
\leq\E_R[(Y-\E_R[Y\mid Z])^2]\leq B^2,
\]
and hence $\|\beta(R)\|_2\leq B/\sqrt\kappa$.

\subsection{Proof of \Cref{thm:failure}}\label{app:failure}

\begin{proof}[Proof of \Cref{thm:failure}]
We first take $d_X=1$. Fix $a\in(0,1)$ and an integer $k\geq1$. We construct two distributions on
\[
(X,Y,Z)\in\{-1,1\}^2\times[0,1].
\]

\noindent\textbf{Step 1: define the synthetic distribution.}
To draw one observation from the synthetic distribution $P_k$, first draw
\[
Z\sim \operatorname{Unif}[0,1].
\]
Then, after observing $Z=z$, draw $X$ and $Y$ independently from $\{-1,1\}$ with
\[
P_k(X=1\mid Z=z)
=
\frac{1+a\sin(2\pi kz)}{2},\qquad
P_k(Y=1\mid Z=z)
=
\frac{1+a\sin(2\pi kz)}{2}.
\]
Thus $P_k$ is the probability law of the random triple $(X,Y,Z)$ generated by this procedure. Because $X$ and $Y$ are independent conditional on $Z=z$,
\[
P_k(X=x,Y=y\mid Z=z)
=
\frac14
\{1+ax\sin(2\pi kz)\}
\{1+ay\sin(2\pi kz)\},
\qquad x,y\in\{-1,1\}.
\]

\noindent\textbf{Step 2: define the real distribution.}
To draw one observation from the real distribution $P_0$, first draw
\[
Z\sim \operatorname{Unif}[0,1].
\]
Independently of $Z$, draw $(X,Y)\in\{-1,1\}^2$ according to
\[
P_0(X=x,Y=y)
=
\frac14
\left\{1+\frac{a^2}{2}xy\right\}.
\]
Thus, under $P_0$, the distribution of $(X,Y)$ does not depend on $Z$. As long as $a<1$, all four values of $(X,Y)$ have probabilities bounded away from zero under both distributions.

\noindent\textbf{Step 3: compute the two population coefficients.}
Under $P_0$,
\[
\beta(P_0)
=
\frac{
\E_{P_0}\!\left[
\bigl(X-\E_{P_0}[X\mid Z]\bigr)
\bigl(Y-\E_{P_0}[Y\mid Z]\bigr)
\right]
}{
\E_{P_0}\!\left[
\bigl(X-\E_{P_0}[X\mid Z]\bigr)^2
\right]
}.
\]
We first derive
\[
P_0(X=x\mid Z=z)=\frac12,
\qquad
P_0(Y=y\mid Z=z)=\frac12,
\qquad
x,y\in\{-1,1\},
\]
and thus
\[
\E_{P_0}[X\mid Z]=0,
\qquad
\E_{P_0}[Y\mid Z]=0.
\]
Therefore
\[
\beta(P_0)
=
\frac{\E_{P_0}[XY]}{\E_{P_0}[X^2]}.
\]
We can show that
\[
\begin{aligned}
\E_{P_0}[XY]
&=
\E_{P_0}\!\left[X\,\E_{P_0}[Y\mid X]\right]
=
\E_{P_0}\!\left[X\left(\frac{a^2}{2}X\right)\right]
=
\frac{a^2}{2}\E_{P_0}[X^2]
=
\frac{a^2}{2},\\
\E_{P_0}[X^2]
&=
P_0(X=1)\cdot 1^2
+
P_0(X=-1)\cdot (-1)^2
=
1.
\end{aligned}
\]
Hence
\[
{\beta(P_0)=\frac{a^2}{2}}.
\]
Under $P_k$,
\[
\beta(P_k)
=
\frac{
\E_{P_k}\!\left[
\bigl(X-\E_{P_k}[X\mid Z]\bigr)
\bigl(Y-\E_{P_k}[Y\mid Z]\bigr)
\right]
}{
\E_{P_k}\!\left[
\bigl(X-\E_{P_k}[X\mid Z]\bigr)^2
\right]
}.
\]
Since $X$ and $Y$ are independent conditional on $Z$,
\[
\begin{aligned}
&~~~~\E_{P_k}\!\left[
\bigl(X-\E_{P_k}[X\mid Z]\bigr)
\bigl(Y-\E_{P_k}[Y\mid Z]\bigr)
\right] \\
&=
\E_{P_k}\!\left[
\E_{P_k}\!\left[
X-\E_{P_k}[X\mid Z]
\mid Z
\right]
\E_{P_k}\!\left[
Y-\E_{P_k}[Y\mid Z]
\mid Z
\right]
\right]
=
0.
\end{aligned}
\]
Also,
\[
\begin{aligned}
\E_{P_k}\!\left[
\bigl(X-\E_{P_k}[X\mid Z]\bigr)^2
\right]
&=
\E_{P_k}\!\left[
\E_{P_k}[X^2\mid Z]
-
\E_{P_k}[X\mid Z]^2
\right] \\
&=
\E_{P_k}\!\left[
1-a^2\sin^2(2\pi kZ)
\right]
=
1-\frac{a^2}{2}
>0.
\end{aligned}
\]
Hence,
\[
{\beta(P_k)=0}.
\]

\noindent\textbf{Step 4: show that $W_\infty(P_0,P_k)\le 1/k$.}
We first note that the distribution of $(X,Y)$ is the same under $P_0$ and $P_k$. Consequently, we can construct our coupling by only changing $Z$. That is, construct a map
\[
(X,Y,Z)\longmapsto (X,Y,Z').
\]
For each $(x,y)\in\{-1,1\}^2$, let
\[
F_{k,x,y}(t)
=
P_k(Z\le t\mid X=x,Y=y),
\qquad t\in[0,1].
\]
Since under $P_0$, $Z\mid(X=x,Y=y)\sim\operatorname{Unif}[0,1]$, define
\[
Z'
=
F_{k,X,Y}^{-1}(Z).
\]
Conditional on $X=x$ and $Y=y$, the constructed law of $Z'$ is the conditional law of $Z$ under $P_k$, which assigns mass $1/k$ to each interval
\[
I_j=\left[\frac{j}{k},\frac{j+1}{k}\right],
\qquad j=0,\ldots,k-1.
\]
Hence
\[
F_{k,x,y}\!\left(\frac{j}{k}\right)=\frac{j}{k},
\qquad
F_{k,x,y}\!\left(\frac{j+1}{k}\right)=\frac{j+1}{k}.
\]
Therefore, if $Z\in I_j$, then
\[
Z'=F_{k,x,y}^{-1}(Z)\in I_j,
\]
and consequently
\[
|Z-Z'|\le \frac1k.
\]
Since the coupling leaves $X$ and $Y$ unchanged and satisfies
\[
|Z-Z'|\le \frac1k
\]
almost surely, the displacement of the coupled points is at most $1/k$. Therefore,
\[
W_\infty(P_0,P_k)\le \frac1k.
\]

\noindent \textbf{Step 5: choose the sequence and conclude.}
Let $r_n\downarrow0$ be arbitrary, and set
\[
k_n=\left\lceil r_n^{-1}\right\rceil,
\qquad
\widehat P_n=P_{k_n}.
\]
By Step 4,
\[
W_\infty(P_0,\widehat P_n)
=
W_\infty(P_0,P_{k_n})
\le
\frac1{k_n}
\le
r_n.
\]
By Step 3,
\[
\beta(\widehat P_n)=\beta(P_{k_n})=0,
\qquad
\beta(P_0)=\frac{a^2}{2}.
\]
Hence for every $n$,
\[
\beta(\widehat P_n)-\beta(P_0)
=
-\frac{a^2}{2}.
\]
If the synthetic estimator is consistent for the coefficient under its own learned law, so that
\[
\widetilde\beta_{n,m}-\beta(\widehat P_n)\longrightarrow_p 0,
\]
then
\[
\begin{aligned}
\widetilde\beta_{n,m}-\beta(P_0)
&=
\bigl\{\widetilde\beta_{n,m}-\beta(\widehat P_n)\bigr\}
+
\bigl\{\beta(\widehat P_n)-\beta(P_0)\bigr\}\\
&=
\bigl\{\widetilde\beta_{n,m}-\beta(\widehat P_n)\bigr\}
-\frac{a^2}{2}\\
&\longrightarrow_p
-\frac{a^2}{2}.
\end{aligned}
\]
For any fixed $d_X>1$, the proof extends by taking
$X_{(2)},\ldots,X_{(d_X)}$ to be mutually independent,
nondegenerate random variables independent of $(X_{(1)},Y,Z)$,
such as independent $\operatorname{Unif}(0,1)$ variables.

\end{proof}

\subsection{Proof of \Cref{thm:sharp-plm}}\label{app:sharp-plm}
\begin{proof}[Proof of \Cref{thm:sharp-plm}]
\Cref{thm:sharp-plm} gives an error bound on the synthetic estimator: $\widetilde\beta_{n,m}-\beta_0.$ Recalling that $\beta_0 = \beta(P_0),$ we derive the bound by splitting the error into two terms: 
\[
\widetilde\beta_{n,m}-\beta_0
=
\underbrace{
\widetilde\beta_{n,m}-\beta(\widehat P_n)
}_{\text{synthetic-sample error}}
+
\underbrace{
\beta(\widehat P_n)-\beta(P_0)
}_{\text{distribution-transfer error}}.
\]
The first term comes from the fact that $\widetilde\beta_{n,m}$ is learned from $\widehat P_n$ by fitting a model on a finite sample of size $m$ from $\widehat P_n,$ which does not perfectly match the exact parameter $\beta(\widehat P_n).$ 
The second term is due to the error in learning the distribution $\widehat P_n.$ Because $\widehat P_n$ is learned from a finite sample $n$ of real data, $\widehat P_n \neq P_0,$ there will be some error in $\beta(\widehat P_n)-\beta(P_0).$ We will show that this error resulting from the distribution can be controlled if either $W_1(\widehat P_n, P_0)$ or $\TV(\widehat P_n, P_0)$ is controlled, leading to the two forms of the result. Then, the theorem can be proven in four steps:

\begin{itemize}
    \item Step 1: Show that $\widetilde\beta_{n,m}-\beta(\widehat P_n) = O_p(m^{-1/2})$ under \Crefrange{ass:A1}{ass:A3}.

    \item Step 2: Show that $\beta(\widehat P_n) - \beta(P_0) = O_p(r_n)$ under \Cref{ass:A4a,ass:A1}

    \item Step 3: Show that 
        \[
            \beta(\widehat P_n)-\beta(P_0)
            =
            \begin{cases}
            O_p\!\left(r_n^{2\alpha/(1+\alpha)}\right),
            &0<\alpha\leq1,\\[2pt]
            O_p(r_n),
            &\alpha>1,
            \end{cases}
        \]
        under \Cref{ass:A4b}.

    \item Step 4: Show that these rates are sharp under \Crefrange{ass:A1}{ass:A3} and \Cref{ass:A4a}, and again for \Crefrange{ass:A1}{ass:A3} and \Cref{ass:A4b}.
\end{itemize}

\noindent\textbf{Step 1: Show that $\widetilde\beta_{n,m}-\beta(\widehat P_n) = O_p(m^{-1/2})$ under \Crefrange{ass:A1}{ass:A3}.} Recall that
\[
\begin{aligned}
\widetilde\beta_{n,m}
={}&
\underbrace{
    \left\{
    \sum_{i=1}^m
    [\widetilde X_i-\widehat\E_{-i}(X\mid\widetilde Z_i)]
    [\widetilde X_i-\widehat\E_{-i}(X\mid\widetilde Z_i)]^{\top}
    \right\}^{-1}
}_\text{Term (i)}
\underbrace{
    \sum_{i=1}^m
    [\widetilde X_i-\widehat\E_{-i}(X\mid\widetilde Z_i)]
    [\widetilde Y_i-\widehat\E_{-i}(Y\mid\widetilde Z_i)]
    }_\text{Term (ii)}
.
\end{aligned}
\]
First consider Term (i). We may expand the following:
\[\begin{aligned}
\widetilde X_i-\widehat\E_{-i}(X\mid\widetilde Z_i) &= 
\underbrace{
\left(\widetilde X_i-\E_{\widehat P_n}(X\mid\widetilde Z_i)\right)
}_{R_{1i}}
+
\underbrace{
\left(\E_{\widehat P_n}(X\mid\widetilde Z_i)-\widehat\E_{-i}(X\mid\widetilde Z_i)\right)
}_{R_{2i}}\\
    \text{Term (i)} 
    &= \left\{
    \sum_{i=1}^m [R_{1i} + R_{2i}][R_{1i} + R_{2i}]^{\top}
    \right\}^{-1} \\
    &= \left\{
    \sum_{i=1}^m \left[R_{1i}R_{1i}^\top + R_{1i}R_{2i}^\top + R_{2i}R_{1i}^\top + R_{2i}R_{2i}^\top\right]
    \right\}^{-1}
\end{aligned}\]
Then suppose that the first fold contains the indices $1,\ldots,m_1$. Conditional on $\widehat P_n$ and the second fold, the observations in the first fold are independent. Taking the expectations below with the fitted regression held fixed, we have
\[
\begin{aligned}
    \frac{1}{m_1}\sum_{i=1}^{m_1} R_{1i}R_{1i}^\top
    &= \Sigma(\widehat P_n) + O_p(m^{-1/2}),\\
    \frac{1}{m_1}\sum_{i=1}^{m_1} R_{1i}R_{2i}^\top
    &= \E_{\widehat P_n}[R_{1i}R_{2i}^\top] + O_p(m^{-1/2})
    = 0 + O_p(m^{-1/2}),\\
    \frac{1}{m_1}\sum_{i=1}^{m_1} R_{2i}R_{1i}^\top
    &= \E_{\widehat P_n}[R_{2i}R_{1i}^\top] + O_p(m^{-1/2})
    = 0 + O_p(m^{-1/2}),\\
    \frac{1}{m_1}\sum_{i=1}^{m_1} R_{2i}R_{2i}^\top
    &= \E_{\widehat P_n}[R_{2i}R_{2i}^\top] + O_p(m^{-1/2})
    = o_p(m^{-1/2}) + O_p(m^{-1/2}).
\end{aligned}
\]
Because of \Cref{ass:A1,ass:A2}, the variance of each term is finite, allowing us to write $\frac{1}{m_1}\sum_{i=1}^{m_1} RR^\top = \E(RR^\top) + O_p(m^{-1/2})$. The two cross expectations vanish because $\E_{\widehat P_n}[R_{1i}\mid\widetilde Z_i]=0$ and $R_{2i}$ is fixed given $\widetilde Z_i$ and the training fold. In the last line, $\|\E_{\widehat P_n}[R_{2i}R_{2i}^\top]\|_2\leq \E_{\widehat P_n}[\|R_{2i}\|_2^2]$. The right-hand side is the squared $L^2$ error of the fitted regression for $X$, which is $o_p(m^{-1/2})$ by \Cref{ass:A3}. Thus, we may combine the folds by taking:
\[
\begin{aligned}
    \sum_{i=1}^{m_1}
    [\widetilde X_i-\widehat\E_{-i}(X\mid\widetilde Z_i)]
    [\widetilde X_i-\widehat\E_{-i}(X\mid\widetilde Z_i)]^{\top}&= m_1\Sigma(\widehat P_n) + O_p(m_1^{1/2}),\\
    \sum_{i=1}^{m}
    [\widetilde X_i-\widehat\E_{-i}(X\mid\widetilde Z_i)]
    [\widetilde X_i-\widehat\E_{-i}(X\mid\widetilde Z_i)]^{\top}&= (m_1+m_2)\Sigma(\widehat P_n) + O_p(m_1^{1/2} + m_2^{1/2}) \\
    &= m\Sigma(\widehat P_n) + O_p(m^{1/2}).
\end{aligned}
\]
By \Cref{ass:A1}, the smallest eigenvalue of $\Sigma(\widehat P_n)$ is bounded below by a fixed $\kappa>0$, so matrix inversion is locally Lipschitz with a constant independent of $n$. Thus
\[
\text{Term (i)}
=
\frac{1}{m}\left\{\Sigma(\widehat P_n)+O_p(m^{-1/2})\right\}^{-1}
=
\frac{1}{m}\left\{\Sigma(\widehat P_n)^{-1}+O_p(m^{-1/2})\right\}.
\]
Now we look at Term (ii). We use the same trick and write
\[
\begin{aligned}
\widetilde X_i-\widehat\E_{-i}(X\mid\widetilde Z_i) &= 
\underbrace{
\left(\widetilde X_i-\E_{\widehat P_n}(X\mid\widetilde Z_i)\right)
}_{R_{1i}}
+
\underbrace{
\left(\E_{\widehat P_n}(X\mid\widetilde Z_i)-\widehat\E_{-i}(X\mid\widetilde Z_i)\right)
}_{R_{2i}}\\
\widetilde Y_i-\widehat\E_{-i}(Y\mid\widetilde Z_i) &=
\underbrace{
\left(\widetilde Y_i-\E_{\widehat P_n}(Y\mid\widetilde Z_i)\right)
}_{G_{1i}}
+
\underbrace{
\left(\E_{\widehat P_n}(Y\mid\widetilde Z_i)-\widehat\E_{-i}(Y\mid\widetilde Z_i)\right)
}_{G_{2i}},
\end{aligned}
\]
which lets us expand Term (ii) as
\[
    \text{Term (ii)}
    = \sum_{i=1}^m (R_{1i}+R_{2i})(G_{1i}+G_{2i})
    = \sum_{i=1}^m \left(R_{1i}G_{1i}+R_{1i}G_{2i}+R_{2i}G_{1i}+R_{2i}G_{2i}\right).
\]
Then suppose that the first fold contains the indices $1,\ldots,m_1$. Conditional on $\widehat P_n$ and the second fold, the observations in the first fold are independent. Taking the expectations below with the fitted regressions held fixed, we have
\[
\begin{aligned}
    \frac{1}{m_1}\sum_{i=1}^{m_1} R_{1i}G_{1i}
    &= \Sigma(\widehat P_n)\beta(\widehat P_n) + O_p(m^{-1/2}),\\
    \frac{1}{m_1}\sum_{i=1}^{m_1} R_{1i}G_{2i}
    &= \E_{\widehat P_n}[R_{1i}G_{2i}] + O_p(m^{-1/2})
    = 0 + O_p(m^{-1/2}),\\
    \frac{1}{m_1}\sum_{i=1}^{m_1} R_{2i}G_{1i}
    &= \E_{\widehat P_n}[R_{2i}G_{1i}] + O_p(m^{-1/2})
    = 0 + O_p(m^{-1/2}),\\
    \frac{1}{m_1}\sum_{i=1}^{m_1} R_{2i}G_{2i}
    &= \E_{\widehat P_n}[R_{2i}G_{2i}] + O_p(m^{-1/2})
    = o_p(m^{-1/2}) + O_p(m^{-1/2}).
\end{aligned}
\]
\Cref{ass:A1,ass:A2} again allow us to write each $\frac{1}{m_1}\sum_{i=1}^{m_1} RG^\top = \E(RG^\top) + O_p(m^{-1/2})$. The two cross expectations vanish because, with the fitted regressions held fixed, $R_{2i}$ and $G_{2i}$ are functions of $\widetilde Z_i$, and $\E_{\widehat P_n}[R_{1i}\mid\widetilde Z_i]=\E_{\widehat P_n}[G_{1i}\mid\widetilde Z_i]=0$. In the last line, Cauchy--Schwarz gives $\|\E_{\widehat P_n}[R_{2i}G_{2i}]\|_2 \leq \bigl(\E_{\widehat P_n}[\|R_{2i}\|_2^2]\bigr)^{1/2}\bigl(\E_{\widehat P_n}[G_{2i}^2]\bigr)^{1/2}$. The two factors are the $L^2$ regression errors for $X$ and $Y$, respectively. By \Cref{ass:A3}, each is $o_p(m^{-1/4})$, so their product is $o_p(m^{-1/2})$. We may combine the folds by taking
\[
\begin{aligned}
    \sum_{i=1}^{m_1}
    [\widetilde X_i-\widehat\E_{-i}(X\mid\widetilde Z_i)]
    [\widetilde Y_i-\widehat\E_{-i}(Y\mid\widetilde Z_i)]
    &= m_1\Sigma(\widehat P_n)\beta(\widehat P_n) + O_p(m_1^{1/2}),\\
    \sum_{i=1}^{m}
    [\widetilde X_i-\widehat\E_{-i}(X\mid\widetilde Z_i)]
    [\widetilde Y_i-\widehat\E_{-i}(Y\mid\widetilde Z_i)]
    &= (m_1+m_2)\Sigma(\widehat P_n)\beta(\widehat P_n) + O_p(m_1^{1/2}+m_2^{1/2})\\
    &= m\Sigma(\widehat P_n)\beta(\widehat P_n) + O_p(m^{1/2}).
\end{aligned}
\]
Combining the two terms, we get
\[
\begin{aligned}
\widetilde\beta_{n,m}
&= (\text{Term (i)})(\text{Term (ii)})\\
&= \frac{1}{m}\left\{\Sigma(\widehat P_n)^{-1}+O_p(m^{-1/2})\right\}
   \left\{m\Sigma(\widehat P_n)\beta(\widehat P_n)+O_p(m^{1/2})\right\}\\
&= \beta(\widehat P_n)+O_p(m^{-1/2}),
\end{aligned}
\]
which completes step 1.

\noindent\textbf{Step 2: Show that $\beta(\widehat P_n) - \beta(P_0) = O_p(r_n)$ under \Cref{ass:A4a,ass:A1}.}
\Cref{ass:A4a} states that for the error sequence $r_n$, there exists a constant $C$ such that
\[
\TV(P_0,\widehat P_n)\leq C r_n
\]
for all sufficiently large $n$.
For now, assume that $d_X = 1$. We can write 
\[
\begin{aligned}
\beta(P_0)
&=\Sigma(P_0)^{-1}\E_{P_0}[\Cov_{P_0}(X,Y\mid Z)],\\
\beta(\widehat P_n)
&=\Sigma(\widehat P_n)^{-1}\E_{\widehat P_n}[\Cov_{\widehat P_n}(X,Y\mid Z)].
\end{aligned}
\]
Then, the difference is
\[
\begin{aligned}
\beta(\widehat P_n)-\beta(P_0)
&= \Sigma(\widehat P_n)^{-1}\E_{\widehat P_n}[\Cov_{\widehat P_n}(X,Y\mid Z)]
 - \Sigma(P_0)^{-1}\E_{P_0}[\Cov_{P_0}(X,Y\mid Z)]\\
&= \Sigma(\widehat P_n)^{-1}\E_{\widehat P_n}[\Cov_{\widehat P_n}(X,Y\mid Z)]
 - \Sigma(\widehat P_n)^{-1}\E_{P_0}[\Cov_{P_0}(X,Y\mid Z)]\\
&\quad + \Sigma(\widehat P_n)^{-1}\E_{P_0}[\Cov_{P_0}(X,Y\mid Z)]
 - \Sigma(P_0)^{-1}\E_{P_0}[\Cov_{P_0}(X,Y\mid Z)]\\
&= \Sigma(\widehat P_n)^{-1}
 \left\{\E_{\widehat P_n}[\Cov_{\widehat P_n}(X,Y\mid Z)]
       -\E_{P_0}[\Cov_{P_0}(X,Y\mid Z)]\right\}\\
&\quad + \left\{\Sigma(\widehat P_n)^{-1}-\Sigma(P_0)^{-1}\right\}
 \E_{P_0}[\Cov_{P_0}(X,Y\mid Z)].
\end{aligned}
\]
Now we can start controlling some terms in terms of $\TV$. We first take a look at 
\[\E_{\widehat P_n}[\Cov_{\widehat P_n}(X_{(j)},Y\mid Z)] -\E_{P_0}[\Cov_{P_0}(X_{(j)},Y\mid Z)].\]
We will use a little trick by recalling the following series of facts:
\[
\begin{aligned}
\Var_P(X_{(j)})
&= \inf_{\mu\in\mathbb R}\E_P[(X_{(j)}-\mu)^2].\\
\Var_P(X_{(j)}\mid Z)
&= \inf_{\mu\in\mathbb R}\E_P[(X_{(j)}-\mu)^2\mid Z].\\
\E_{Z\sim P_Z}[\Var_P(X_{(j)}\mid Z)]
&= \E_{Z\sim P_Z}\!\left[\inf_{\mu\in\mathbb R}\E_P[(X_{(j)}-\mu)^2\mid Z]\right].\\
\E_{Z\sim P_Z}[\Var_P(X_{(j)}\mid Z)]
&= \inf_f \E_{(X,Z)\sim P}[(X_{(j)}-f(Z))^2].
\end{aligned}
\]
Now recall the covariance trick derived as
\[
\begin{aligned}
    \Var(X_{(j)}+Y) &= \Var(X_{(j)}) + \Var(Y) + 2\Cov(X_{(j)},Y)\\
    \Cov(X_{(j)},Y) &= \frac{1}{2}\left[\Var(X_{(j)}+Y)-\Var(X_{(j)})-\Var(Y)\right].
\end{aligned}
\]
This lets us write

\[\hspace{-0.25in}
\begin{aligned}
&~~~~\E_{\widehat P_n}[\Cov_{\widehat P_n}(X_{(j)},Y\mid Z)]
 -\E_{P_0}[\Cov_{P_0}(X_{(j)},Y\mid Z)]\\
&= \frac12\Bigl\{
    \underbrace{\bigl(\E_{\widehat P_n}[\Var_{\widehat P_n}(X_{(j)}+Y\mid Z)]
         -\E_{P_0}[\Var_{P_0}(X_{(j)}+Y\mid Z)]\bigr)}_{\text{Term (i)}}\\
&~~~~~~~~-\underbrace{\bigl(\E_{\widehat P_n}[\Var_{\widehat P_n}(X_{(j)}\mid Z)]
              -\E_{P_0}[\Var_{P_0}(X_{(j)}\mid Z)]\bigr)}_{\text{Term (ii)}}\\
&~~~~~~~~-\underbrace{\bigl(\E_{\widehat P_n}[\Var_{\widehat P_n}(Y\mid Z)]
              -\E_{P_0}[\Var_{P_0}(Y\mid Z)]\bigr)}_{\text{Term (iii)}}
    \Bigr\}.
\end{aligned}
\]
To control these terms, we introduce the following lemma, whose proof is delayed to the end of \Cref{app:sharp-plm}.
\begin{lemma}[Variance comparisons]\label{lem:var_dif}
Under \Crefrange{ass:A1}{ass:A3} and \Cref{ass:A4a}, let $\varepsilon=\TV(P_0,\widehat P_n)$. Then, for every $j\in\{1,\ldots,d_X\}$,
\[
\left|
\E_{Z\sim P_{0,Z}}[\Var_{P_0}(X_{(j)}\mid Z)]
-
\E_{Z\sim\widehat P_{n,Z}}[\Var_{\widehat P_n}(X_{(j)}\mid Z)]
\right|
\leq
C\varepsilon
\]
If \Cref{ass:A4a} is replaced with \Cref{ass:A4b}, let $\varepsilon=W_1(P_0,\widehat P_n)$. Then, for every $h\in(0,1]$,
\[
\left|
\E_{Z\sim P_{0,Z}}[\Var_{P_0}(X_{(j)}\mid Z)]
-
\E_{Z\sim\widehat P_{n,Z}}[\Var_{\widehat P_n}(X_{(j)}\mid Z)]
\right|
\leq
\begin{cases}
C\left\{h^{2\alpha}+\varepsilon(1+h^{\alpha-1})\right\}, & 0<\alpha<1,\\[2pt]
C\varepsilon, & \alpha\geq1.
\end{cases}
\]
The same bound holds with $X_{(j)}$ replaced by $Y$, $X_{(j)}+Y$, or $X_{(j)}+X_{(k)}$. For the proof, see \ref{lem:var_dif_proof}
\end{lemma}

\noindent If we note that $\varepsilon=\TV(P_0,\widehat P_n),$ \Cref{lem:var_dif} gives $\text{Term (i)}\leq C \TV(P_0,\widehat P_n)$, $\text{Term (ii)}\leq C \TV(P_0,\widehat P_n)$, and $\text{Term (iii)}\leq C \TV(P_0,\widehat P_n)$. Combining the three terms together, we get
 \[\E_{\widehat P_n}[\Cov_{\widehat P_n}(X_{(j)},Y\mid Z)]
 -\E_{P_0}[\Cov_{P_0}(X_{(j)},Y\mid Z)] \leq C\TV(P_0, \widehat P_n).\]
 If $d_X>1,$ this applies coordinate-wise and
 \[\left\|\E_{\widehat P_n}[\Cov_{\widehat P_n}(X,Y\mid Z)]
 -\E_{P_0}[\Cov_{P_0}(X,Y\mid Z)]\right\|_2 \leq \sqrt{d_X}C\TV(P_0, \widehat P_n)\]
 Recalling that we assume that the smallest eigenvalue of $\Sigma(\widehat P_n)$ is bounded below by $\kappa$ in \Cref{ass:A1}, we get
 \[\left\|\Sigma(\widehat P_n)^{-1}
 \left\{\E_{\widehat P_n}[\Cov_{\widehat P_n}(X,Y\mid Z)]
       -\E_{P_0}[\Cov_{P_0}(X,Y\mid Z)]\right\}\right\|_2 \leq \kappa^{-1} C \TV(P_0, \widehat P_n) = C \TV(P_0, \widehat P_n).\]
Then the remaining term is
\[\left\{\Sigma(\widehat P_n)^{-1}-\Sigma(P_0)^{-1}\right\}
 \E_{P_0}[\Cov_{P_0}(X,Y\mid Z)].\]
First, note that since $\max_{1\leq j\leq d_X}|X_{(j)}|,|Y|\leq B,$ we know $\left\|\Cov_{P_0}(X,Y\mid Z)\right\|_2 \leq \sqrt{d_X}B^2$ and $\left\|\E_{P_0}[\Cov_{P_0}(X,Y\mid Z)]\right\|_2 \leq \sqrt{d_X}B^2.$ Then, we write that


\[\Sigma(P)= \E_{ P}[\{X-\E_{ P}[X\mid Z]\}\{X-\E_{P}[X\mid Z]\}^{\top}] = \E_{P}[\Var_P(X\mid Z)].\]
The difference in variances may then be written as
\[
\begin{aligned}
&\left|\E_{\widehat P_n}[\Var_{\widehat P_n}(X_{(j)}\mid Z)]
      -\E_{P_0}[\Var_{P_0}(X_{(j)}\mid Z)]\right|\\
      = &\left|\inf_{\|f\|_\infty\leq B}\E_{\widehat P_n}[(X_{(j)}-f(Z))^2]
        -\inf_{\|f\|_\infty\leq B}\E_{P_0}[(X_{(j)}-f(Z))^2]\right|\\
\leq& \sup_{\|f\|_\infty\leq B}
      \left|\E_{\widehat P_n}[(X_{(j)}-f(Z))^2]-\E_{P_0}[(X_{(j)}-f(Z))^2]\right|\\
\leq& 4B^2\,\TV(P_0,\widehat P_n).
\end{aligned}
\]
Since the smallest eigenvalues of $\Sigma(\widehat P_n),\Sigma(P_0)$ are bounded from below by $\kappa$,
\[\begin{aligned}
    \left\|\Sigma(\widehat P_n)^{-1}-\Sigma(P_0)^{-1}\right\|_2 &\leq \kappa^{-1} C \TV(P_0,\widehat P_n)\\
    \left\|\left\{\Sigma(\widehat P_n)^{-1}-\Sigma(P_0)^{-1}\right\}
 \E_{P_0}[\Cov_{P_0}(X,Y\mid Z)]\right\|_2 &\leq C \TV(P_0, \widehat P_n)\\
 \left\|\beta(\widehat P_n) - \beta(P_0)\right\|_2 &= O_p(r_n).
\end{aligned}\]

\noindent\textbf{Step 3: Show that
        \[
            \beta(\widehat P_n)-\beta(P_0)
            =
            \begin{cases}
            O_p\!\left(r_n^{2\alpha/(1+\alpha)}\right),
            &0<\alpha\leq1,\\[2pt]
            O_p(r_n),
            &\alpha>1,
            \end{cases}
        \]
        under \Cref{ass:A4b,ass:A1}.} To bound the quantity $\beta(\widehat P_n) - \beta(P_0),$ we will establish bounds on differences in the following terms:
\[
\E[\Var(X_{(j)}\mid Z)],~~
\E[\Var(Y\mid Z)],~~
\E[\Var(X_{(j)}+Y\mid Z)],~~
\E[\Var(X_{(j)}+X_{(k)}\mid Z)],
~~1\leq j,k\leq d_X.
\]
First fix $W_1(P_0,\widehat P_n)\leq\varepsilon$. Assuming \Cref{lem:var_dif}, we may again write the decomposition as
\[
\begin{aligned}
\beta(\widehat P_n)-\beta(P_0)
&= \Sigma(\widehat P_n)^{-1}
 \left\{\E_{\widehat P_n}[\Cov_{\widehat P_n}(X,Y\mid Z)]
       -\E_{P_0}[\Cov_{P_0}(X,Y\mid Z)]\right\}\\
&\quad + \left\{\Sigma(\widehat P_n)^{-1}-\Sigma(P_0)^{-1}\right\}
 \E_{P_0}[\Cov_{P_0}(X,Y\mid Z)].
\end{aligned}
\]
We again write
\[
\begin{aligned}
&~~~~\E_{\widehat P_n}[\Cov_{\widehat P_n}(X_{(j)},Y\mid Z)]
 -\E_{P_0}[\Cov_{P_0}(X_{(j)},Y\mid Z)]\\
&= \frac12\Bigl\{
    \underbrace{\bigl(\E_{\widehat P_n}[\Var_{\widehat P_n}(X_{(j)}+Y\mid Z)]
         -\E_{P_0}[\Var_{P_0}(X_{(j)}+Y\mid Z)]\bigr)}_{\text{Term (i)}}\\
&~~~~~~~~-\underbrace{\bigl(\E_{\widehat P_n}[\Var_{\widehat P_n}(X_{(j)}\mid Z)]
              -\E_{P_0}[\Var_{P_0}(X_{(j)}\mid Z)]\bigr)}_{\text{Term (ii)}}\\
&~~~~~~~~-\underbrace{\bigl(\E_{\widehat P_n}[\Var_{\widehat P_n}(Y\mid Z)]
              -\E_{P_0}[\Var_{P_0}(Y\mid Z)]\bigr)}_{\text{Term (iii)}}
    \Bigr\}.
\end{aligned}
\]
\begin{itemize}
    \item Term (i): \Cref{lem:var_dif} with $X_{(j)}+Y$ gives
        \[
        \begin{aligned}
        |\text{Term (i)}|
        &= \left|\E_{\widehat P_n}[\Var_{\widehat P_n}(X_{(j)}+Y\mid Z)]
                -\E_{P_0}[\Var_{P_0}(X_{(j)}+Y\mid Z)]\right|\\
        &\leq
        \begin{cases}
        C\left\{h^{2\alpha}+\varepsilon(1+h^{\alpha-1})\right\}, & 0<\alpha<1,\\
        C\varepsilon, & \alpha\geq1.
        \end{cases}
        \end{aligned}
        \]

    \item Term (ii): \Cref{lem:var_dif} with $X_{(j)}$ gives
        \[
        \begin{aligned}
        |\text{Term (ii)}|
        &= \left|\E_{\widehat P_n}[\Var_{\widehat P_n}(X_{(j)}\mid Z)]
                -\E_{P_0}[\Var_{P_0}(X_{(j)}\mid Z)]\right|\phantom{+Y+Y}\\
        &\leq
        \begin{cases}
        C\left\{h^{2\alpha}+\varepsilon(1+h^{\alpha-1})\right\}, & 0<\alpha<1,\\
        C\varepsilon, & \alpha\geq1.
        \end{cases}
        \end{aligned}
        \]

    \item Term (iii): \Cref{lem:var_dif} with $Y$ gives
        \[
        \begin{aligned}
        |\text{Term (iii)}|
        &= \left|\E_{\widehat P_n}[\Var_{\widehat P_n}(Y\mid Z)]
                -\E_{P_0}[\Var_{P_0}(Y\mid Z)]\right|\phantom{+++Y+Y}\\
        &\leq
        \begin{cases}
        C\left\{h^{2\alpha}+\varepsilon(1+h^{\alpha-1})\right\}, & 0<\alpha<1,\\
        C\varepsilon, & \alpha\geq1.
        \end{cases}
        \end{aligned}
        \]
\end{itemize}
Together, this gives
\[
\left|\E_{\widehat P_n}[\Cov_{\widehat P_n}(X_{(j)},Y\mid Z)]
 -\E_{P_0}[\Cov_{P_0}(X_{(j)},Y\mid Z)]\right|
\leq \begin{cases}
        C\left\{h^{2\alpha}+\varepsilon(1+h^{\alpha-1})\right\}, & 0<\alpha<1,\\
        C\varepsilon, & \alpha\geq1.
        \end{cases}
\]
\begin{align*}
&\left\|\Sigma(\widehat P_n)^{-1}
\left\{\E_{\widehat P_n}[\Cov_{\widehat P_n}(X,Y\mid Z)]
-\E_{P_0}[\Cov_{P_0}(X,Y\mid Z)]\right\}\right\|_2\\
\leq&
\sqrt{d_X} \kappa^{-1}\begin{cases}
C\left\{h^{2\alpha}+\varepsilon(1+h^{\alpha-1})\right\}, & 0<\alpha<1,\\
C\varepsilon, & \alpha\geq1,
\end{cases}
\end{align*}
To handle the remainder
\[\left\{\Sigma(\widehat P_n)^{-1}-\Sigma(P_0)^{-1}\right\}
 \E_{P_0}[\Cov_{P_0}(X,Y\mid Z)],\]
we note that $\|\E_{P_0}[\Cov_{P_0}(X,Y\mid Z)]\|_2 \leq \sqrt{d_X} B^2$ and use the same arguments as before but with the bound provided by the lemma:
\[\begin{aligned}
\|\Sigma(\widehat P_n)-\Sigma(P_0)\|_2 &= \|\E_{\widehat P_n}[\Var_{\widehat P_n}(X\mid Z)]
      -\E_{P_0}[\Var_{P_0}(X\mid Z)]\|_2 \\
      &\leq d_X \begin{cases}
C\left\{h^{2\alpha}+\varepsilon(1+h^{\alpha-1})\right\}, & 0<\alpha<1,\\
C\varepsilon, & \alpha\geq1,
\end{cases}\\
\|\Sigma(\widehat P_n)^{-1}-\Sigma(P_0)^{-1}\|_2 &= \|\E_{\widehat P_n}[\Var_{\widehat P_n}(X\mid Z)]^{-1}
      -\E_{P_0}[\Var_{P_0}(X\mid Z)]^{-1}\|_2\\
      &\leq d_X \kappa^{-2}\begin{cases}
C\left\{h^{2\alpha}+\varepsilon(1+h^{\alpha-1})\right\}, & 0<\alpha<1,\\
C\varepsilon, & \alpha\geq1,
\end{cases}
\end{aligned}\]
Thus,
\[\left\|\left\{\Sigma(\widehat P_n)^{-1}-\Sigma(P_0)^{-1}\right\}
 \E_{P_0}[\Cov_{P_0}(X,Y\mid Z)]\right\|_2 \leq \begin{cases}
C\left\{h^{2\alpha}+\varepsilon(1+h^{\alpha-1})\right\}, & 0<\alpha<1,\\
C\varepsilon, & \alpha\geq1,
\end{cases}\]
Combining all the constants, we have shown there exists a $C>0$ such that for all $h\in(0,1]$
\[\left\|\beta(\widehat P_n) - \beta(P_0)\right\|_2 \leq \begin{cases}
C\left\{h^{2\alpha}+\varepsilon(1+h^{\alpha-1})\right\}, & 0<\alpha<1,\\
C\varepsilon, & \alpha\geq1.
\end{cases}\]
If we replace $\varepsilon$ with $Cr_n$ and choose $h = r_n^{1/(1+\alpha)},$ this yields
\[
\left\|\beta(\widehat P_n)-\beta(P_0)\right\|_2
=
\begin{cases}
O_p\!\left(r_n^{2\alpha/(1+\alpha)}\right), & 0<\alpha\leq1,\\
O_p(r_n), & \alpha>1.
\end{cases}
\]
It remains only to prove \Cref{lem:var_dif}.

\noindent\textbf{Show that these rates are sharp under \Crefrange{ass:A1}{ass:A3} and \Cref{ass:A4a}, and again for \Crefrange{ass:A1}{ass:A3} and \Cref{ass:A4b}.}
To show that the rates are sharp over the given classes, we need to find examples from each class that meet the bound exactly. We split this into three cases: The $\TV$ case, the $W_1$ case when $\alpha\geq 1,$ and the $W_1$ case when $0<\alpha<1.$ We also need only prove the case $d_X=1,d_Z=1$, as one may generalize to multiple dimensions by appending independent
$X_{(j)}\sim\operatorname{Unif}[0,1]$, $j=2,\ldots,d_X$, and
$Z_{(j)}\sim\operatorname{Unif}[0,1]$, $j=2,\ldots,d_Z$,
all independent of $(Y,X_{(1)},Z_{(1)})$.

We begin with sharpness for $\TV$. Fix $r_n \downarrow 0$. Sharpness will follow if we construct $P_0$ and a sequence $\widehat P_n$ with the following properties: $P_0$ and $\widehat P_n$ satisfy \Crefrange{ass:A1}{ass:A3}, $\TV(\widehat P_n, P_0) = r_n$, and $\beta(\widehat P_n)-\beta(P_0) \asymp C r_n$ with $C>0.$ Define $\widehat P_n=(1-\delta_n)P_0+\delta_n R$, where $P_0$ and $R$ have joint densities $p_0(x,y,z) = \frac{1}{4}$ and $r(x,y,z) = \frac{1}{2}\,\mathbf 1\{x=y\}$ over $(x,y,z)\in\{0,1\}^2\times[0,1].$
If we note that the support is bounded by $B=1$ and compute that
\[
\Sigma(P_0)=\Sigma(\widehat P_n)=\Var(X\mid Z)=\frac{1}{4},
\]
we observe that \Cref{ass:A1} is satisfied with $B=1,\kappa=\frac{1}{4}.$ If we use the true conditional means for our mean estimators,
\[
\widehat\E_{-i}(X\mid z)=\E_{\widehat P_n}[X\mid Z=z]=\tfrac12,
\qquad
\widehat\E_{-i}(Y\mid z)=\E_{\widehat P_n}[Y\mid Z=z]=\tfrac12,
\]
we may observe that \Cref{ass:A2} is satisfied with $M=1/2$. Because we are using the true conditional mean under $\widehat P_n$ as our nuisance estimator, the nuisance error is zero
and thus \Cref{ass:A3} is satisfied. For \Cref{ass:A4a}, we compute $\TV(\widehat P_n,P_0)$ as a function of $\delta_n$, choose $\delta_n$ to achieve $r_n$, and then confirm that $\beta(\widehat P_n)-\beta(P_0)=Cr_n$. Since the probability of each of the four values of $(X,Y)$ changes by $\delta_n/4$ in absolute value and $Z$ has the same independent distribution under both laws, we get
\[
\TV(\widehat P_n,P_0)=\frac12\left(4\cdot\frac{\delta_n}{4}\right)=\frac{\delta_n}{2}.
\]
If we choose $\delta_n=2r_n$, then $\TV(\widehat P_n,P_0)=r_n$. Since $\beta(P_0)=0$ and $\E_{\widehat P_n}[XY]=\widehat P_n(X=1,Y=1)=(1+\delta_n)/4$, we get
\[
\beta(\widehat P_n)-\beta(P_0)
=\frac{(1+\delta_n)/4-(1/2)(1/2)}{1/4}
=\delta_n
=2r_n.
\]
Thus the linear rate in $r_n$ is sharp in the $\TV$ case.

To show the $W_1, \alpha\geq 1$ case, we may repeat the $\TV$ case and replace $\TV(\widehat P_n,P_0)$ with $W_1(\widehat P_n,P_0).$ One choice of optimal transport from $\widehat P_n$ to $P_0$ is to leave $Z$ unchanged, move the $\delta_n/4$ extra mass at $(X=1,Y=1)$ to $(X=1,Y=0)$, and move the $\delta_n/4$ extra mass at $(X=0,Y=0)$ to $(X=0,Y=1)$. This moves $\delta_n/2$ mass over a distance of $1$. Since any transport must move at least this much mass off the diagonal, at cost at least $1$ per unit of mass, we get
\[
W_1(\widehat P_n,P_0)=\delta_n/2.
\]
Because this is actually the same as $\TV(\widehat P_n, P_0),$ it shows the $W_1$ case with $\alpha\geq 1.$

The final case is $W_1$ with $0<\alpha<1$. Define $\widehat P_n$ on $\{0,1\}^2\times[0,1]$ by the joint density
\[
\widehat p_n(x,y,z)
=\frac14\left[
1+\frac{x+y-1}{2n^\alpha}\sin(2\pi nz)
+\frac{(2x-1)(2y-1)}{16n^{2\alpha}}
\left(\sin^2(2\pi nz)-\tfrac12\right)
\right].
\]
The limit is the same $P_0$ as before,
\[
\lim_{n\to\infty}\widehat p_n(x,y,z)=p_0(x,y,z)=\frac14,
\qquad (x,y,z)\in\{0,1\}^2\times[0,1].
\]
Computing $\Sigma(P_0)$ and $\Sigma(\widehat P_n)$, we have
\[\begin{aligned}
\Sigma(P_0)&=\E_{P_0}[\Var_{P_0}(X\mid Z)]=\frac14.\\
\Sigma(\widehat P_n)
&=\int_0^1\left(\frac14-\frac{\sin^2(2\pi nz)}{64n^{2\alpha}}\right)\,dz
=\frac14-\frac{1}{128n^{2\alpha}}.
\end{aligned}
\]
Thus, \Cref{ass:A1} holds with $B=1$ and $\kappa=\frac{31}{128}$. We again use the true conditional means of $\widehat P_n$ as our conditional mean estimators. Both are bounded by $M=\tfrac58$, since
\[
\begin{aligned}
\widehat\E_{-i}(X\mid z)
=\E_{\widehat P_n}[X\mid Z=z]
&=\frac12+\frac{\sin(2\pi nz)}{8n^\alpha},\\
\widehat\E_{-i}(Y\mid z)
=\E_{\widehat P_n}[Y\mid Z=z]
&=\frac12+\frac{\sin(2\pi nz)}{8n^\alpha}.
\end{aligned}
\]
\Cref{ass:A3} follows trivially as the nuisance error is $0 = o_p(m^{-1/4}).$ These conditional means are $\alpha$-H\"older for $0<\alpha<1$, with $L=2$: writing $g_n(z)=\tfrac12+\sin(2\pi nz)/(8n^\alpha)$ for either conditional mean, we have
\[
|g_n(z)-g_n(z')|
\leq \frac{\min\{2,2\pi n|z-z'|\}}{8n^\alpha}
\leq \frac{\pi^\alpha}{4}|z-z'|^\alpha.
\]
Since $|g_n(z)|\leq 5/8$, its $C^\alpha$ norm is at most $5/8+\pi^\alpha/4<2$. 

To compute the $W_1$ distance, note that each pair $(x,y)\in\{0,1\}^2$ has probability $1/4$ under both laws, which lets us couple by moving only $Z$. Let $F_{xy}(z)=4\int_0^z\widehat p_n(x,y,t)\,dt$ be the conditional distribution function of $Z$ given $(X,Y)=(x,y)$ under $\widehat P_n$. We then couple $\widehat P_n$ to $P_0$ by keeping $X,Y$ fixed and sending $Z$ to $F_{XY}(Z)$, which is uniform conditional on $(X,Y)$.

This coupling is optimal because moving mass between distinct $(x,y)$ pairs costs at least $1$, while moving $Z$ within any pair costs at most $1$. Since the pair probabilities agree, any mass moved between pairs can instead be matched within each pair at no greater cost. Within each pair, the map $z\mapsto F_{xy}(z)$ is the optimal one-dimensional monotone transport.

Integrating the density gives
\[
F_{xy}(z)-z
=\frac{x+y-1}{4\pi n^{1+\alpha}}\bigl(1-\cos(2\pi nz)\bigr)
-\frac{(2x-1)(2y-1)}{128\pi n^{1+2\alpha}}\sin(4\pi nz).
\]
The first term contributes only for $(x,y)=(0,0)$ and $(1,1)$. Since $\int_0^1(1-\cos(2\pi nz))\,dz=1$, the transport cost is
\[
W_1(\widehat P_n,P_0)
=\frac14\sum_{x,y\in\{0,1\}}\int_0^1|F_{xy}(z)-z|\,dz
=\frac{1}{8\pi n^{1+\alpha}}+O(n^{-(1+2\alpha)})
\asymp n^{-(1+\alpha)}.
\]
Finally, we derive the rate of $\beta(\widehat P_n)-\beta(P_0)$. Since each $(x,y)$ pair has probability $1/4$ under $\widehat P_n$, we have $\E_{\widehat P_n}[XY]=1/4$. Using the conditional means computed above, we get
\[
\E_{\widehat P_n}[\Cov_{\widehat P_n}(X,Y\mid Z)]
=\frac14-\int_0^1\left(\frac12+\frac{\sin(2\pi nz)}{8n^\alpha}\right)^2\,dz
=-\frac{1}{128n^{2\alpha}}.
\]
Since $\beta(P_0)=0$, this gives
\[
\beta(\widehat P_n)-\beta(P_0)
=\frac{-1/(128n^{2\alpha})}{1/4-1/(128n^{2\alpha})}
=-\frac{1}{32n^{2\alpha}-1}.
\]
Thus, taking $r_n=n^{-(1+\alpha)}$, we have $W_1(\widehat P_n,P_0)=O(r_n)$ and
\[
\left|\beta(\widehat P_n)-\beta(P_0)\right|
\asymp n^{-2\alpha}
=r_n^{2\alpha/(1+\alpha)}.
\]
This concludes the proof of \Cref{thm:sharp-plm}.

\end{proof}

\begin{proof}[Proof of \Cref{lem:var_dif}]
\phantomsection\label{lem:var_dif_proof}
Controlling the desired differences is not terrible in the $\TV$ case and the $W_1$ case when $\alpha\geq 1$. Under $\TV(P_0,\widehat P_n) = \varepsilon,$ we may write 
\[
\begin{aligned}
&\mathrel{\phantom{=}}\left|
\E_{Z\sim P_{0,Z}}[\Var_{P_0}(X_{(j)}\mid Z)]
-
\E_{Z\sim\widehat P_{n,Z}}[\Var_{\widehat P_n}(X_{(j)}\mid Z)]
\right|\\
&= \left|
    \inf_f \E_{P_0}[(X_{(j)}-f(Z))^2]
    -
    \inf_f \E_{\widehat P_n}[(X_{(j)}-f(Z))^2]
    \right|\\
&= \left|
    \inf_{\|f\|_\infty\leq B}\E_{P_0}[(X_{(j)}-f(Z))^2]
    -
    \inf_{\|f\|_\infty\leq B}\E_{\widehat P_n}[(X_{(j)}-f(Z))^2]
    \right|\\
&\leq \sup_{\|f\|_\infty\leq B}
    \left|
    \E_{P_0}[(X_{(j)}-f(Z))^2]
    -
    \E_{\widehat P_n}[(X_{(j)}-f(Z))^2]
    \right|\\
&\leq 4B^2\,\TV(\widehat P_n,P_0) = C \TV(\widehat P_n,P_0).
\end{aligned}
\]
If $X_{(j)}$ is replaced by $Y$, $X_{(j)}+Y$, or $X_{(j)}+X_{(k)}$, the same result holds with $4B^2$ replaced by $4B^2$, $16B^2$, and $16B^2$, respectively, which completes the $\TV$ case of the lemma.

To handle $W_1,$ we first state Lemma~2.2 of \citet{zust2011integration}, which allows us to approximate an $\alpha<1$ H\"older function with a Lipschitz function.
\begin{lemma}[Lemma 2.2 of \citealp{zust2011integration}]\label{lem:zust}
    Let $u$ be an $\alpha$-H\"older function with $0<\alpha<1$ and H\"older constant at most $L$. Then for every $0<h\leq1$, there exists a Lipschitz function $u_h$ such that
    \[
    \Lip(u_h)\leq Lh^{\alpha-1},
    \qquad
    \|u_h-u\|_\infty\leq Lh^\alpha.
    \]
\end{lemma}

\medskip
For $0<\alpha<1$, define
\[
\mathcal F_h
=
\left\{
u:\ |u|\leq 2B,\quad
\Lip(u)\leq 2\sqrt{d_X} L h^{\alpha-1}
\right\}.
\]
Let $u(Z) = \E(X_{(j)}\mid Z)$, and replace $u_h$ by its clipping to $[-2B,2B]$. Since $|u(Z)|\leq B$, clipping does not increase $\|u_h-u\|_\infty$ or $\Lip(u_h)$, so $u_h\in\mathcal F_h$. Since $\|u_h-u\|_\infty \leq Lh^\alpha,$ we know that
\begin{align*}
&~~~~\E_{P_0}[(X_{(j)}-u(Z)+u(Z)-u_h(Z))^2]\\
&=\E_{P_0}[(X_{(j)}-u(Z))^2]+\E_{P_0}[(u(Z)-u_h(Z))^2]+2\E_{P_0}[(X_{(j)}-u(Z))(u(Z)-u_h(Z))]
\end{align*}
Since $u(Z)-u_h(Z)$ is a function of $Z$ and $\E_{P_0}[X_{(j)}-u(Z)\mid Z]=0$, the cross term is zero and
\[\begin{aligned}
&\inf_{u\in\mathcal F_h}
\E_{P_0}[(X_{(j)}-u(Z))^2]
\leq
\E_{P_0}\!\left[
\{X_{(j)}-\E_{P_0}[X_{(j)}\mid Z]\}^2
\right]
+
L^2h^{2\alpha}\\
0
\leq
&\inf_{u\in\mathcal F_h}
\E_{P_0}[(X_{(j)}-u(Z))^2]
-
\E_{P_0}\!\left[
\{X_{(j)}-\E_{P_0}[X_{(j)}\mid Z]\}^2
\right]
\leq
L^2h^{2\alpha}.
\end{aligned}\]
Recall that our goal here is to control
\[
\left|\E_{P_0}[\Var_{P_0}(X_{(j)}\mid Z)] - \E_{\widehat P_n}[\Var_{\widehat P_n}(X_{(j)}\mid Z)]\right|
=
\left|\inf_f \E_{P_0}[(X_{(j)}-f(Z))^2] - \inf_f \E_{\widehat P_n}[(X_{(j)}-f(Z))^2]\right|.
\]
We can now do so by controlling differences in the square error over arbitrary couplings, with the final $W_1$ coming from the infimum over such couplings. For two observations $(x_j,z)$ and $(x_j',z')$,
\[
\begin{aligned}
\left|
(x_j-u(z))^2-(x_j'-u(z'))^2
\right|
&=
\left|
x_j-u(z)+x_j'-u(z')
\right|
\left|
x_j-x_j'-u(z)+u(z')
\right|\\
&\leq
C\left\{
|x_j-x_j'|+\Lip(u)\|z-z'\|_2
\right\}.
\end{aligned}
\]
Since $u\in\mathcal F_h$,
\[
\Lip(u)\leq C_Lh^{\alpha-1}
\]
when $0<\alpha<1$. Hence
\[
\left|
(x_j-u(z))^2-(x_j'-u(z'))^2
\right|
\leq
C(1+h^{\alpha-1})
\left(
|x_j-x_j'|+\|z-z'\|_2
\right).
\]
Let $\pi$ be any coupling of $P_0$ and $\widehat P_n$. Since its marginals are $P_0$ and $\widehat P_n$,
\[
\begin{aligned}
\left|\E_{P_0}[(X_{(j)}-u(Z))^2]-\E_{\widehat P_n}[(X_{(j)}-u(Z))^2]\right|
&= \left|\int \bigl[(x_j-u(z))^2-(x_j'-u(z'))^2\bigr]\,d\pi\right|\\
&\leq \int \left|(x_j-u(z))^2-(x_j'-u(z'))^2\right|\,d\pi\\
&\leq C(1+h^{\alpha-1})\int \left(|x_j-x_j'|+\|z-z'\|_2\right)\,d\pi.\\
\text{Noticing that this is valid over all couplings $\pi,$
we get}\\
\left|
\E_{P_0}[(X_{(j)}-u(Z))^2]
-
\E_{\widehat P_n}[(X_{(j)}-u(Z))^2]
\right|
&\leq
C(1+h^{\alpha-1})W_1(P_0,\widehat P_n).
\end{aligned}\]
Since this holds for every $u\in\mathcal F_h$, we may apply the infimum to get
\[
\left|
\inf_{u\in\mathcal F_h}\E_{P_0}[(X_{(j)}-u(Z))^2]
-
\inf_{u\in\mathcal F_h}\E_{\widehat P_n}[(X_{(j)}-u(Z))^2]
\right|
\leq
C(1+h^{\alpha-1})W_1(P_0,\widehat P_n).
\]
For the case $\alpha\geq 1,$ the same coupling argument applies but without $(1+h^{\alpha-1}),$ so that 
\[
\left|
\inf_{u\in\mathcal F_h}\E_{P_0}[(X_{(j)}-u(Z))^2]
-
\inf_{u\in\mathcal F_h}\E_{\widehat P_n}[(X_{(j)}-u(Z))^2]
\right|
\leq
CW_1(P_0,\widehat P_n).\hphantom{(1+h^{\alpha-1})}
\]
Finally, recall the lemma was not just for $X_{(j)},$ but for all four below cases:
\[
\E[\Var(X_{(j)}\mid Z)],~~
\E[\Var(Y\mid Z)],~~
\E[\Var(X_{(j)}+Y\mid Z)],~~
\E[\Var(X_{(j)}+X_{(k)}\mid Z)],
~~1\leq j,k\leq d_X.
\]
We need only note that if we substitute $Y$ for $X$ symbolically, the same proof holds. For $X_{(j)}+Y$, we may substitute $X_{(j)}+Y$ for $X$ and $|(x_j+y)-(x_j'+y')|$ for $|x_j-x_j'|.$ For $X_{(j)}+X_{(k)}$, we may substitute $X_{(j)}+X_{(k)}$ for $X_{(j)}$ and $(x_j+x_k) - (x_j'+x_k')$ for $|x_j-x_j'|$, which completes the cases and proves the lemma.

\end{proof}

\subsection{Proof of \Cref{thm:conditional}}\label{app:conditional-proof}
\begin{proof}[Proof of \Cref{thm:conditional}] \Cref{thm:conditional} gives an error bound on the synthetic estimator $\widetilde \beta_{n,m} -\beta_0$ when one has guarantees on the conditional generator. We begin with the same error decomposition
\[
\widetilde\beta_{n,m}-\beta_0
=
\underbrace{
\widetilde\beta_{n,m}-\beta(\widehat P_n)
}_{\text{synthetic-sample error}}
+
\underbrace{
\beta(\widehat P_n)-\beta(P_0)
}_{\text{distribution-transfer error}}.
\]
Then we can prove \Cref{thm:conditional} in three steps:
\begin{itemize}
    \item Step 1: Show that $\widetilde\beta_{n,m}-\beta(\widehat P_n) = O_p(m^{-1/2})$ under \Crefrange{ass:A1}{ass:A3}.

    \item Step 2: Show that $\beta(\widehat P_n) - \beta(P_0) = O_p(r_n)$ under \Cref{ass:A5a,ass:A1}

    \item Step 3: Show that $\beta(\widehat P_n) - \beta(P_0) = O_p(r_n)$ under \Cref{ass:A5b,ass:A1}
\end{itemize}
Step 1 is identical to that of \Cref{app:sharp-plm}, so only Steps 2 and 3 need be shown.

\noindent \textbf{Step 2: Show that $\beta(\widehat P_n) - \beta(P_0) = O_p(r_n)$ under \Cref{ass:A5a,ass:A1}}. Recall that
\[
\beta(\widehat P_n)
=
\Sigma(\widehat P_n)^{-1}
\E_{\widehat P_n}[
(X-\E_{\widehat P_n}[X\mid Z])
(Y-\E_{\widehat P_n}[Y\mid Z])
].
\]
We use the two identities,
\[
\begin{aligned}
\E_{\widehat P_n}[
(X-\E_{\widehat P_n}[X\mid Z])
(Y-\E_{\widehat P_n}[Y\mid Z])
]
&=
\int
\Cov_{\widehat P_n}(X,Y\mid Z=z)
\,d\widehat P_{n,Z}(z),\\
\Sigma(\widehat P_n)
&=
\int
\Var_{\widehat P_n}(X\mid Z=z)
\,d\widehat P_{n,Z}(z).\
\end{aligned}
\]
Therefore
\[
\begin{aligned}
\beta(\widehat P_n)-\beta_0
&=
\Sigma(\widehat P_n)^{-1}
\int\Cov_{\widehat P_n}(X,Y\mid Z=z)\,d\widehat P_{n,Z}(z)
-
\beta_0\\
&=
\Sigma(\widehat P_n)^{-1}\left(
\int\Cov_{\widehat P_n}(X,Y\mid Z=z)\,d\widehat P_{n,Z}(z)
-
\Sigma(\widehat P_n)\beta_0\right)\\
&=
\Sigma(\widehat P_n)^{-1}
\int
\{\Cov_{\widehat P_n}(X,Y\mid Z=z)-\Var_{\widehat P_n}(X\mid Z=z)\beta_0\}
\,d\widehat P_{n,Z}(z).
\end{aligned}
\]
We first note that \Cref{ass:A1} gives $\|\Sigma(\widehat P_n)^{-1}\|_2 \leq \kappa^{-1}$, so it suffices to show that \Cref{ass:A5a} implies that the integral on the right is $O_p(r_n)$. To see what must be controlled, add and subtract $\Cov_{P_0}(X,Y\mid Z=z)$:
\[
\begin{aligned}
&\mathrel{\phantom{=}}{}\left\|
\int
\{\Cov_{\widehat P_n}(X,Y\mid Z=z)-\Var_{\widehat P_n}(X\mid Z=z)\beta_0\}
\,d\widehat P_{n,Z}(z)
\right\|_2\\
&\leq{}
\underbrace{
\left\|
\int
\{\Cov_{\widehat P_n}(X,Y\mid Z=z)
-\Cov_{P_0}(X,Y\mid Z=z)\}
\,d\widehat P_{n,Z}(z)
\right\|_2
}_{\text{term }(i)}\\
&~~~+
\underbrace{
\left\|
\int
\{\Cov_{P_0}(X,Y\mid Z=z)
-\Var_{\widehat P_n}(X\mid Z=z)\beta_0\}
\,d\widehat P_{n,Z}(z)
\right\|_2
}_{\text{term }(ii)}.
\end{aligned}
\]
Thus it is enough to show that Terms (i) and (ii) are each $O_p(r_n)$. First, looking at Term (i), we note that
\[
\begin{aligned}
&~\left\|
\int
\{\Cov_{\widehat P_n}(X,Y\mid Z=z)
-\Cov_{P_0}(X,Y\mid Z=z)\}
\,d\widehat P_{n,Z}(z)
\right\|_2\\
\leq{}
&~\int
\left\|
\Cov_{\widehat P_n}(X,Y\mid Z=z)
-\Cov_{P_0}(X,Y\mid Z=z)
\right\|_2
\,d\widehat P_{n,Z}(z).
\end{aligned}
\]
If we examine the integrand, and use the fact that $\Cov_{P}(X,Y\mid Z) = \E_{P}[XY\mid Z]-\E_{P}[X\mid Z]\E_{P}[Y\mid Z]$,
\[
\begin{aligned}
&\Bigl\|
\Cov_{\widehat P_n}(X,Y\mid Z=z)
-\Cov_{P_0}(X,Y\mid Z=z)
\Bigr\|_2\\
={}&\Bigl\|
\E_{\widehat P_n}[XY\mid Z=z]
-\E_{P_0}[XY\mid Z=z]\\
&-
\Bigl\{
\E_{\widehat P_n}[X\mid Z=z]\E_{\widehat P_n}[Y\mid Z=z]
-\E_{P_0}[X\mid Z=z]\E_{P_0}[Y\mid Z=z]
\Bigr\}
\Bigr\|_2\\
\leq{}&\Bigl\|
\E_{\widehat P_n}[XY\mid Z=z]
-\E_{P_0}[XY\mid Z=z]
\Bigr\|_2\\
&+
\left\|
\E_{\widehat P_n}[X\mid Z=z]\E_{\widehat P_n}[Y\mid Z=z]
-\E_{P_0}[X\mid Z=z]\E_{P_0}[Y\mid Z=z]
\right\|_2.
\end{aligned}
\]
Recall that $|X_{(j)}|\leq B$ for every $j$ and $|Y|\leq B$. Thus the function $(x,y)\mapsto xy$ is Lipschitz on the support, so (for $C$ being that Lipschitz constant)
\[
\left\|
\E_{\widehat P_n}[XY\mid Z=z]
-\E_{P_0}[XY\mid Z=z]
\right\|_2
\leq
C W_1\!\left(\widehat P_{n,(X,Y)\mid Z=z},P_{0,(X,Y)\mid Z=z}\right).
\]
Then, note that the other part can be handled by noting 
\[
\begin{aligned}
\|ab-cd\|_2
&={}\|ab-cb+cb-cd\|_2\\
&={}\|b(a-c)+c(b-d)\|_2\\
&\leq{} \|b(a-c)\|_2+\|c(b-d)\|_2\\
&={}|b|\,\|a-c\|_2+\|c\|_2\,|b-d|.
\end{aligned}
\]
Which becomes
\[
\begin{aligned}
&\left\|
\E_{\widehat P_n}[X\mid Z=z]\E_{\widehat P_n}[Y\mid Z=z]
-\E_{P_0}[X\mid Z=z]\E_{P_0}[Y\mid Z=z]
\right\|_2\\
\leq{}&
\left|\E_{\widehat P_n}[Y\mid Z=z]\right|
\left\|\E_{\widehat P_n}[X\mid Z=z]-\E_{P_0}[X\mid Z=z]\right\|_2\\
&+
\left\|\E_{P_0}[X\mid Z=z]\right\|_2
\left|\E_{\widehat P_n}[Y\mid Z=z]-\E_{P_0}[Y\mid Z=z]\right|\\
\leq{}&
B\sqrt{d_X}W_1\left(\widehat P_{n,(X,Y)\mid Z=z},P_{0,(X,Y)\mid Z=z}\right)\\
&+
B\sqrt{d_X}W_1\left(\widehat P_{n,(X,Y)\mid Z=z},P_{0,(X,Y)\mid Z=z}\right),
\end{aligned}
\]
where \Cref{ass:A1} implies $\left|\E_{\widehat P_n}[Y\mid Z=z]\right|\leq B$ and $\left\|\E_{P_0}[X\mid Z=z]\right\|_2\leq\sqrt{d_X}B$. Since the projections $(x,y)\mapsto x$ and $(x,y)\mapsto y$ are $1$-Lipschitz, each difference of conditional means is bounded by the conditional $W_1$ distance. Hence
\begin{align*}
&\left\|
\E_{\widehat P_n}[X\mid Z=z]\E_{\widehat P_n}[Y\mid Z=z]
-\E_{P_0}[X\mid Z=z]\E_{P_0}[Y\mid Z=z]
\right\|_2\\
\leq{} &C W_1\left(\widehat P_{n,(X,Y)\mid Z=z},P_{0,(X,Y)\mid Z=z}\right).
\end{align*}
Adding the two bounds and integrating with respect to $\widehat P_{n,Z}$ gives
\[
\text{Term (i)}
\leq C\int W_1\left(\widehat P_{n,(X,Y)\mid Z=z},P_{0,(X,Y)\mid Z=z}\right)
\,d\widehat P_{n,Z}(z)
=O_p(r_n).
\]
Now we turn to Term (ii). We want to show that
\[
\text{Term (ii)}
=
\left\|
\int
\bigl\{\Cov_{P_0}(X,Y\mid Z=z)
-\Var_{\widehat P_n}(X\mid Z=z)\beta_0\bigr\}
\,d\widehat P_{n,Z}(z)
\right\|_2
=O_p(r_n).
\]
Under the real model, $\E_{P_0}[Y\mid X,Z]=X^\top\beta_0+g_0(Z)$. At fixed $z$, $g_0(z)$ is constant, so
\[
\begin{aligned}
\Cov_{P_0}(X,Y\mid Z=z)
&=\Cov_{P_0}(X,X^\top\beta_0+g_0(z)\mid Z=z)\\
&=\Var_{P_0}(X\mid Z=z)\beta_0 + \underbrace{\Cov_{P_0}(X,g_0(z)\mid Z=z)}_{0}.
\end{aligned}
\]
\Cref{ass:A5a} gives $\widehat P_{n,Z}\ll P_{0,Z}$, so this identity also holds $\widehat P_{n,Z}$-almost everywhere and may be used inside the integral with respect to $d\widehat P_{n,Z}(z)$. Substituting gives
\[
\text{Term (ii)}
\leq
\|\beta_0\|_2
\int
\left\|
\Var_{P_0}(X\mid Z=z)
-\Var_{\widehat P_n}(X\mid Z=z)
\right\|_2
\,d\widehat P_{n,Z}(z).
\]
What remains is to bound the difference between those two matrices. Look at entry $(j,k)$. It is
\[
\Cov_{P_0}(X_{(j)},X_{(k)}\mid Z=z)
-\Cov_{\widehat P_n}(X_{(j)},X_{(k)}\mid Z=z).
\]
This is the covariance difference we bounded in Term (i), with $X_{(k)}$ in place of $Y$. Since $X_{(k)}$ is also bounded by $B$, the same calculation bounds the absolute value of this entry by $C$ times the conditional $W_1$ distance. With $d_X$ fixed, the operator norm is at most $d_X$ times the largest absolute entry. Therefore
\[
\text{Term (ii)}
\leq C\|\beta_0\|_2
\int W_1\left(P_{0,(X,Y)\mid Z=z},\widehat P_{n,(X,Y)\mid Z=z}\right)
\,d\widehat P_{n,Z}(z)
=O_p(r_n)
\]
by \Cref{ass:A5a}. This completes Term (ii), and consequently also Step 2.

\noindent \textbf{Step 3: Show that $\beta(\widehat P_n) - \beta(P_0) = O_p(r_n)$ under \Cref{ass:A5b,ass:A1}}
We note here that the difference between \Cref{ass:A5a,ass:A5b} is that \Cref{ass:A5a} controls $\int W_1\left(\widehat P_{n,(X,Y)\mid Z=z},P_{0,(X,Y)\mid Z=z}\right)\,d\widehat P_{n,Z}(z)$ and \Cref{ass:A5b} controls 
\[
\left\|
\E_{\widehat P_n}[Y\mid X,Z]
-
\E_{P_0}[Y\mid X,Z]
\right\|_{L^2(\widehat P_{n,XZ})}
=
\left\|
\E_{\widehat P_n}[Y\mid X,Z]
-
\{X^\top\beta_0+g_0(Z)\}
\right\|_{L^2(\widehat P_{n,XZ})}.
\]
Previously, we established
\[\begin{aligned}
\beta(\widehat P_n)-\beta_0
&=
\Sigma(\widehat P_n)^{-1}
\int
\{\Cov_{\widehat P_n}(X,Y\mid Z=z)-\Var_{\widehat P_n}(X\mid Z=z)\beta_0\}
\,d\widehat P_{n,Z}(z)\\
&=
\Sigma(\widehat P_n)^{-1}\int
\{\Cov_{\widehat P_n}(X,Y\mid Z=z)-\Cov_{\widehat P_n}(X,X^\top \beta_0\mid Z=z)\}
\,d\widehat P_{n,Z}(z)\\
&=
\Sigma(\widehat P_n)^{-1}\int
\Cov_{\widehat P_n}(X,Y-X^\top\beta_0\mid Z=z)
\,d\widehat P_{n,Z}(z).
\end{aligned}\]
If we note that $g_0(Z)|Z=z$ is a constant and thus $\Cov_{\widehat P_n}\bigl(X,g_0(z)\mid Z=z\bigr)=0,$ we may write

\[\begin{aligned}
&\Cov_{\widehat P_n}\bigl(X,Y-\{X^\top\beta_0+g_0(Z)\}\mid Z=z\bigr)\\
={}&\Cov_{\widehat P_n}\bigl(X,Y-\E_{P_0}[Y\mid X,Z=z]\mid Z=z\bigr)\\
={}&\E_{\widehat P_n}\left[
\bigl\{X-\E_{\widehat P_n}[X\mid Z=z]\bigr\}
\bigl\{Y-\E_{P_0}[Y\mid X,Z=z]\bigr\}
\mid Z=z
\right]\\
={}&\E_{\widehat P_n}\left[
\E_{\widehat P_n}\left[
\bigl\{X-\E_{\widehat P_n}[X\mid Z=z]\bigr\}
\bigl\{Y-\E_{P_0}[Y\mid X,Z=z]\bigr\}
\mid X,Z=z
\right]
\mid Z=z
\right]\\
={}&\E_{\widehat P_n}\left[
\bigl\{X-\E_{\widehat P_n}[X\mid Z=z]\bigr\}
\bigl\{\E_{\widehat P_n}[Y\mid X,Z=z]-\E_{P_0}[Y\mid X,Z=z]\bigr\}
\mid Z=z
\right].
\end{aligned}\]
Now substitute the conditional bound back into the integral.
\[\hspace{-0.2in}
\begin{aligned}
&\left\|\int
\E_{\widehat P_n}\left[
\bigl\{X-\E_{\widehat P_n}[X\mid Z=z]\bigr\}
\bigl\{\E_{\widehat P_n}[Y\mid X,Z=z]-\E_{P_0}[Y\mid X,Z=z]\bigr\}
\mid Z=z
\right]
\,d\widehat P_{n,Z}(z)\right\|_2\\
\leq{}&
\int \left\|
\E_{\widehat P_n}\left[
\bigl\{X-\E_{\widehat P_n}[X\mid Z=z]\bigr\}
\bigl\{\E_{\widehat P_n}[Y\mid X,Z=z]-\E_{P_0}[Y\mid X,Z=z]\bigr\}
\mid Z=z
\right]
\right\|_2\,d\widehat P_{n,Z}(z)\\
\leq{}&
\int
\underbrace{
\left(
\E_{\widehat P_n}\left[
\bigl\|X-\E_{\widehat P_n}[X\mid Z=z]\bigr\|_2^2
\mid Z=z
\right]
\right)^{1/2}
}_{\leq B\sqrt{d_X}}\\ 
&~~~~~~~~~\times\left(
\E_{\widehat P_n}\left[
\bigl\{\E_{\widehat P_n}[Y\mid X,Z=z]-\E_{P_0}[Y\mid X,Z=z]\bigr\}^2
\mid Z=z
\right]
\right)^{1/2}
\,d\widehat P_{n,Z}(z)\\
\leq{}&
B\sqrt{d_X}\int
\left(
\E_{\widehat P_n}\left[
\bigl\{\E_{\widehat P_n}[Y\mid X,Z=z]-\E_{P_0}[Y\mid X,Z=z]\bigr\}^2
\mid Z=z
\right]
\right)^{1/2}
\,d\widehat P_{n,Z}(z)\\
\leq{}&
B\sqrt{d_X}
\left(
\int \E_{\widehat P_n}\left[
\bigl\{\E_{\widehat P_n}[Y\mid X,Z=z]-\E_{P_0}[Y\mid X,Z=z]\bigr\}^2
\mid Z=z
\right]
\,d\widehat P_{n,Z}(z)
\right)^{1/2}
\underbrace{\left(\int 1^2\,d\widehat P_{n,Z}(z)\right)^{1/2}}_{=1}\\
={}&
B\sqrt{d_X}
\left(
\int \E_{\widehat P_n}\left[
\bigl\{\E_{\widehat P_n}[Y\mid X,Z=z]-\E_{P_0}[Y\mid X,Z=z]\bigr\}^2
\mid Z=z
\right]
\,d\widehat P_{n,Z}(z)
\right)^{1/2}\\
={}&
B\sqrt{d_X}
\left\|
\E_{\widehat P_n}[Y\mid X,Z]-\E_{P_0}[Y\mid X,Z]
\right\|_{L^2(\widehat P_{n,XZ})}.
\end{aligned}
\]
Since \Cref{ass:A5b} states $\left\|
\E_{\widehat P_n}[Y\mid X,Z]-\E_{P_0}[Y\mid X,Z]
\right\|_{L^2(\widehat P_{n,XZ})} = O_p(r_n)$ and \Cref{ass:A1} states $\|\Sigma(\widehat P_n)^{-1}\|_2\leq\kappa^{-1}$, we obtain
\[
\|\beta(\widehat P_n)-\beta_0\|_2
\leq
\frac{B\sqrt{d_X}}{\kappa}
\left\|
\E_{\widehat P_n}[Y\mid X,Z]-\E_{P_0}[Y\mid X,Z]
\right\|_{L^2(\widehat P_{n,XZ})}
=O_p(r_n).
\]
Combining Step 1 with Step 2 or Step 3 in the opening decomposition gives \[\widetilde\beta_{n,m}-\beta_0=O_p(m^{-1/2}+r_n).\]
\end{proof}

\subsection{Proof of \Cref{thm:calibration}}\label{app:calibration-proof}
\begin{proof}
We want to show that the calibrated estimator differs from the real reference only through the errors of each dataset. We first compute the exact effect of the outcome correction on the population coefficient. We then add the two sampling errors and, finally, the reference error.
Condition on the real data, the trained generator, and the independent pilot. Use $\widehat P_n$ for the uncalibrated law and define $\widehat P_n^{\rm cal}$ to be the law of $(X,Y^{\rm cal},Z)$ when $(X,Y,Z)$ has law $\widehat P_n$ and
\[
Y^{\rm cal}=Y+
 (\widehat\beta_n-\widehat\beta^{\rm pilot}_{n,m_{\rm cal}})^\top\{X-b(Z)\}.
\]
\noindent\textbf{Step 1: compute the corrected population coefficient.}
The correction leaves $(X,Z)$ unchanged, so the residual covariance matrix is unchanged. We therefore need only compute the corrected outcome residual. Taking conditional expectation under $\widehat P_n$ gives
\[
\begin{aligned}
\E_{\widehat P_n}[Y^{\rm cal}\mid Z]
&=\E_{\widehat P_n}[Y\mid Z]
 +(\widehat\beta_n-\widehat\beta^{\rm pilot}_{n,m_{\rm cal}})^\top
   \{\E_{\widehat P_n}[X\mid Z]-b(Z)\},\\
Y^{\rm cal}-\E_{\widehat P_n}[Y^{\rm cal}\mid Z]
&=Y-\E_{\widehat P_n}[Y\mid Z]
 +(\widehat\beta_n-\widehat\beta^{\rm pilot}_{n,m_{\rm cal}})^\top
   \{X-\E_{\widehat P_n}[X\mid Z]\}.
\end{aligned}
\]
The two occurrences of $b(Z)$ cancel. Multiply the second identity by $X-\E_{\widehat P_n}[X\mid Z]$, take expectation, and multiply on the left by the inverse of the unchanged residual covariance matrix. This gives
\begin{equation}\label{eq:calibration-error}
\begin{aligned}
\beta(\widehat P_n^{\rm cal})
&=\Sigma(\widehat P_n)^{-1}
 \E_{\widehat P_n}[(X-\E_{\widehat P_n}[X\mid Z])(Y-\E_{\widehat P_n}[Y\mid Z])]
 +\widehat\beta_n-\widehat\beta^{\rm pilot}_{n,m_{\rm cal}}\\
&=\widehat\beta_n+\beta(\widehat P_n)-\widehat\beta^{\rm pilot}_{n,m_{\rm cal}}.
\end{aligned}
\end{equation}
Thus the corrected population misses the reference by exactly the pilot's error, with its sign reversed.
\par\noindent\textbf{Step 2: pass from the corrected population to the fresh synthetic sample.}
The assumed residual-regression bounds are
\[
\widehat\beta^{\rm pilot}_{n,m_{\rm cal}}-\beta(\widehat P_n)=O_p(m_{\rm cal}^{-1/2}),
\qquad
\widetilde\beta^{\rm cal}_{n,m}-\beta(\widehat P_n^{\rm cal})=O_p(m^{-1/2}).
\]
Here the theorem assumes them for both the pilot and the corrected synthetic sample. Substitute~\Cref{eq:calibration-error} to obtain
\[
\begin{aligned}
\widetilde\beta^{\rm cal}_{n,m}-\widehat\beta_n
&=\{\widetilde\beta^{\rm cal}_{n,m}-\beta(\widehat P_n^{\rm cal})\}
  +\{\beta(\widehat P_n)-\widehat\beta^{\rm pilot}_{n,m_{\rm cal}}\}\\
&=O_p(m^{-1/2}+m_{\rm cal}^{-1/2}).
\end{aligned}
\]
\par\noindent\textbf{Step 3: add the real-reference error.}
Since $\widehat\beta_n-\beta_0=O_p(n^{-1/2})$,
\[
\widetilde\beta^{\rm cal}_{n,m}-\beta_0
=\{\widetilde\beta^{\rm cal}_{n,m}-\widehat\beta_n\}
 +\{\widehat\beta_n-\beta_0\}
=O_p(n^{-1/2}+m_{\rm cal}^{-1/2}+m^{-1/2}).
\]
This proves the theorem. If both synthetic errors are $o_p(n^{-1/2})$, the calibrated estimator differs from the reference by $o_p(n^{-1/2})$ and has the same first-order limiting law.
\end{proof}

\subsection{Proof of \Cref{thm:finite-plm}}\label{app:finite-plm}
\begin{proof}


\Cref{thm:finite-plm} gives an error bound on the synthetic estimator under \Crefrange{ass:A7}{ass:A9} and the three regression properties \Crefrange{ass:A10}{ass:A12}. The proof proceeds in two steps.
\begin{itemize}
    \item Step 1: show the regressions fitted to the synthetic sample recover the real conditional means. 
    
    \item Step 2: show that recovering those conditional means is enough to recover $\beta_0$.
\end{itemize}

\noindent \textbf{Step 1: Show the regressions fitted to the synthetic sample recover the \textbf{real} conditional means.} To show this step, we want to control the two conditional errors: 
\[\bigl\|\widehat\E(Y\mid Z)-\E_{P_0}[Y\mid Z]\bigr\|_{L^2(P_{0,Z})}^2,\qquad\bigl\|\widehat\E(X\mid Z)-\E_{P_0}[X\mid Z]\bigr\|_{L^2(P_{0,Z})}^2.\] 
We will control the first term, i.e., the error for estimating $\E_{P_0}[Y\mid Z],$ and note that the same proof works for all $\E_{P_0}[X_{(j)}\mid Z]$ and thus the second term as well. We first perform the following expansion:
\[
\begin{aligned}
\E_{P_0}\!\left[(Y-\widehat\E(Y\mid Z))^2\right]
&= \E_{P_0}\!\left[(Y-\E_{P_0}[Y\mid Z]+\E_{P_0}[Y\mid Z]-\widehat\E(Y\mid Z))^2\right] \\
&= \E_{P_0}\!\left[(Y-\E_{P_0}[Y\mid Z])^2\right] + \E_{P_0}\!\left[(\E_{P_0}[Y\mid Z]-\widehat\E(Y\mid Z))^2\right] \\
&\quad + 2\E_{P_0}\!\left[(Y-\E_{P_0}[Y\mid Z])(\E_{P_0}[Y\mid Z]-\widehat\E(Y\mid Z))\right].
\end{aligned}
\]
Conditioning on $Z$ and taking the factor $\E_{P_0}[Y\mid Z]-\widehat\E(Y\mid Z)$ outside the inner expectation gives
\[
\begin{aligned}
&2\E_{(Y,Z)\sim P_{0,YZ}}\!\left[(Y-\E_{P_0}[Y\mid Z])(\E_{P_0}[Y\mid Z]-\widehat\E(Y\mid Z))\right] \\
\qquad={} &2\E_{Z\sim P_{0,Z}}\!\left[(\E_{P_0}[Y\mid Z]-\widehat\E(Y\mid Z))\E_{Y\sim P_{0,Y\mid Z}}\!\left[Y-\E_{P_0}[Y\mid Z]\right]\right] \\
\qquad={} &2\E_{Z\sim P_{0,Z}}\!\left[(\E_{P_0}[Y\mid Z]-\widehat\E(Y\mid Z))(\underbrace{\E_{P_0}[Y\mid Z]-\E_{P_0}[Y\mid Z]}_{0})\right]\\
\qquad={}&0.
\end{aligned}
\]
Consequently,
\[
\E_{P_0}\!\left[(Y-\widehat\E(Y\mid Z))^2\right] = \E_{P_0}\!\left[(Y-\E_{P_0}[Y\mid Z])^2\right] + \E_{P_0}\!\left[(\E_{P_0}[Y\mid Z]-\widehat\E(Y\mid Z))^2\right].
\]
Subtracting $\E_{P_0}\!\left[(Y-\E_{P_0}[Y\mid Z])^2\right]$ from both sides gives
\[
\begin{aligned}
\E_{P_0}\!\left[(Y-\widehat\E(Y\mid Z))^2\right] - \E_{P_0}\!\left[(Y-\E_{P_0}[Y\mid Z])^2\right]
&= \E_{P_0}\!\left[(\E_{P_0}[Y\mid Z]-\widehat\E(Y\mid Z))^2\right], \\
\E_{P_0}\!\left[(Y-\widehat\E(Y\mid Z))^2\right] - \E_{P_0}\!\left[(Y-\E_{P_0}[Y\mid Z])^2\right]
&= \left\|\widehat\E(Y\mid Z)-\E_{P_0}[Y\mid Z]\right\|_{L^2(P_{0,Z})}^2.
\end{aligned}
\]
The right hand term is exactly the term we want to control, which we now do by looking at the difference on the left.
\[
\begin{aligned}
&\E_{P_0}\!\left[(Y-\widehat\E(Y\mid Z))^2\right] - \E_{P_0}\!\left[(Y-\E_{P_0}[Y\mid Z])^2\right]\\
=&{}\underbrace{\left(\E_{P_0}\!\left[(Y-\widehat\E(Y\mid Z))^2\right] - \inf_{f\in\mathcal F_{n,m}}\E_{P_0}\!\left[(Y-f(Z))^2\right]\right)}_{\text{Term (i)}}\\
&+ \underbrace{\left(\inf_{f\in\mathcal F_{n,m}}\E_{P_0}\!\left[(Y-f(Z))^2\right] - \E_{P_0}\!\left[(Y-\E_{P_0}[Y\mid Z])^2\right]\right)}_{\text{Term (ii)}}.
\end{aligned}
\]
Consider Term~(ii). The bias--variance decomposition gives
\[
\begin{aligned}
\inf_{f\in\mathcal F_{n,m}}\E_{P_0}\!\left[(Y-f(Z))^2\right] - \E_{P_0}\!\left[(Y-\E_{P_0}[Y\mid Z])^2\right] 
={} &\inf_{f\in\mathcal F_{n,m}}\left\|f-\E_{P_0}[Y\mid Z]\right\|_{L^2(P_{0,Z})}^2
\leq a_{n,m}^2,
\end{aligned}
\]
where the final inequality is the approximation bound in \Cref{ass:A11}. 

It remains to bound Term~(i). For the regression of $Y$ fitted on each training fold, \Cref{ass:A12} states that
\[
\E_{\widehat P_n}\!\left[(Y-\widehat\E(Y\mid Z))^2\right] - \inf_{f\in\mathcal F_{n,m}}\E_{\widehat P_n}\!\left[(Y-f(Z))^2\right] = O_p(e_{n,m}),
\]
where the expectations evaluate squared loss on an independent draw from $\widehat P_n$. To use this bound for Term~(i), we compare the loss of each $f\in\mathcal F_{n,m}$ under the two laws. Let $(y,z)$ and $(y',z')$ denote a real and a synthetic observation, respectively. \Cref{ass:A7} requires $|Y|\leq B$ almost surely under both $P_0$ and $\widehat P_n$. \Cref{ass:A10} requires every $f\in\mathcal F_{n,m}$ to satisfy $|f(z)|\leq 2B$ for every $z$ and $|f(z)-f(z')|\leq\Lambda_{n,m}\|z-z'\|_2$ for every $z,z'$. Thus $|y-f(z)|$ and $|y'-f(z')|$ are each at most $B+2B=3B$. Recalling that $|a^2-b^2|=|a+b|\,|a-b|$ gives
\[
\begin{aligned}
&\left|(y-f(z))^2-(y'-f(z'))^2\right| \\
={} &\left|(y-f(z))+(y'-f(z'))\right|\left|(y-y')-(f(z)-f(z'))\right| \\
\leq{} &6B\left(|y-y'|+\Lambda_{n,m}\|z-z'\|_2\right).
\end{aligned}
\]
To compare the expected losses, let $\pi$ be any coupling of $(X,Y,Z)\sim P_0$ and $(X',Y',Z')\sim\widehat P_n$. Writing both expectations as integrals under $\pi$ and applying the preceding bound gives
\[
\begin{aligned}
{}&\left|\E_{P_0}\!\left[(Y-f(Z))^2\right]-\E_{\widehat P_n}\!\left[(Y-f(Z))^2\right]\right| \\
={} &\left|\int \left[(y-f(z))^2-(y'-f(z'))^2\right]\,d\pi\right| \\
\leq{} &\int \left|(y-f(z))^2-(y'-f(z'))^2\right|\,d\pi \\
\leq{} &6B\int \left(|y-y'|+\Lambda_{n,m}\|z-z'\|_2\right)\,d\pi.
\end{aligned}
\]
The ground metric in~\Cref{eq:ground-distance} is $d((x,y,z),(x',y',z'))=\|x-x'\|_2+|y-y'|+\|z-z'\|_2$, so
\[
|y-y'|+\Lambda_{n,m}\|z-z'\|_2 \leq (1+\Lambda_{n,m})d((x,y,z),(x',y',z')).
\]
The expected loss difference is therefore bounded by $6B(1+\Lambda_{n,m})\int d((x,y,z),(x',y',z'))\,d\pi$ for every coupling $\pi$. Taking the infimum over couplings gives
\[
\left|\E_{P_0}\!\left[(Y-f(Z))^2\right]-\E_{\widehat P_n}\!\left[(Y-f(Z))^2\right]\right|
\leq 6B(1+\Lambda_{n,m})W_1(P_0,\widehat P_n).
\]
Returning to Term~(i), add and subtract the fitted loss and the best loss under $\widehat P_n$. The triangle inequality gives
\[
\begin{aligned}
\text{Term (i)}
&\leq \left|\E_{P_0}\!\left[(Y-\widehat\E(Y\mid Z))^2\right] - \E_{\widehat P_n}\!\left[(Y-\widehat\E(Y\mid Z))^2\right]\right| \\
&\quad + \left(\E_{\widehat P_n}\!\left[(Y-\widehat\E(Y\mid Z))^2\right] - \inf_{f\in\mathcal F_{n,m}}\E_{\widehat P_n}\!\left[(Y-f(Z))^2\right]\right) \\
&\quad + \left|\inf_{f\in\mathcal F_{n,m}}\E_{\widehat P_n}\!\left[(Y-f(Z))^2\right] - \inf_{f\in\mathcal F_{n,m}}\E_{P_0}\!\left[(Y-f(Z))^2\right]\right|.
\end{aligned}
\]
The middle term is $O_p(e_{n,m})$ by \Cref{ass:A12}. The Wasserstein bound applies to the first term because the fitted regression belongs to $\mathcal F_{n,m}$. It also bounds the last term because 
\[
\begin{aligned}
&\left|\inf_{f\in\mathcal F_{n,m}}\E_{\widehat P_n}\!\left[(Y-f(Z))^2\right]-\inf_{f\in\mathcal F_{n,m}}\E_{P_0}\!\left[(Y-f(Z))^2\right]\right|\\
\leq &\sup_{f\in\mathcal F_{n,m}}\left|\E_{\widehat P_n}\!\left[(Y-f(Z))^2\right]-\E_{P_0}\!\left[(Y-f(Z))^2\right]\right| \\
\leq &6B(1+\Lambda_{n,m})W_1(P_0,\widehat P_n).
\end{aligned}
\]
Hence
\[
\text{Term (i)} \leq 12B(1+\Lambda_{n,m})W_1(P_0,\widehat P_n) + O_p(e_{n,m}).
\]
Combining the bounds for Terms~(i) and~(ii) and using $W_1(P_0,\widehat P_n)=O_p(r_n)$ from \Cref{ass:A9} gives
\[
\begin{aligned}
\left\|\widehat\E(Y\mid Z)-\E_{P_0}[Y\mid Z]\right\|_{L^2(P_{0,Z})}^2
&\leq \underbrace{12B(1+\Lambda_{n,m})W_1(P_0,\widehat P_n)+O_p(e_{n,m})}_{\text{Term (i)}}
+ \underbrace{a_{n,m}^2}_{\text{Term (ii)}} \\
&= O_p\!\left(a_{n,m}^2+(1+\Lambda_{n,m})r_n+e_{n,m}\right).
\end{aligned}
\]
The same argument gives the same bound for each coordinate $X_{(j)}$. Since $d_X$ is fixed, the same bound holds for $\left\|\widehat\E(X\mid Z)-\E_{P_0}[X\mid Z]\right\|_{L^2(P_{0,Z})}^2$ up to a constant factor of $d_X$.


\noindent\textbf{Step 2: Show that recovering those conditional means is enough to recover $\beta_0$.} The following will proceed similarly to Step~1 of \Cref{app:sharp-plm}, but with additional terms to handle. Recall that
\[
\widetilde\beta^{\rm reg}_{n,m}
=
\underbrace{\left\{\sum_{i=1}^m [\widetilde X_i-\widehat\E^{\rm reg}_{-i}(X\mid\widetilde Z_i)][\widetilde X_i-\widehat\E^{\rm reg}_{-i}(X\mid\widetilde Z_i)]^\top\right\}^{-1}}_{\text{Term (i)}}
\underbrace{\sum_{i=1}^m [\widetilde X_i-\widehat\E^{\rm reg}_{-i}(X\mid\widetilde Z_i)][\widetilde Y_i-\widehat\E^{\rm reg}_{-i}(Y\mid\widetilde Z_i)]}_{\text{Term (ii)}}.
\]
First consider Term (i). We may expand the following:
\[
\begin{aligned}
\widetilde X_i-\widehat\E^{\rm reg}_{-i}(X\mid\widetilde Z_i)
&= \underbrace{\left(\widetilde X_i-\E_{\widehat P_n}(X\mid\widetilde Z_i)\right)}_{R_{1i}}
 + \underbrace{\left(\E_{\widehat P_n}(X\mid\widetilde Z_i)-\widehat\E^{\rm reg}_{-i}(X\mid\widetilde Z_i)\right)}_{R_{2i}}, \\
\text{Term (i)}
&= \left\{\sum_{i=1}^m [R_{1i}+R_{2i}][R_{1i}+R_{2i}]^\top\right\}^{-1} \\
&= \left\{\sum_{i=1}^m \left[R_{1i}R_{1i}^\top+R_{1i}R_{2i}^\top+R_{2i}R_{1i}^\top+R_{2i}R_{2i}^\top\right]\right\}^{-1}.
\end{aligned}
\]
Then suppose that the first fold contains the indices $1,\ldots,m_1$. Conditional on $\widehat P_n$ and the second fold, the observations in the first fold are independent. Taking the expectations below with the fitted regression held fixed, we have
\[
\begin{aligned}
\frac{1}{m_1}\sum_{i=1}^{m_1} R_{1i}R_{1i}^\top
&= \Sigma(\widehat P_n)+O_p(m^{-1/2}), \\
\frac{1}{m_1}\sum_{i=1}^{m_1} R_{1i}R_{2i}^\top
&= \E_{\widehat P_n}[R_{1i}R_{2i}^\top]+O_p(m^{-1/2})=0+O_p(m^{-1/2}), \\
\frac{1}{m_1}\sum_{i=1}^{m_1} R_{2i}R_{1i}^\top
&= \E_{\widehat P_n}[R_{2i}R_{1i}^\top]+O_p(m^{-1/2})=0+O_p(m^{-1/2}), \\
\frac{1}{m_1}\sum_{i=1}^{m_1} R_{2i}R_{2i}^\top
&= \E_{\widehat P_n}[R_{2i}R_{2i}^\top]+O_p(m^{-1/2}).
\end{aligned}
\]
Because of \Cref{ass:A7,ass:A10}, the observations and fitted regressions are bounded, giving the $O_p(m^{-1/2})$ error in each line. The two cross expectations vanish because $\E_{\widehat P_n}[R_{1i}\mid\widetilde Z_i]=0$ and $R_{2i}$ is fixed given $\widetilde Z_i$ and the training fold. In the last line, $\|\E_{\widehat P_n}[R_{2i}R_{2i}^\top]\|_2\leq\E_{\widehat P_n}[\|R_{2i}\|_2^2]$. This squared error is under $\widehat P_n$, whereas Step~1 bounds the squared error under $P_0$. Retaining this term and combining the folds gives
\[
\begin{aligned}
\sum_{i=1}^{m_1}[\widetilde X_i-\widehat\E^{\rm reg}_{-i}(X\mid\widetilde Z_i)][\widetilde X_i-\widehat\E^{\rm reg}_{-i}(X\mid\widetilde Z_i)]^\top
&=m_1\Sigma(\widehat P_n)+\sum_{i=1}^{m_1}\E_{\widehat P_n}[R_{2i}R_{2i}^\top]+O_p(m_1^{1/2}), \\
\sum_{i=1}^{m}[\widetilde X_i-\widehat\E^{\rm reg}_{-i}(X\mid\widetilde Z_i)][\widetilde X_i-\widehat\E^{\rm reg}_{-i}(X\mid\widetilde Z_i)]^\top
&=(m_1+m_2)\Sigma(\widehat P_n)+\sum_{i=1}^{m}\E_{\widehat P_n}[R_{2i}R_{2i}^\top]+O_p(m_1^{1/2}+m_2^{1/2}) \\
&=m\Sigma(\widehat P_n)+\sum_{i=1}^{m}\E_{\widehat P_n}[R_{2i}R_{2i}^\top]+O_p(m^{1/2}).
\end{aligned}
\]
We now figure out what $m\Sigma(\widehat P_n)+\sum_{i=1}^{m}\E_{\widehat P_n}[R_{2i}R_{2i}^\top]$ is:
\[
\begin{aligned}
&\E_{\widehat P_n}\!\left[\left(\widetilde X_i-\widehat\E^{\rm reg}_{-i}(X\mid\widetilde Z_i)\right)\left(\widetilde X_i-\widehat\E^{\rm reg}_{-i}(X\mid\widetilde Z_i)\right)^\top\right]
\\= 
{}&\E_{\widehat P_n}\!\left[(R_{1i}+R_{2i})(R_{1i}+R_{2i})^\top\right] \\
= {}&\underbrace{\E_{\widehat P_n}[R_{1i}R_{1i}^\top]}_{\Sigma(\widehat P_n)}
  + \underbrace{\E_{\widehat P_n}[R_{1i}R_{2i}^\top]}_{0}
  + \underbrace{\E_{\widehat P_n}[R_{2i}R_{1i}^\top]}_{0}
  + \E_{\widehat P_n}[R_{2i}R_{2i}^\top] \\
= {}&\Sigma(\widehat P_n)+\E_{\widehat P_n}[R_{2i}R_{2i}^\top].
\end{aligned}
\]
Then we write
\[
\begin{aligned}
\text{Term (i)}
&=\left\{m\Sigma(P_0)-m\Sigma(P_0)+m\Sigma(\widehat P_n)
+\sum_{i=1}^{m}\E_{\widehat P_n}[R_{2i}R_{2i}^\top]+O_p(m^{1/2})\right\}^{-1} \\
&=\left\{m\Sigma(P_0)+\underbrace{\sum_{i=1}^{m}
\left[\Sigma(\widehat P_n)+\E_{\widehat P_n}[R_{2i}R_{2i}^\top]-\Sigma(P_0)\right]}_{\text{}}
+O_p(m^{1/2})\right\}^{-1}.
\end{aligned}
\]
We now just need to bound the term inside the brace. Write
\[\begin{aligned}
H_i&=\left(X-\widehat\E^{\rm reg}_{-i}(X\mid Z)\right)\left(X-\widehat\E^{\rm reg}_{-i}(X\mid Z)\right)^\top,\\
\widetilde H_i &=\left(\widetilde X_i-\widehat\E^{\rm reg}_{-i}(X\mid\widetilde Z_i)\right)\left(\widetilde X_i-\widehat\E^{\rm reg}_{-i}(X\mid\widetilde Z_i)\right)^\top.
\end{aligned}
\]
Adding and subtracting $\E_{P_0}[H_i]$ in each summand gives
\[
\begin{aligned}
\Sigma(\widehat P_n)+\E_{\widehat P_n}[R_{2i}R_{2i}^\top]-\Sigma(P_0)
&=\E_{\widehat P_n}[\widetilde H_i]-\Sigma(P_0) \\
&=\left\{\E_{\widehat P_n}[\widetilde H_i]-\E_{P_0}[H_i]\right\}
+\left\{\E_{P_0}[H_i]-\Sigma(P_0)\right\}.
\end{aligned}
\]
Consider the first difference in braces, $\left\{\E_{\widehat P_n}[\widetilde H_i]-\E_{P_0}[H_i]\right\}$. To apply the $W_1$ bound from Step~1, we first bound how much one entry of the fitted residual product changes between two observations. Each entry is the product of two residual coordinates. By \Cref{ass:A7,ass:A10}, each coordinate is bounded in absolute value by $B+2B=3B$, and its change between two observations under $d$ is at most $(1+\Lambda_{n,m})d$. Writing $u,v$ for the two coordinates at the first observation and $u',v'$ for their values at the second gives
\[
|uv-u'v'|
=\left|u(v-v')+v'(u-u')\right|
\leq |u|\,|v-v'|+|v'|\,|u-u'|
\leq 6B(1+\Lambda_{n,m})d.
\]
Let $\pi$ be any coupling of $(X,Y,Z)\sim P_0$ and $(\widetilde X_i,\widetilde Y_i,\widetilde Z_i)\sim\widehat P_n$. Integrating the entrywise bound under $\pi$ gives, for each $j,k$,
\[
\begin{aligned}
\left|\E_{\widehat P_n}[(\widetilde H_i)_{jk}]-\E_{P_0}[(H_i)_{jk}]\right|
&=\left|\int\left[(\widetilde H_i)_{jk}-(H_i)_{jk}\right]\,d\pi\right| \\
&\leq 6B(1+\Lambda_{n,m})\int d\!\left((X,Y,Z),(\widetilde X_i,\widetilde Y_i,\widetilde Z_i)\right)\,d\pi.
\end{aligned}
\]
Taking the infimum over $\pi$ and using $\|A\|_2\leq d_X\max_{j,k}|A_{jk}|$ gives
\[
\left\|\E_{\widehat P_n}[\widetilde H_i]-\E_{P_0}[H_i]\right\|_2
\leq 6B d_X(1+\Lambda_{n,m})W_1(P_0,\widehat P_n)
=O_p\!\left((1+\Lambda_{n,m})r_n\right),
\]
where the last equality uses $W_1(P_0,\widehat P_n)=O_p(r_n)$ from \Cref{ass:A9}.
Now consider the second difference in braces, $\left\{\E_{P_0}[H_i]-\Sigma(P_0)\right\}$. Write
\[
X-\widehat\E^{\rm reg}_{-i}(X\mid Z)
=\underbrace{\left(X-\E_{P_0}[X\mid Z]\right)}_{U}
+\underbrace{\left(\E_{P_0}[X\mid Z]-\widehat\E^{\rm reg}_{-i}(X\mid Z)\right)}_{D_i}.
\]
Note that $\E_{P_0}[U\mid Z]=0$, and $D_i$ is a deterministic function of $Z$, so both cross terms of the expansion disappear:
\[
\begin{aligned}
\E_{P_0}[H_i]
&=\underbrace{\E_{P_0}[UU^\top]}_{\Sigma(P_0)}
+\underbrace{\E_{P_0}[UD_i^\top]}_{0}
+\underbrace{\E_{P_0}[D_iU^\top]}_{0}
+\E_{P_0}[D_iD_i^\top].
\end{aligned}
\]
Thus
\[
\begin{aligned}
\left\|\E_{P_0}[H_i]-\Sigma(P_0)\right\|_2
&=\left\|\E_{P_0}[D_iD_i^\top]\right\|_2 \\
&\leq \E_{P_0}\|D_i\|_2^2
=\E_{P_0}\!\left[\left\|\E_{P_0}[X\mid Z]-\widehat\E^{\rm reg}_{-i}(X\mid Z)\right\|_2^2\right] \\
&=O_p\!\left(a_{n,m}^2+(1+\Lambda_{n,m})r_n+e_{n,m}\right).
\end{aligned}
\]
Putting the two together, we get
\[
\begin{aligned}
\left\|\Sigma(\widehat P_n)+\E_{\widehat P_n}[R_{2i}R_{2i}^\top]-\Sigma(P_0)\right\|_2
&\leq \left\|\E_{\widehat P_n}[\widetilde H_i]-\E_{P_0}[H_i]\right\|_2
+\left\|\E_{P_0}[H_i]-\Sigma(P_0)\right\|_2 \\
&\leq 6B d_X(1+\Lambda_{n,m})W_1(P_0,\widehat P_n)+\E_{P_0}\|D_i\|_2^2 \\
&=O_p\!\left(a_{n,m}^2+(1+\Lambda_{n,m})r_n+e_{n,m}\right).
\end{aligned}
\]
Within each fold, all observations use the same fitted regression, so the summand is the same for every $i$ in that fold. Applying the bound to the $m_1$ copies from the first fold and the $m_2$ copies from the second gives
\[
\left\|\sum_{i=1}^{m}\left[\Sigma(\widehat P_n)+\E_{\widehat P_n}[R_{2i}R_{2i}^\top]-\Sigma(P_0)\right]\right\|_2
=O_p\!\left(m\left(a_{n,m}^2+(1+\Lambda_{n,m})r_n+e_{n,m}\right)\right).
\]
and thus
\[
\begin{aligned}
\text{Term (i)}
&=\left\{m\Sigma(P_0)+O_p\!\left(m\left(a_{n,m}^2+(1+\Lambda_{n,m})r_n+e_{n,m}\right)\right)+O_p(m^{1/2})\right\}^{-1} \\
&=\frac{1}{m}\left\{\Sigma(P_0)+O_p\!\left(a_{n,m}^2+(1+\Lambda_{n,m})r_n+e_{n,m}+m^{-1/2}\right)\right\}^{-1}.
\end{aligned}
\]
By \Cref{ass:A7}, the smallest eigenvalue of $\Sigma(P_0)$ is bounded below by a fixed $\kappa>0$. Since the error inside the braces converges to zero in probability, matrix inversion is locally Lipschitz around $\Sigma(P_0)$, giving
\[
\text{Term (i)}
=\frac{1}{m}\left\{\Sigma(P_0)^{-1}+O_p\!\left(a_{n,m}^2+(1+\Lambda_{n,m})r_n+e_{n,m}+m^{-1/2}\right)\right\}.
\]
Now consider Term (ii). Now write that
\[
\begin{aligned}
\widetilde X_i-\widehat\E^{\rm reg}_{-i}(X\mid\widetilde Z_i)
&=\underbrace{\left(\widetilde X_i-\E_{\widehat P_n}(X\mid\widetilde Z_i)\right)}_{R_{1i}}
+\underbrace{\left(\E_{\widehat P_n}(X\mid\widetilde Z_i)-\widehat\E^{\rm reg}_{-i}(X\mid\widetilde Z_i)\right)}_{R_{2i}}. \\
\widetilde Y_i-\widehat\E^{\rm reg}_{-i}(Y\mid\widetilde Z_i)
&=\underbrace{\left(\widetilde Y_i-\E_{\widehat P_n}(Y\mid\widetilde Z_i)\right)}_{G_{1i}}
+\underbrace{\left(\E_{\widehat P_n}(Y\mid\widetilde Z_i)-\widehat\E^{\rm reg}_{-i}(Y\mid\widetilde Z_i)\right)}_{G_{2i}}.
\end{aligned}
\]
Thus
\[
\begin{aligned}
\text{Term (ii)}
&=\sum_{i=1}^{m}(R_{1i}+R_{2i})(G_{1i}+G_{2i}) \\
&=\sum_{i=1}^{m}\left[R_{1i}G_{1i}+R_{1i}G_{2i}+R_{2i}G_{1i}+R_{2i}G_{2i}\right].
\end{aligned}
\]
Conditional on $\widehat P_n$ and the second fold, the observations $i=1,\ldots,m_1$ in the first fold are independent. Since the four products are bounded, their first-fold averages satisfy
\[
\begin{aligned}
\frac{1}{m_1}\sum_{i=1}^{m_1}R_{1i}G_{1i}
&=\E_{\widehat P_n}[R_{1i}G_{1i}]+O_p(m^{-1/2}), \\
\frac{1}{m_1}\sum_{i=1}^{m_1}R_{1i}G_{2i}
&=\E_{\widehat P_n}[R_{1i}G_{2i}]+O_p(m^{-1/2})=0+O_p(m^{-1/2}), \\
\frac{1}{m_1}\sum_{i=1}^{m_1}R_{2i}G_{1i}
&=\E_{\widehat P_n}[R_{2i}G_{1i}]+O_p(m^{-1/2})=0+O_p(m^{-1/2}), \\
\frac{1}{m_1}\sum_{i=1}^{m_1}R_{2i}G_{2i}
&=\E_{\widehat P_n}[R_{2i}G_{2i}]+O_p(m^{-1/2}).
\end{aligned}
\]
The expectation of $R_{1i}G_{2i}$ vanishes because $\E_{\widehat P_n}[R_{1i}\mid\widetilde Z_i]=0$ and $G_{2i}$ is fixed given $\widetilde Z_i$ and the second fold. The expectation of $R_{2i}G_{1i}$ vanishes because $\E_{\widehat P_n}[G_{1i}\mid\widetilde Z_i]=0$ and $R_{2i}$ is fixed given the same information. We will just need to compute the terms $\E_{\widehat P_n}[R_{1i}G_{1i}]$ and $\E_{\widehat P_n}[R_{2i}G_{2i}]$. For $\E_{\widehat P_n}[R_{1i}G_{1i}]$, conditioning on $\widetilde Z_i$ gives
\[
\begin{aligned}
\E_{\widehat P_n}[R_{1i}G_{1i}]
&=\E_{\widehat P_n}\!\left[
\left(\widetilde X_i-\E_{\widehat P_n}[X\mid\widetilde Z_i]\right)
\left(\widetilde Y_i-\E_{\widehat P_n}[Y\mid\widetilde Z_i]\right)\right] \\
&=\E_{\widehat P_n}[\widetilde X_i\widetilde Y_i]
-\underbrace{\E_{\widehat P_n}\!\left[R_{1i}\,\E_{\widehat P_n}[Y\mid\widetilde Z_i]\right]}_{0}
-\underbrace{\E_{\widehat P_n}\!\left[\E_{\widehat P_n}[X\mid\widetilde Z_i]\,G_{1i}\right]}_{0}
-\E_{\widehat P_n}\!\left[\E_{\widehat P_n}[X\mid\widetilde Z_i]\E_{\widehat P_n}[Y\mid\widetilde Z_i]\right] \\
&=\E_{\widehat P_n}[\widetilde X_i\widetilde Y_i]
-\E_{\widehat P_n}\!\left[\E_{\widehat P_n}[X\mid\widetilde Z_i]\E_{\widehat P_n}[Y\mid\widetilde Z_i]\right].
\end{aligned}
\]
For $\E_{\widehat P_n}[R_{2i}G_{2i}]$, both factors are functions of $\widetilde Z_i$ once the training fold is fixed. Thus
\[
\E_{\widehat P_n}[R_{2i}G_{2i}]
=\E_{\widetilde Z_i\sim\widehat P_{n,Z}}\!\left[
\left(\E_{\widehat P_n}[X\mid\widetilde Z_i]-\widehat\E^{\rm reg}_{-i}(X\mid\widetilde Z_i)\right)
\left(\E_{\widehat P_n}[Y\mid\widetilde Z_i]-\widehat\E^{\rm reg}_{-i}(Y\mid\widetilde Z_i)\right)\right].
\]
Adding $\E_{\widehat P_n}[R_{1i}G_{1i}]$ and $\E_{\widehat P_n}[R_{2i}G_{2i}]$ gives
\[
\begin{aligned}
&\E_{\widehat P_n}[R_{1i}G_{1i}]+\E_{\widehat P_n}[R_{2i}G_{2i}] \\
= {}&\E_{\widehat P_n}[\widetilde X_i\widetilde Y_i]
  -\E_{\widehat P_n}\!\left[\E_{\widehat P_n}[X\mid\widetilde Z_i]\E_{\widehat P_n}[Y\mid\widetilde Z_i]\right] \\
&+\E_{\widetilde Z_i\sim\widehat P_{n,Z}}\!\left[
  \left(\E_{\widehat P_n}[X\mid\widetilde Z_i]-\widehat\E^{\rm reg}_{-i}(X\mid\widetilde Z_i)\right)
  \left(\E_{\widehat P_n}[Y\mid\widetilde Z_i]-\widehat\E^{\rm reg}_{-i}(Y\mid\widetilde Z_i)\right)\right] \\
= {}&\E_{\widehat P_n}[\widetilde X_i\widetilde Y_i]
  +\underbrace{\E_{\widetilde Z_i\sim\widehat P_{n,Z}}\!\left[
  -\E_{\widehat P_n}[X\mid\widetilde Z_i]\E_{\widehat P_n}[Y\mid\widetilde Z_i]
  +\E_{\widehat P_n}[X\mid\widetilde Z_i]\E_{\widehat P_n}[Y\mid\widetilde Z_i]\right]}_{0} \\
&-\E_{\widetilde Z_i\sim\widehat P_{n,Z}}\!\left[
  \E_{\widehat P_n}[X\mid\widetilde Z_i]\widehat\E^{\rm reg}_{-i}(Y\mid\widetilde Z_i)\right]
  -\E_{\widetilde Z_i\sim\widehat P_{n,Z}}\!\left[
  \widehat\E^{\rm reg}_{-i}(X\mid\widetilde Z_i)\E_{\widehat P_n}[Y\mid\widetilde Z_i]\right] \\
&+\E_{\widetilde Z_i\sim\widehat P_{n,Z}}\!\left[
  \widehat\E^{\rm reg}_{-i}(X\mid\widetilde Z_i)\widehat\E^{\rm reg}_{-i}(Y\mid\widetilde Z_i)\right].
\end{aligned}
\]
Once the training fold is fixed, each fitted prediction is a deterministic function of $\widetilde Z_i$. Thus,
\[
\begin{aligned}
\E_{\widetilde Z_i\sim\widehat P_{n,Z}}\!\left[\E_{\widehat P_n}[X\mid\widetilde Z_i]\widehat\E^{\rm reg}_{-i}(Y\mid\widetilde Z_i)\right]
&=\E_{\widetilde Z_i\sim\widehat P_{n,Z}}\!\left[
\E_{\widehat P_n}\!\left[\widetilde X_i\,\widehat\E^{\rm reg}_{-i}(Y\mid\widetilde Z_i)\,\middle|\,\widetilde Z_i\right]\right] \\
&=\E_{\widehat P_n}\!\left[\widetilde X_i\,\widehat\E^{\rm reg}_{-i}(Y\mid\widetilde Z_i)\right], \\
\E_{\widetilde Z_i\sim\widehat P_{n,Z}}\!\left[\widehat\E^{\rm reg}_{-i}(X\mid\widetilde Z_i)\E_{\widehat P_n}[Y\mid\widetilde Z_i]\right]
&=\E_{\widetilde Z_i\sim\widehat P_{n,Z}}\!\left[
\E_{\widehat P_n}\!\left[\widehat\E^{\rm reg}_{-i}(X\mid\widetilde Z_i)\,\widetilde Y_i\,\middle|\,\widetilde Z_i\right]\right] \\
&=\E_{\widehat P_n}\!\left[\widehat\E^{\rm reg}_{-i}(X\mid\widetilde Z_i)\,\widetilde Y_i\right].
\end{aligned}
\]
Substituting these two equalities and factoring gives
\[
\begin{aligned}
&\E_{\widehat P_n}[R_{1i}G_{1i}]+\E_{\widehat P_n}[R_{2i}G_{2i}]\\
= {}&\E_{\widehat P_n}\!\left[
\widetilde X_i\widetilde Y_i-\widetilde X_i\,\widehat\E^{\rm reg}_{-i}(Y\mid\widetilde Z_i)
-\widehat\E^{\rm reg}_{-i}(X\mid\widetilde Z_i)\,\widetilde Y_i
+\widehat\E^{\rm reg}_{-i}(X\mid\widetilde Z_i)\widehat\E^{\rm reg}_{-i}(Y\mid\widetilde Z_i)\right]\\
= {}&\E_{\widehat P_n}\!\left[
\left(\widetilde X_i-\widehat\E^{\rm reg}_{-i}(X\mid\widetilde Z_i)\right)
\left(\widetilde Y_i-\widehat\E^{\rm reg}_{-i}(Y\mid\widetilde Z_i)\right)\right].
\end{aligned}
\]
To evaluate $\E_{P_0}\!\left[\left(X-\widehat\E^{\rm reg}_{-i}(X\mid Z)\right)\left(Y-\widehat\E^{\rm reg}_{-i}(Y\mid Z)\right)\right]$. Write
\[
\begin{aligned}
X-\widehat\E^{\rm reg}_{-i}(X\mid Z)
&=\underbrace{\left(X-\E_{P_0}[X\mid Z]\right)}_{U}
+\underbrace{\left(\E_{P_0}[X\mid Z]-\widehat\E^{\rm reg}_{-i}(X\mid Z)\right)}_{D_i}, \\
Y-\widehat\E^{\rm reg}_{-i}(Y\mid Z)
&=\underbrace{\left(Y-\E_{P_0}[Y\mid Z]\right)}_{V}
+\underbrace{\left(\E_{P_0}[Y\mid Z]-\widehat\E^{\rm reg}_{-i}(Y\mid Z)\right)}_{F_i}.
\end{aligned}
\]
Since $D_i$ and $F_i$ are functions of $Z$, $\E_{P_0}[U\mid Z]=0$ and $\E_{P_0}[V\mid Z]=0$,
\[
\begin{aligned}
\E_{P_0}[(U+D_i)(V+F_i)]
&=\E_{P_0}[UV]+\underbrace{\E_{P_0}[UF_i]}_{0}
+\underbrace{\E_{P_0}[D_iV]}_{0}+\E_{P_0}[D_iF_i] \\
&=\Sigma(P_0)\beta_0+\E_{P_0}[D_iF_i].
\end{aligned}
\]
The partially linear model gives $V=U^\top\beta_0+\varepsilon$, with $\E_{P_0}[\varepsilon\mid X,Z]=0$. Thus
\[
\E_{P_0}[UV]
=\E_{P_0}[UU^\top]\beta_0+\E_{P_0}\!\left[U\underbrace{\E_{P_0}[\varepsilon\mid X,Z]}_{0}\right]
=\Sigma(P_0)\beta_0.
\]
Cauchy--Schwarz and the two squared regression error bounds from Step~1 give
\[
\left\|\E_{P_0}[D_iF_i]\right\|_2
\leq \left(\E_{P_0}\|D_i\|_2^2\right)^{1/2}\left(\E_{P_0}|F_i|^2\right)^{1/2}
=O_p\!\left(a_{n,m}^2+(1+\Lambda_{n,m})r_n+e_{n,m}\right).
\]
The product bound for Term (i) applies to each coordinate of the fitted $X$ residual multiplied by the fitted $Y$ residual, and both are bounded by $3B$ and are $(1+\Lambda_{n,m})$-Lipschitz. Thus,
\[
\begin{aligned}
&\left\|\E_{\widehat P_n}\!\left[
\left(\widetilde X_i-\widehat\E^{\rm reg}_{-i}(X\mid\widetilde Z_i)\right)
\left(\widetilde Y_i-\widehat\E^{\rm reg}_{-i}(Y\mid\widetilde Z_i)\right)\right]
-\E_{P_0}[(U+D_i)(V+F_i)]\right\|_2 \\
\leq& 6B\sqrt{d_X}(1+\Lambda_{n,m})W_1(P_0,\widehat P_n)
=O_p\!\left((1+\Lambda_{n,m})r_n\right).
\end{aligned}
\]
Consequently,
\[
\begin{aligned}
\E_{\widehat P_n}[R_{1i}G_{1i}]+\E_{\widehat P_n}[R_{2i}G_{2i}]
&=\E_{P_0}[(U+D_i)(V+F_i)]+O_p\!\left((1+\Lambda_{n,m})r_n\right) \\
&=\Sigma(P_0)\beta_0+O_p\!\left(a_{n,m}^2+(1+\Lambda_{n,m})r_n+e_{n,m}\right).
\end{aligned}
\]
Combining the two folds and including the sampling error gives
\[
\begin{aligned}
\frac{1}{m}\text{Term (ii)}
&=\frac{1}{m}\sum_{i=1}^{m}\left\{\E_{\widehat P_n}[R_{1i}G_{1i}]+\E_{\widehat P_n}[R_{2i}G_{2i}]\right\}
+O_p(m^{-1/2}) \\
&=\Sigma(P_0)\beta_0+O_p\!\left(a_{n,m}^2+(1+\Lambda_{n,m})r_n+e_{n,m}+m^{-1/2}\right).
\end{aligned}
\]
Multiplying Term (i) and Term (ii) gives
\[
\begin{aligned}
\widetilde\beta^{\rm reg}_{n,m}
&=\frac{1}{m}\left\{\Sigma(P_0)^{-1}
+O_p\!\left(a_{n,m}^2+(1+\Lambda_{n,m})r_n+e_{n,m}+m^{-1/2}\right)\right\} \\
&\quad\times m\left\{\Sigma(P_0)\beta_0
+O_p\!\left(a_{n,m}^2+(1+\Lambda_{n,m})r_n+e_{n,m}+m^{-1/2}\right)\right\} \\
&=\beta_0+O_p\!\left(a_{n,m}^2+(1+\Lambda_{n,m})r_n+e_{n,m}+m^{-1/2}\right).
\end{aligned}
\]

\end{proof}

\subsection{Proof of \Cref{cor:remedy3-implementations}.}\label{app:nn-construction}
\begin{proof}
\Cref{cor:remedy3-implementations} constructs two example regressions, (i) a constrained spline and (ii) a constrained NN, and then shows that both satisfy \Cref{def:constrained-regression}. We first construct the constrained spline, and then show that it satisfies the three conditions of \Cref{def:constrained-regression}: \Cref{ass:A10,ass:A11,ass:A12}. We then do the same with the constrained NN.

\noindent \textbf{(i) Constrained spline: Construction.}
We now define the standard tensor product space. Fix an integer order $k\geq\max\{2,\lceil\alpha\rceil \}$. Here ``order $k$'' means the polynomial pieces have degree at most $k-1$ (see \citealp{de1978practical}). Partition $[0,1]$ into $K_{n,m}$ equal intervals. In order to set the basis, use the equally spaced knots
\[
t_j=\frac{j}{K_{n,m}},
\qquad
j=-k+1,\ldots,K_{n,m}+k-1.
\]
Let $B_{i,k}$, $i=-k+1,\ldots,K_{n,m}-1$, denote the corresponding univariate B-spline basis functions restricted to $[0,1]$. Define $\mathcal V_{\alpha,K_{n,m}}$ to be the full tensor-product spline space spanned by
\[
\prod_{j=1}^{d_Z}B_{i_j,k}(z_j),
\qquad
(i_1,\ldots,i_{d_Z})
\in
\{-k+1,\ldots,K_{n,m}-1\}^{d_Z}.
\]
Since $k$ is fixed,
\[
\dim(\mathcal V_{\alpha,K_{n,m}})
=
(K_{n,m}+k-1)^{d_Z}
=
O(K_{n,m}^{d_Z}).
\]
Now define the constrained spline space to be
\[
\mathcal S_{\alpha,K_{n,m}}
=
\left\{
s\in\mathcal V_{\alpha,K_{n,m}}:
\|s\|_\infty\leq2B,\;
\Lip(s)\leq CL K_{n,m}^{\max\{1-\alpha,0\}}
\right\},
\]
where $C$ is chosen sufficiently large. If we note that the two constraints are convex and closed, and the range bound makes the resulting finite-dimensional class bounded, we observe $\mathcal S_{\alpha,K_{n,m}}$ is compact and convex. Finally, for each $V\in\{X_{(1)},\ldots,X_{(d_X)},Y\}$, we fit the regression by least squares over $\mathcal S_{\alpha,K_{n,m}}$:
\[
\widehat\E(V\mid Z)
\in
\arg\min_{s\in\mathcal S_{\alpha,K_{n,m}}}
\sum_i\{\widetilde V_i-s(\widetilde Z_i)\}^2,
\]
where the sum is over the synthetic observations used for the fit.

We now show that, under \Crefrange{ass:A7}{ass:A8}, the spline class satisfies \Crefrange{ass:A10}{ass:A11} and its least-squares fits satisfy \Cref{ass:A12}. We note that we actually defined the class $\mathcal S_{\alpha,K_{n,m}}$ specifically to satisfy \Cref{ass:A10}, with $\Lambda_{n,m} = CL K_{n,m}^{\max\{1-\alpha,0\}}$, and only need to prove \Cref{ass:A11,ass:A12}.


\noindent\textbf{\Cref{ass:A11} check: Show that for each $V\in\{X_{(1)},\ldots,X_{(d_X)},Y\}$, $\inf_{s\in\mathcal S_{\alpha,K_{n,m}}}\|s-\E_{P_0}[V\mid Z]\|_{L^2(P_{0,Z})}\leq a_{n,m}$, with $a_{n,m}=CL K_{n,m}^{-\alpha}$.} To show this, we first find a spline in the unconstrained spline class $\mathcal V_{\alpha,K_{n,m}}$ and then show that it satisfies the error bound. Then we show it also satisfies the two constraints of $\mathcal S_{\alpha,K_{n,m}}$ so that it in fact belongs to $\mathcal S_{\alpha,K_{n,m}}$, which will show \Cref{ass:A11}. We first state Lemma~3 of \citet{liu2022optimal}:

\begin{lemma}[Lemma~3 of \citealp{liu2022optimal}]\label{lem:liuspline}
For any $f\in\Lambda^\beta(F,\Omega)$, suppose that Assumption Liu-A2 is satisfied with some integer $k\geq\beta$. There exists a real sequence $c_{\mathbf{i}}$ such that $\sup_{\mathbf{x}\in\Omega}\left|\sum_{\mathbf{i}\in\Gamma}c_{\mathbf{i}}D_{\mathbf{i},k}(\mathbf{x})-f(\mathbf{x})\right|\leq A_f h^\beta$ and $|c_{\mathbf{i}}|\leq A_f$ for all $\mathbf{i}\in\Gamma$. Here $A_f>0$ is a constant only relying on $F,\beta,k$ and $\|f\|_{\sup}$. Moreover, it holds that $\sup_{f\in\Lambda^\beta(F,\Omega)}A_f<\infty$, where the upper bound only depends on $F$, $\beta$ and $k$.
\end{lemma}

In \citet{liu2022optimal}, $\Lambda^\beta(F,\Omega)$ is the set of functions on $\Omega=[0,1]^d$ whose H\"older norm of order $\beta$ is at most $F$, and Assumption Liu-A2 states that the knots are equally spaced and their common spacing $h$ tends to zero. \Cref{ass:A8} states that for each $V\in\{X_{(1)},\ldots,X_{(d_X)},Y\}$, the real conditional mean $z\mapsto\E_{P_0}[V\mid Z=z]$ has $C^\alpha$ norm at most $L$, so the H\"older condition in \Cref{lem:liuspline} is satisfied with $\beta=\alpha$ and $F=CL$. In our construction, $\Gamma=\{-k+1,\ldots,K_{n,m}-1\}^{d_Z}$, $D_{\mathbf{i},k}(z)=\prod_{j=1}^{d_Z}B_{i_j,k}(z_j)$, and $h=1/K_{n,m}$, so Liu's sum is a spline in $\mathcal V_{\alpha,K_{n,m}}$ that approximates $f$ with sup-norm error at most $A_f K_{n,m}^{-\alpha}$.

Before we apply the lemma, we want to show that the first constraint $\|s\|_\infty\leq 2B$ is satisfied. \Cref{ass:A7} states that $|V|\leq B$ almost surely under $P_0$, so $|\E_{P_0}[V\mid Z]|\leq B$ almost surely. \Cref{ass:A8} states that the conditional mean has a $C^\alpha$ version on $[0,1]^{d_Z}$. Because this bound holds almost surely and the conditional mean is continuous, the bound holds on the support of $Z$, but not necessarily outside it. In the case that the support of $Z$ is smaller than $[0,1]^{d_Z}$, we pick a function that matches the conditional mean on the support of $Z$ and is bounded in absolute value by $3B/2$ on the rest of the cube. We can do this by leaving the conditional mean's values on $[-B,B]$ unchanged and smoothly sending its values in $(B,\infty)$ to $(B, \frac{3}{2}B)$ and $(-\infty,-B)$ to $(-\frac{3}{2}B,-B)$. We call the resulting function $g_V$. If the support of $Z$ is the whole cube, we take $g_V$ to be the conditional mean itself.

Consequently, $g_V$ belongs to $\Lambda^\alpha(CL,[0,1]^{d_Z})$. Our knots are equally spaced with spacing $h=1/K_{n,m}$, which tends to zero as $K_{n,m}\to\infty$, and our spline order satisfies $k\geq\alpha$, so the conditions of \Cref{lem:liuspline} are satisfied. Applying \Cref{lem:liuspline} to $g_V$ with $\beta=\alpha$, $d=d_Z$, and $M=K_{n,m}$ therefore gives, for each $V$, a spline $s_V\in\mathcal V_{\alpha,K_{n,m}}$ satisfying
\[
\sup_{z\in[0,1]^{d_Z}}\left|s_V(z)-g_V(z)\right|
\leq CL K_{n,m}^{-\alpha}.
\]
Since $g_V$ matches the real conditional mean on the support of $Z$, this gives
\[
\|s_V-\E_{P_0}[V\mid Z]\|_{L^2(P_{0,Z})}
\leq CL K_{n,m}^{-\alpha}.
\]
The spline also satisfies the first constraint for all sufficiently large $K_{n,m}$, since
\[
\|s_V\|_\infty
\leq \|g_V\|_\infty+\sup_{z\in[0,1]^{d_Z}}\left|s_V(z)-g_V(z)\right|
\leq \frac{3B}{2}+CL K_{n,m}^{-\alpha}
\leq 2B.
\]
We now show that $s_V$ satisfies the second constraint, $\Lip(s_V)\leq CL K_{n,m}^{\max\{1-\alpha,0\}}$. Fix a grid cell $Q$ and a point $z_Q\in Q$. Since $g_V$ has $C^\alpha$ norm at most $CL$ and $Q$ has side length $1/K_{n,m}$,
\[
\sup_{z\in Q}|g_V(z)-g_V(z_Q)|
\leq CL K_{n,m}^{-\min\{\alpha,1\}}.
\]
Combining this with the uniform approximation bound gives
\[
\begin{aligned}
\sup_{z\in Q}|s_V(z)-g_V(z_Q)|
&\leq \sup_{z\in Q}|s_V(z)-g_V(z)|
+\sup_{z\in Q}|g_V(z)-g_V(z_Q)|\\
&\leq CL K_{n,m}^{-\min\{\alpha,1\}}.
\end{aligned}
\]
On $Q$, $s_V$ is a polynomial of fixed degree. The ``Markov brothers' inequality'' applied to the cell $Q$ gives, for any polynomial $p$ of fixed degree and each coordinate $\ell$,
\[
\sup_{z\in Q}|\partial_\ell p(z)|
\leq CK_{n,m}\sup_{z\in Q}|p(z)|.
\]
Applying this bound to $s_V-g_V(z_Q)$ gives, for each coordinate $\ell$,
\[
\sup_{z\in Q}|\partial_\ell s_V(z)|
\leq CK_{n,m}\sup_{z\in Q}|s_V(z)-g_V(z_Q)|
\leq CL K_{n,m}^{\max\{1-\alpha,0\}}.
\]
Since this holds on every cell and $s_V$ is continuous across the cell boundaries, it follows that
\[
\Lip(s_V)\leq CL K_{n,m}^{\max\{1-\alpha,0\}}.
\]

\noindent\textbf{\Cref{ass:A12} check: Show that for each $V\in\{X_{(1)},\ldots,X_{(d_X)},Y\}$, the least-squares fit on each synthetic training fold has excess prediction risk $O_p(e_{n,m})$ under $\widehat P_n$ relative to the best spline in $\mathcal S_{\alpha,K_{n,m}}$.} Explicitly, we want to show
\[
\E_{\widehat P_n}[(V-\widehat\E(V\mid Z))^2]
-
\inf_{s\in\mathcal S_{\alpha,K_{n,m}}}
\E_{\widehat P_n}[(V-s(Z))^2]
=
O_p\!\left(\frac{K_{n,m}^{d_Z}}{m}\right),
\]
where $e_{n,m} = \frac{K_{n,m}^{d_Z}}{m}.$ In the training-fold calculations for both the spline and the neural network, we write $m$ for the number of observations on the fold. Since the two folds have comparable sizes, the same rates hold with $m$ denoting the total synthetic sample size. We use the finite-dimensional least-squares result of \citet[Section 5.1, Example~1]{koltchinskii2011oracle}. In their notation, $\Pi$ denotes the distribution of the covariate, $g_*(x)=\E[Y\mid X=x]$ is the regression function, and $\widehat g$ is the least-squares empirical risk minimizer over $\mathcal G$ based on $m$ observations. Suppose that $L\subset L_2(\Pi)$ is a finite-dimensional linear space with $\dim(L)=d<\infty$, and let $\mathcal G\subset L$ be a convex class of functions taking values in $[0,1]$.

\begin{lemma}[\citealp{koltchinskii2011oracle}, Section 5.1, Example~1]\label{lem:koltchinskii}
Suppose that $Y$ takes values in $[0,1]$. Then, for every $t>0$,
\[
\mathbb P\left\{
\|\widehat g-g_*\|_{L_2(\Pi)}^2
\geq
\inf_{g\in\mathcal G}\|g-g_*\|_{L_2(\Pi)}^2
+
K\left(\frac{d}{m}+\frac{t}{m}\right)
\right\}
\leq Ce^{-t},
\]
with constants $K,C>0$.
\end{lemma}

We first confirm that, under our assumptions, we may apply this lemma. We take our $m$ synthetic samples to be independently and identically distributed from $\Pi=\widehat P_{n,Z}$ as required. The lemma applies to a least-squares fit $\widehat g$ over $\mathcal G$, and we fit $\widehat\E(V\mid Z)$ by least squares over $\mathcal S_{\alpha,K_{n,m}}$. We use $\mathcal S_{\alpha,K_{n,m}} = \mathcal G$, which is convex and contained in the finite-dimensional linear space $L = \mathcal V_{\alpha,K_{n,m}}$. Finally, the lemma requires the response and functions in $\mathcal G$ to take values in $[0,1]$. The only condition not yet satisfied is the $[0,1]$ bound. Instead, $V$ takes values in $[-B,B]$ and the splines take values in $[-2B,2B]$. We can satisfy the condition by rescaling both to $[0,1]$.

We can rescale by writing
\[
V\longmapsto\frac{V+2B}{4B},
\qquad
s(Z)\longmapsto\frac{s(Z)+2B}{4B}.
\]

Applying \Cref{lem:koltchinskii} to the rescaled response and spline class, and multiplying the squared errors by $16B^2$, gives
\[
\mathbb P\left\{
\begin{aligned}
&~~~\|\widehat\E(V\mid Z)-\E_{\widehat P_n}[V\mid Z]\|_{L^2(\widehat P_{n,Z})}^2\\
\geq{}&
\inf_{s\in\mathcal S_{\alpha,K_{n,m}}}
\|s-\E_{\widehat P_n}[V\mid Z]\|_{L^2(\widehat P_{n,Z})}^2
+
C\left(\frac{(K_{n,m}+k-1)^{d_Z}+1}{m}+\frac{t}{m}\right)
\end{aligned}
\right\}
\leq Ce^{-t}.
\]
and thus
\[
\mathbb P\left\{
\begin{aligned}
&\|\widehat\E(V\mid Z)-\E_{\widehat P_n}[V\mid Z]\|_{L^2(\widehat P_{n,Z})}^2
-
\inf_{s\in\mathcal S_{\alpha,K_{n,m}}}
\|s-\E_{\widehat P_n}[V\mid Z]\|_{L^2(\widehat P_{n,Z})}^2\\
\geq{}&
C\left(\frac{(K_{n,m}+k-1)^{d_Z}+1}{m}+\frac{t}{m}\right)
\end{aligned}
\right\}
\leq Ce^{-t}.
\]
Fix $\varepsilon>0$ and choose $t>0$ such that $Ce^{-t}<\varepsilon$. Since $k$ and $d_Z$ are fixed and $K_{n,m}\geq1$, there is a constant $C_\varepsilon>0$ such that
\[
C\left(\frac{(K_{n,m}+k-1)^{d_Z}+1}{m}+\frac{t}{m}\right)
\leq C_\varepsilon\frac{K_{n,m}^{d_Z}}{m}.
\]
Therefore, for all $\varepsilon>0,$
\begin{align*}
\mathbb P\Biggl\{
\|\widehat\E(V\mid Z)-\E_{\widehat P_n}[V\mid Z]\|_{L^2(\widehat P_{n,Z})}^2
-
\inf_{s\in\mathcal S_{\alpha,K_{n,m}}}
\|s-\E_{\widehat P_n}[V\mid Z]\|_{L^2(\widehat P_{n,Z})}^2
&\geq
C_\varepsilon\frac{K_{n,m}^{d_Z}}{m}
\Biggr\}
<\varepsilon.\\
\intertext{Since this was for all $\varepsilon>0,$}
\|\widehat\E(V\mid Z)-\E_{\widehat P_n}[V\mid Z]\|_{L^2(\widehat P_{n,Z})}^2
-
\inf_{s\in\mathcal S_{\alpha,K_{n,m}}}
\|s-\E_{\widehat P_n}[V\mid Z]\|_{L^2(\widehat P_{n,Z})}^2
&=
O_p\!\left(\frac{K_{n,m}^{d_Z}}{m}\right).
\end{align*}
For each spline $s$, the bias variance decomposition gives
\[
\E_{\widehat P_n}[(V-s(Z))^2]
=
\E_{\widehat P_n}[(V-\E_{\widehat P_n}[V\mid Z])^2]
+
\|s-\E_{\widehat P_n}[V\mid Z]\|_{L^2(\widehat P_{n,Z})}^2.
\]
The first term on the right is the same for every spline, so it cancels when we subtract the best spline's prediction risk from the fitted spline's prediction risk. Thus the preceding bound gives
\[
\E_{\widehat P_n}[(V-\widehat\E(V\mid Z))^2]
-
\inf_{s\in\mathcal S_{\alpha,K_{n,m}}}
\E_{\widehat P_n}[(V-s(Z))^2]
=
O_p\!\left(\frac{K_{n,m}^{d_Z}}{m}\right).
\]
This proves \Cref{ass:A12} with $e_{n,m}=K_{n,m}^{d_Z}/m$.

We have thus shown that the constrained spline class and its least-squares fit satisfy \Crefrange{ass:A10}{ass:A12} with
\[
\Lambda_{n,m}=CL K_{n,m}^{\max\{1-\alpha,0\}},
\qquad
a_{n,m}=CL K_{n,m}^{-\alpha},
\qquad
e_{n,m}=\frac{K_{n,m}^{d_Z}}{m}.
\]
If we choose
\[
K_{n,m}
=
\begin{cases}
\left\lceil
\min\left\{r_n^{-1/(1+\alpha)},\,m^{1/(2\alpha+d_Z)}\right\}
\right\rceil,
&0<\alpha<1,\\[6pt]
\left\lceil m^{1/(2\alpha+d_Z)}\right\rceil,
&\alpha\geq1,
\end{cases}
\]
we get
\[
\widetilde\beta^{\rm reg}_{n,m}-\beta_0
=
\begin{cases}
O_p\!\left[
r_n^{2\alpha/(1+\alpha)}
+
m^{-2\alpha/(2\alpha+d_Z)}
+
m^{-1/2}
\right],
&0<\alpha\leq1,\\[4pt]
O_p\!\left[
r_n
+
m^{-2\alpha/(2\alpha+d_Z)}
+
m^{-1/2}
\right],
&\alpha>1.
\end{cases}
\]

\noindent \textbf{(ii) Constrained NN: Construction.} We now review the definition of a GroupSort NN as given in \citet{anil2019sorting}. For a vector $u$ of even length, the GroupSort activation function $\operatorname{GS}$ sorts each consecutive pair of entries in increasing order. For each pair of positions $2j-1,2j$, it sets
\[
[\operatorname{GS}(u)]_{2j-1}=\min\{u_{2j-1},u_{2j}\},
\qquad
[\operatorname{GS}(u)]_{2j}=\max\{u_{2j-1},u_{2j}\}.
\]
We define a GroupSort NN of depth $\ell$ with weight matrices $A=(A_1,\ldots,A_\ell)$ and bias vectors $b=(b_1,\ldots,b_\ell)$ to be the function
\[
N_{A,b}(z)
=
A_\ell\operatorname{GS}\!\left(
A_{\ell-1}\cdots\operatorname{GS}\!\left(A_2\operatorname{GS}(A_1z+b_1)+b_2\right)\cdots+b_{\ell-1}
\right)+b_\ell.
\]
We then define the GroupSort NN class with width $w$, depth $\ell$, and bias bound $k$ to be
\[
\operatorname{NNclass}(\ell,w,k)=\left\{
\begin{aligned}
&N_{A,b}: A_1\in\mathbb R^{w\times d_Z},\ A_i\in\mathbb R^{w\times w}\ (2\leq i<\ell), A_\ell\in\mathbb R^{1\times w},\quad \max_{1\leq i\leq\ell}\|b_i\|_\infty\leq k,\\
&\max_j\|(A_1)_{j,\cdot}\|_2\leq 1,\quad \max_j\|(A_i)_{j,\cdot}\|_1\leq 1\ (2\leq i\leq\ell)
\end{aligned}
\right\}.
\]
As long as $\ell \geq 2$, $w\geq 2$, and $w$ is even, this is a valid GroupSort NN. Note that, as defined by \citet{anil2019sorting}, the GroupSort NN class is Lipschitz-$1$. We define our constrained NN class by rescaling the GroupSort NN class to be Lipschitz-$L$ and then clipping to $[-2B,2B]$:
\[
\mathcal F_{n,m}
=
\left\{
z\mapsto
\begin{cases}
2B, & LN(z)>2B,\\
LN(z), & -2B\leq LN(z)\leq 2B,\\
-2B, & LN(z)<-2B
\end{cases}
\;:\; N\in\operatorname{NNclass}(\ell,w,k)
\right\}.
\]
Finally, we define the estimator to be
\[
\widehat\E(V\mid Z)\in\operatorname*{arg\,min}_{f\in\mathcal F_{n,m}}
\frac{1}{m}\sum_{i=1}^m\left(\widetilde V_i-f(\widetilde Z_i)\right)^2,
\]
where $V\in\{X_{(1)},\ldots,X_{(d_X)},Y\}$ and the sum is over the $m$ observations in the synthetic training fold.

Like before, we now show that under \Crefrange{ass:A7}{ass:A8} and the additional Lipschitz condition in \Cref{cor:remedy3-implementations}\textup{(ii)}, the constrained NN satisfies \Crefrange{ass:A10}{ass:A11} and its least-squares fit satisfies \Cref{ass:A12}. We note that $\|f\|_\infty\leq 2B$ follows immediately from clipping to $[-2B,2B].$ Furthermore, \citet{anil2019sorting} show that any $N\in\operatorname{NNclass}(\ell,w,k)$ is Lipschitz-$1$, so rescaling by $L$ makes $f$ Lipschitz-$L$. Thus, \Cref{ass:A10} is satisfied immediately, and it remains only to show \Cref{ass:A11,ass:A12}.

\noindent\textbf{\Cref{ass:A11} check: Show that for each $V\in\{X_{(1)},\ldots,X_{(d_X)},Y\}$, $\inf_{f\in\mathcal F_{n,m}}\|f-\E_{P_0}[V\mid Z]\|_{L^2(P_{0,Z})}\leq a_{n,m}$, with $a_{n,m}\to0$ as the network classes grow.} We first recall Theorem 3 of \citet{anil2019sorting}:

\begin{lemma}[Theorem~3 of \citealp{anil2019sorting}]\label{lem:groupsortapproximation}
    Let $\mathcal{LN}_p$ denote the class of fully-connected networks whose first weight matrix satisfies $\|\mathbf{A}_1\|_{p,\infty}=1$, all other weight matrices satisfy $\|\mathbf{A}\|_\infty=1$, and GroupSort activations have a group size of 2. Let $X$ be a closed and bounded subset of $\mathbb{R}^n$ endowed with the $L_p$ metric. Then the closure of $\mathcal{LN}_p$ is dense in $C_L(X,\mathbb{R})$.
\end{lemma}

We first confirm that we meet the assumptions of this lemma. Because our constrained NN uses the same weight norms and pairwise GroupSort activation required by \citet{anil2019sorting} for their theorem, these conditions for $p=2$ are already built into our construction. The input set $X$ in the lemma is our covariate domain $[0,1]^{d_Z}$, which is closed and bounded. Using $L_2$, $C_L(X,\mathbb R)$ in the lemma is the set of real-valued $1$-Lipschitz functions on $[0,1]^{d_Z}$. For each $V\in\{X_{(1)},\ldots,X_{(d_X)},Y\}$, the function we take from this set is $z\mapsto\E_{P_0}[V\mid Z=z]/L$. It belongs to the set because dividing the conditional mean by $L$ gives a Lipschitz constant of at most one. Thus, we may apply the theorem to get: for all $a_{n,m}>0$, there exist $\ell_{n,m},w_{n,m},k_{n,m}$ such that
\[
\inf_{f\in\operatorname{NNclass}(\ell_{n,m},w_{n,m},k_{n,m})}
\left\|f-\frac{\E_{P_0}[V\mid Z=\cdot]}{L}\right\|_\infty
\leq a_{n,m}.
\]
Under the rescaling and clipping, this becomes
\[
\inf_{f\in\mathcal F_{n,m}}
\left\|f-\E_{P_0}[V\mid Z]\right\|_{L^2(P_{0,Z})}
\leq L a_{n,m}.
\]
Clipping cannot increase the error because $|\E_{P_0}[V\mid Z]|\leq B$ almost surely. Since the approximation tolerance was arbitrary, taking it to be $a_{n,m}/L$ in the preceding network approximation gives the desired bound $a_{n,m}$.

\noindent\textbf{\Cref{ass:A12} check: Show that for each $V\in\{X_{(1)},\ldots,X_{(d_X)},Y\}$, the least-squares fit on each synthetic training fold has excess prediction risk $O_p(e_{n,m})$ under $\widehat P_n$ relative to the best network in $\mathcal F_{n,m}$.} Explicitly, we want to show
\[
\E_{\widehat P_n}[(V-\widehat\E(V\mid Z))^2]
-
\inf_{f\in\mathcal F_{n,m}}
\E_{\widehat P_n}[(V-f(Z))^2]
=
O_p(e_{n,m}),
\]
for some $e_{n,m}\to0$.

In the calculations below, we write $m$ for the training-fold size because the two folds have comparable sizes and the rate is the same when expressed in the total synthetic sample size. We will use Theorem 2.1 of \citet{bartlett2021deep}, which provides a bound on excess risk using Rademacher complexity of the model class $R_m(\mathcal G)$. We state a cut down version of the theorem in their notation:

\begin{lemma}[Theorem~2.1 of \citealp{bartlett2021deep}]\label{lem:bartlettcomplexity}
Let $\mathcal G\subset[0,1]^{\mathcal Z}$, and let $\mathbb P$ be a probability distribution on $\mathcal Z$. Then
\[
\mathbb E\sup_{g\in\mathcal G}\left|\mathbb E g-\widehat{\mathbb E}g\right|
\leq
2R_m(\mathcal G),
\]
where $\widehat{\mathbb E}g=m^{-1}\sum_{i=1}^m g(\boldsymbol z_i)$ for independent draws $\boldsymbol z_1,\ldots,\boldsymbol z_m$ from $\mathbb P$.
\end{lemma}

We first confirm that we meet the assumptions of this lemma. Fix a response $V\in\{X_{(1)},\ldots,X_{(d_X)},Y\}$ and a synthetic training fold of size $m$. Conditional on the generator, the observations $\boldsymbol z_i=(\widetilde V_i,\widetilde Z_i)$ on this fold are independent draws from the $(V,Z)$ marginal of $\widehat P_n$. In \Cref{lem:bartlettcomplexity}, we may therefore take $\mathcal Z=[-B,B]\times[0,1]^{d_Z}$ and $\mathbb P$ to be this marginal.

To apply the lemma, we need to first know
\[
R_m\left(\operatorname{NNclass}(\ell,w,k)\right)
=
\E\left[
\sup_{N\in\operatorname{NNclass}(\ell,w,k)}
\left|\frac{1}{m}\sum_{i=1}^m\varepsilon_i N(\widetilde Z_i)\right|
\right],
\]
where, conditional on the generator, the expectation is over independent draws $\widetilde Z_1,\ldots,\widetilde Z_m$ from $\widehat P_{n,Z}$ and independent signs $\varepsilon_1,\ldots,\varepsilon_m$, each equally likely to be $-1$ or $1$ and independent of the draws.

We first bound $m^{-1}\sum_{i=1}^m\varepsilon_i N(0)$. At input zero, if we note that GroupSort does not change the maximum of its input, we may write
\[
\max_j\left|[\operatorname{GS}(A_1 0+b_1)]_j\right|
=\max_j\left|[\operatorname{GS}(b_1)]_j\right|
=\max_j|(b_1)_j|
=\|b_1\|_\infty
\leq k.
\]
Continuing this pattern, we get
\[
|N(0)|\leq\sum_{i=1}^{\ell}\|b_i\|_\infty\leq\ell k,
\]
since $\|A_i u+b_i\|_\infty\leq\|u\|_\infty+\|b_i\|_\infty$ for $i=2,\ldots,\ell$ by the row-sum bound on $A_i$. Consequently,
\[
\E_\varepsilon\left[\sup_{N\in\operatorname{NNclass}(\ell,w,k)}\left|\frac{1}{m}\sum_{i=1}^m\varepsilon_i N(0)\right|\right] \leq \frac{\ell k}{m}\E_\varepsilon\left|\sum_{i=1}^m\varepsilon_i\right| \leq \frac{\ell k}{m}\left(\E_\varepsilon\left[\left(\sum_{i=1}^m\varepsilon_i\right)^2\right]\right)^{1/2} = \frac{\ell k}{\sqrt m}.
\]
We next bound $m^{-1}\sum_{i=1}^m\varepsilon_i (N(\widetilde Z_i)-N(0))$. Divide $[0,1]^{d_Z}$ into $q^{d_Z}$ equal cubes, indexed by $j=1,\ldots,q^{d_Z}$. Let $c_j$ be the center of cube $j$ and let $I_j$ be the set of indices $i$ for which $\widetilde Z_i$ lies in that cube. 

For $i\in I_j$, write $r_i=N(\widetilde Z_i)-N(c_j)$ for the error from replacing $N(\widetilde Z_i)$ by $N(c_j)$. Then $N(\widetilde Z_i)-N(0)=r_i+N(c_j)-N(0)$. Substituting this gives
\[
\begin{aligned}
\frac{1}{m}\sum_{i=1}^m\varepsilon_i\left(N(\widetilde Z_i)-N(0)\right)
&=\frac{1}{m}\sum_{i=1}^m\varepsilon_i r_i+\frac{1}{m}\sum_{j=1}^{q^{d_Z}}\sum_{i\in I_j}\varepsilon_i\left(N(c_j)-N(0)\right)\\
&=\frac{1}{m}\sum_{i=1}^m\varepsilon_i r_i+\frac{1}{m}\sum_{j=1}^{q^{d_Z}}\left(N(c_j)-N(0)\right)\sum_{i\in I_j}\varepsilon_i,
\end{aligned}
\]
where the second equality holds because $N(c_j)-N(0)$ is the same for every $i\in I_j$.
For the first sum on the right hand side, $|\varepsilon_i|=1$ and, since $N$ is $1$-Lipschitz, $|r_i|\leq\|\widetilde Z_i-c_j\|_2\leq\sqrt{d_Z}/q$, so
\[
\left|\frac{1}{m}\sum_{i=1}^m\varepsilon_i r_i\right|
\leq\frac{1}{m}\sum_{i=1}^m|r_i|
\leq\frac{1}{m}\sum_{i=1}^m\frac{\sqrt{d_Z}}{q}
=\frac{\sqrt{d_Z}}{q}.
\]
For the second sum, since $N$ is $1$-Lipschitz and $c_j\in[0,1]^{d_Z}$, we have $|N(c_j)-N(0)|\leq\|c_j\|_2\leq\sqrt{d_Z}$. Thus,
\[
\begin{aligned}
\left|\frac{1}{m}\sum_{j=1}^{q^{d_Z}}\left(N(c_j)-N(0)\right)\sum_{i\in I_j}\varepsilon_i\right|
&\leq \frac{1}{m}\sum_{j=1}^{q^{d_Z}}\left|\left(N(c_j)-N(0)\right)\sum_{i\in I_j}\varepsilon_i\right|\\
&=\frac{1}{m}\sum_{j=1}^{q^{d_Z}}|N(c_j)-N(0)|\left|\sum_{i\in I_j}\varepsilon_i\right|\\
&\leq\frac{\sqrt{d_Z}}{m}\sum_{j=1}^{q^{d_Z}}\left|\sum_{i\in I_j}\varepsilon_i\right|,
\end{aligned}
\]
and
\[
\begin{aligned}
\left|\frac{1}{m}\sum_{i=1}^m\varepsilon_i\left(N(\widetilde Z_i)-N(0)\right)\right|
\mathclose{\kern-\nulldelimiterspace\hphantom{\left.\vphantom{\left|\sum_{i=1}^m\right|}\right]}}
&\leq\frac{\sqrt{d_Z}}{q}+\frac{\sqrt{d_Z}}{m}\sum_{j=1}^{q^{d_Z}}\left|\sum_{i\in I_j}\varepsilon_i\right|,\\
\E_\varepsilon\left[\sup_{N\in\operatorname{NNclass}(\ell,w,k)}
\left|\frac{1}{m}\sum_{i=1}^m\varepsilon_i\left(N(\widetilde Z_i)-N(0)\right)\right|\right]
&\leq\frac{\sqrt{d_Z}}{q}+\frac{\sqrt{d_Z}}{m}\sum_{j=1}^{q^{d_Z}}\E_\varepsilon\left|\sum_{i\in I_j}\varepsilon_i\right|.
\end{aligned}
\]
Since $\E_\varepsilon[\varepsilon_i\varepsilon_{i'}]=0$ for $i\neq i'$ and $\varepsilon_i^2=1$, we have
\[
\begin{aligned}
\sum_{j=1}^{q^{d_Z}}\E_\varepsilon\left|\sum_{i\in I_j}\varepsilon_i\right|
&\leq\sum_{j=1}^{q^{d_Z}}\left(\E_\varepsilon\left[\left(\sum_{i\in I_j}\varepsilon_i\right)^2\right]\right)^{1/2}
=\sum_{j=1}^{q^{d_Z}}\left(\sum_{i,i'\in I_j}\E_\varepsilon[\varepsilon_i\varepsilon_{i'}]\right)^{1/2}\\
&=\sum_{j=1}^{q^{d_Z}}\sqrt{|I_j|}
\leq\left(\sum_{j=1}^{q^{d_Z}}1\right)^{1/2}\left(\sum_{j=1}^{q^{d_Z}}|I_j|\right)^{1/2}
=\sqrt{q^{d_Z}m}.
\end{aligned}
\]
Averaging over the input points and adding the earlier bound $\ell k/\sqrt m$ gives
\[
R_m\left(\operatorname{NNclass}(\ell,w,k)\right)
\leq\frac{\ell k}{\sqrt m}+\frac{\sqrt{d_Z}}{q}+\frac{\sqrt{d_Z}}{m}\sqrt{q^{d_Z}m}
=\frac{\ell k}{\sqrt m}+\frac{\sqrt{d_Z}}{q}+\sqrt{\frac{d_Zq^{d_Z}}{m}}.
\]
Taking $q=\lceil m^{1/(d_Z+2)}\rceil$ makes the last two terms both of order $m^{-1/(d_Z+2)}$, so
\[
R_m\left(\operatorname{NNclass}(\ell,w,k)\right)
\leq\frac{\ell k}{\sqrt m}+C_{d_Z}m^{-1/(d_Z+2)},
\]
where $C_{d_Z}$ depends only on $d_Z$. To translate this result from $R_m\left(\operatorname{NNclass}(\ell,w,k)\right)$ to $R_m\left(\mathcal F_{n,m}\right),$ we need only know what constants changed in each step. For $f\in\mathcal F_{n,m}$, clipping gives $|f(0)|\leq 2B$, so the bound for the signed average at zero is $2B/\sqrt m$. In the cube calculation, we have $|f(\widetilde Z_i)-f(c_j)|\leq L\sqrt{d_Z}/q$ for $i\in I_j$ and $|f(c_j)-f(0)|\leq L\sqrt{d_Z}$. Using these bounds in the preceding calculation gives
\[
R_m(\mathcal F_{n,m})
\leq \frac{2B}{\sqrt m}+\frac{L\sqrt{d_Z}}{q}+L\sqrt{\frac{d_Zq^{d_Z}}{m}}
\leq \frac{2B}{\sqrt m}+LC_{d_Z}m^{-1/(d_Z+2)},
\]
where the last inequality uses the same choice $q=\lceil m^{1/(d_Z+2)}\rceil$. Thus, applying \Cref{lem:bartlettcomplexity} with $\mathcal G=\{(v,z)\mapsto (v-f(z))^2/(16B^2):f\in\mathcal F_{n,m}\}$ and multiplying by $16B^2$ gives us
\[
\E_{(\widetilde V_i,\widetilde Z_i)\overset{\mathrm{iid}}{\sim}\widehat P_{n,(V,Z)}}
\left[
\sup_{f\in\mathcal F_{n,m}}
\left|
\E_{(V,Z)\sim\widehat P_{n,(V,Z)}}[(V-f(Z))^2]
-\frac{1}{m}\sum_{i=1}^m(\widetilde V_i-f(\widetilde Z_i))^2
\right|
\right]
\leq 32B^2 R_m(\mathcal G).
\]
Meanwhile,
\[
R_m(\mathcal G)
=
\E\left[\sup_{f\in\mathcal F_{n,m}}\left|\frac1m\sum_{i=1}^m\varepsilon_i\frac{\left(\widetilde V_i-f(\widetilde Z_i)\right)^2}{16B^2}\right|\right]
\]
and, by adding and subtracting $\widetilde V_i^2$ and applying the triangle inequality,
\[
R_m(\mathcal G)
\leq
\E\left|\frac1m\sum_{i=1}^m\varepsilon_i\frac{\widetilde V_i^2}{16B^2}\right|
+
\E\left[\sup_{f\in\mathcal F_{n,m}}\left|\frac1m\sum_{i=1}^m\varepsilon_i\frac{\left(\widetilde V_i-f(\widetilde Z_i)\right)^2-\widetilde V_i^2}{16B^2}\right|\right].
\]
For the first term, since $|\widetilde V_i|\leq B$,
\[
\E\left|\frac1m\sum_{i=1}^m\varepsilon_i\frac{\widetilde V_i^2}{16B^2}\right|
\leq
\frac{1}{16B^2m}\E\left[\left(\sum_{i=1}^m\widetilde V_i^4\right)^{1/2}\right]
\leq
\frac{1}{16\sqrt m}.
\]
For the second term, conditional on the sample, the map
\[
t\mapsto\frac{\left(\widetilde V_i-t\right)^2-\widetilde V_i^2}{16B^2}
\]
vanishes at zero and is Lipschitz-$3/(8B)$ on $[-2B,2B]$. Therefore, the Rademacher contraction inequality \citep{ledoux1991probability} gives
\[
\E\left[\sup_{f\in\mathcal F_{n,m}}\left|\frac1m\sum_{i=1}^m\varepsilon_i\frac{\left(\widetilde V_i-f(\widetilde Z_i)\right)^2-\widetilde V_i^2}{16B^2}\right|\right]
\leq
\frac{3}{4B}R_m(\mathcal F_{n,m}).
\]
Combining these bounds,
\[
R_m(\mathcal G)
\leq
\frac{1}{16\sqrt m}
+
\frac{3}{4B}R_m(\mathcal F_{n,m})
=
O\!\left(m^{-1/(d_Z+2)}\right).
\]
Recall that our goal is to prove
\[
\E_{\widehat P_n}[(V-\widehat\E(V\mid Z))^2]
-\inf_{f\in\mathcal F_{n,m}}\E_{\widehat P_n}[(V-f(Z))^2]
=O_p(e_{n,m}),
\]
for some $e_{n,m}\to0$. Write $R(f)=\E_{\widehat P_n}[(V-f(Z))^2]$ for the prediction risk and $\widehat R(f)=m^{-1}\sum_{i=1}^m(\widetilde V_i-f(\widetilde Z_i))^2$ for the training risk. Let $\widehat f=\widehat\E(V\mid Z)$. Since $\widehat f$ minimizes the training risk, for every $f\in\mathcal F_{n,m}$ we have
\[
\begin{aligned}
R(\widehat f)-R(f)
&=\left[R(\widehat f)-\widehat R(\widehat f)\right]
+\underbrace{\left[\widehat R(\widehat f)-\widehat R(f)\right]}_{\leq 0}
+\left[\widehat R(f)-R(f)\right]\\
&\leq 2\sup_{g\in\mathcal F_{n,m}}|\widehat R(g)-R(g)|.
\end{aligned}
\]
Taking the supremum over $f$ on the left gives
\[
R(\widehat f)-\inf_{f\in\mathcal F_{n,m}}R(f)
\leq 2\sup_{g\in\mathcal F_{n,m}}|\widehat R(g)-R(g)|.
\]
Taking $e_{n,m}=m^{-1/(d_Z+2)}$, the preceding application of \Cref{lem:bartlettcomplexity} and Markov's inequality gives
\[
\E_{\widehat P_n}[(V-\widehat\E(V\mid Z))^2]
-\inf_{f\in\mathcal F_{n,m}}\E_{\widehat P_n}[(V-f(Z))^2]
=O_p(e_{n,m}).
\]
Thus, \Cref{ass:A12} is satisfied. It remains only to choose sequences that satisfy all three assumptions simultaneously. Take
\[
k_{n,m}=\lceil\log(m+1)\rceil,\qquad
\ell_{n,m}=k_{n,m}+1,\qquad
w_{n,m}=2k_{n,m}.
\]
\Cref{ass:A10} holds with $\Lambda_{n,m}=L$ for every network size. For \Cref{ass:A11}, the depth, width, and bias bound all tend to infinity, so the approximation result above gives $a_{n,m}\to0$. For \Cref{ass:A12}, the bound for the squared losses holds uniformly over these network sizes, so the same choice gives $e_{n,m}\to0$, which completes the proof.

\end{proof}

\section{Additional simulation details}\label{app:experiments}

This section gives the implementation details of the five simulations in \Cref{sec:simulations}. \Cref{app:exp-common} describes the components shared by all simulations, and Sections~\ref{app:exp-sim1}--\ref{app:sim5-support} give additional details of each simulation.

\subsection{Common implementation details}\label{app:exp-common}

This section provides implementation details shared across the simulations. We first describe how the population quantities, conditional Wasserstein distances, and Gaussian-kernel MMDs are computed. We then describe the common two-fold cross-fitted estimators, including the spline basis, tuning of the unconstrained regressions, and the constrained regressions used for Remedy~3.

For Simulations~1--4, we calculate the population quantities numerically as follows. For a law $R$ on $\{-1,1\}^2\times[0,1]$, we store the four densities $R(X=x,Y=y,Z\in dz)/dz$ at the $2^{18}$ midpoints of a uniform grid of $[0,1]$. Summation over this grid gives the $Z$ marginal, the conditional means $\E_R[X\mid Z]$, $\E_R[Y\mid Z]$ and $\E_R[Y\mid X,Z]$, the conditional covariance of $(X,Y)$ given $Z$, the residual predictor variance $\E_R[(X-\E_R[X\mid Z])^2]$, and $\beta(R)$. Total variation is half the integrated sum of absolute density differences.

When computing conditional Wasserstein distances, we use the following procedure. The distance in~\Cref{eq:conditional-distance} is computed pointwise on the four-point space of $(X,Y)$. With ground cost $|x-x'|+|y-y'|$, the points $(1,1),(1,-1),(-1,-1),(-1,1)$ form a cycle with edges of length two. If $S_1,\ldots,S_4$ are the cumulative signed mass differences around this cycle, the optimal transport cost is $2\min_c\sum_{i=1}^4|S_i-c|$, attained at a median of the $S_i$.

We calculate MMDs as follows. With $k(u,v)=\exp(-\|u-v\|^2/2)$ on the raw coordinates $(x,y,z)$, the squared MMD is a sum over the sixteen pairs of $(X,Y)$ values. Each term is a double integral of the density differences against the Gaussian kernel in $z$; we evaluate it exactly on the grid by fast Fourier transform convolution.

For laws $P$ and $Q$ on $\{-1,1\}^2\times[0,1]$, we compute total variation as
\[
\TV(P,Q)
=
\frac12
\sum_{x,y\in\{-1,1\}}
\int_0^1
|p(x,y,z)-q(x,y,z)|\,dz,
\]
where $p$ and $q$ are the corresponding joint densities with respect to counting measure on $(X,Y)$ and Lebesgue measure on $Z$. We evaluate the integral on the same uniform grid of $2^{18}$ points used for the other population calculations.


All simulation estimators use two-fold cross-fitting as in~\Cref{eq:beta-synthetic}, pooling the residual products across the two folds. Except for the 5-NN estimator in Simulation~5, the conditional-mean regressions use continuous piecewise-linear splines in the hat basis on $K$ equal intervals of $[0,1]$, as defined in \Cref{app:nn-construction}. Unconstrained fits use least squares with a relative ridge of $10^{-10}$. For the unconstrained analysis, $K$ is chosen separately for each regression by squared prediction error on a random $20\%$ hold-out from the training fold, over $K\in\{1,2,4,\ldots,1024\}$ subject to $K$ being at most one fifth of the remaining fitting-sample size. The selected regression is then refitted on the full training fold.

For the constrained regression in Simulation~5, adjacent knot values are restricted to differ by at most $2LK^{-\min(\alpha,1)}$. The constrained regressions additionally impose the bound $\|f\|_\infty\leq2B$ used in \Cref{ass:A10}, with $B=3$, and are fitted as described in \Cref{app:sim5-support}. The number of spline intervals $K$ is chosen following~\Cref{eq:Kchoice} with unit constants, rounded up and constrained to be at least $2$.

\begin{equation}\label{eq:Kchoice}
K_{n,m}\asymp
\begin{cases}
\min\!\left\{r_n^{-1/(1+\alpha)},(m/\log m)^{1/(2\alpha+d_Z)}\right\},&0<\alpha<1,\\[4pt]
(m/\log m)^{1/(2\alpha+d_Z)},&\alpha\geq1.
\end{cases}
\end{equation}

\subsection{Simulation 1}\label{app:exp-sim1}

For $n\in\{2^6,\ldots,2^{16}\}$, the numerically selected frequencies can equivalently be specified by
\[
k_n=\left\lceil0.285112\sqrt n\right\rceil.
\]
To verify the bound for every phase $\phi_n$, write $s_n(t)=\sin(2\pi k_n t+\phi_n)$. For $x,y\in\{-1,1\}$, the conditional distribution function of $Z$ under $\widehat P_n$ is
\[
\widehat P_n(Z\leq z\mid X=x,Y=y)
=\frac{\int_0^z \left(1+x s_n(t)/2\right)\left(1+y s_n(t)/2\right)\,dt}{1+xy/8}.
\]
The conditional quantile construction keeps $(X,Y)$ unchanged. Maximizing the displacement of $Z$ over the four values of $(X,Y)$ and all phases gives
\[
W_\infty(P_0,\widehat P_n)
\leq
\frac{\displaystyle\max_{\theta\in[0,2\pi]}
|16\cos\theta+\sin(2\theta)|}{18\pi k_n}
<
\frac{0.285112}{k_n}
\leq n^{-1/2}.
\]
The frequencies range from $k_n=3$ at $n=64$ to $k_n=73$ at $n=65{,}536$. 

For each $n\in\{2^6,\ldots,2^{16}\}$ we use $30$ replications with $m=10n$, and $30$ further replications with $m=100n$ for $n\leq2^{14}$. Each replication draws a new real sample of size $n$ for the real-data benchmark and a new synthetic sample.

\subsection{Simulation 2}\label{app:exp-sim2}

We now give the additional details for Simulation~2 that were deferred from the main text. We first specify the real population used for the different smoothness levels. We then define the corresponding distributions $\widehat P_n$ and explain how their parameters are chosen so that their Wasserstein distance from $P_0$ is at most $r_n=n^{-1/2}$. Finally, we give the values of $n$ and $\alpha$ used to fit the population convergence rates.

\subsubsection{$P_0$ for each $\alpha\in\{1/4,1/2,1,2\}$}
For $\alpha\in\{1/4,1/2,1,2\}$, we use the baseline real population $P_0$ in~\Cref{eq:sim-binary-law}. Under this population,
\[
\E_{P_0}[X\mid Z=z]
=
\tfrac12\sin(2\pi z),
\qquad
\E_{P_0}[Y\mid Z=z]
=
\tfrac18\sin(2\pi z)+0.4\cos(2\pi z).
\]
These two conditional means have Lipschitz constants $\pi$ and $2\pi\{0.125^2+0.4^2\}^{1/2}=2.63$, respectively. Their second derivatives are bounded by $0.5(2\pi)^2$ and $0.42(2\pi)^2$, so they satisfy the required smoothness for the $\alpha=1$ and $\alpha=2$ cases.


\subsubsection{$\widehat P_n$ for each $\alpha\in\{1/4,1/2,1,2\}$}

For $\alpha\in\{1,2\}$, we define
\[
\widehat P_n=(1-\delta_n)P_0+\delta_n R,
\]
where $R$ draws $Z\sim\operatorname{Unif}[0,1]$, draws $s\in\{-1,1\}$ with probability $1/2$ each independently of $Z$, and sets $X=Y=s$. For the population in~\Cref{eq:sim-binary-law}, define
\[
C_{\rm fix}
=
\int_0^1 W_1\{P_{0,XY\mid Z=z},R_{XY\mid Z=z}\}\,dz
\simeq0.7643923.
\]
We therefore set
\[
\delta_n=\frac{r_n}{C_{\rm fix}},
\]
which gives $W_1(P_0,\widehat P_n)\leq r_n$. The unrestricted joint distance used in \Cref{fig:sim2-main} is $W_1(P_0,R)\simeq0.7505164$, so
\[
W_1(P_0,\widehat P_n)=\delta_n W_1(P_0,R).
\]


For $\alpha\in\{1/4,1/2\}$, we define $\widehat P_n$ to be a perturbation of $P_0$ that changes only the $Z$ coordinate. The perturbation has frequency $k_n$ and amplitude $0.7k_n^{-\alpha}$, where $k_n$ is chosen so that
\[
W_\infty(P_0,\widehat P_n)\leq r_n=n^{-1/2}.
\]
This choice makes the perturbation increasingly oscillatory as $n$ grows while keeping the conditional means uniformly $C^\alpha$.

Concretely, $\widehat P_n$ is the distribution of $(X,Y,Z')$, where $(X,Y,Z)\sim P_0$ and, writing
\[
Z=\frac{j+u}{k_n},
\qquad
j\in\{0,\ldots,k_n-1\},
\qquad
u\in[0,1),
\]
we set
\[
Z'=\frac{j+F_{X,Y,k_n}^{-1}(u)}{k_n},
\]
with
\[
F_{x,y,k}(u)
=
u+
\frac{0.7k^{-\alpha}(x+y)\int_0^u\sin(2\pi t)\,dt
+0.49k^{-2\alpha}xy\int_0^u\{\sin^2(2\pi t)-\tfrac12\}\,dt}
{1+0.245k^{-2\alpha}xy}.
\]
We choose $k_n$ to be the smallest integer for which
\[
\frac{\max_{x,y}\sup_{u\in[0,1]}|F_{x,y,k_n}(u)-u|}{k_n}
\leq r_n.
\]
We find $k_n$ by bisection over $1\leq k\leq2^{14}$ and evaluate $F_{x,y,k_n}^{-1}$ by linear interpolation on a grid of $4001$ points. For each $\alpha\in\{1/4,1/2,1,2\}$, we regress $\log|\beta(\widehat P_n)-\beta_0|$ on $\log W_1(\widehat P_n,P_0)$ using all $19$ points plotted in \Cref{fig:sim2-main}, with $n=2^j$ for $j=6,\ldots,24$. The least-squares slopes are $0.390714$, $0.658425$, $0.995053$, and $0.995053$, respectively.

\subsection{Simulation 3}\label{app:exp-sim3}

In \Cref{sec:sim3}, we constructed three generated laws $\widehat P_n^{(1)}$, $\widehat P_n^{(2)}$, and $\widehat P_n^{(3)}$. We now make these constructions explicit and verify the properties stated there. Recall from~\Cref{eq:sim-binary-law} that
\[
m_0(z)=\tfrac12\sin(2\pi z),
\qquad
g_0(z)=0.4\cos(2\pi z),
\]
and define
\[
p_0(z)=\frac{1+m_0(z)}{2},
\qquad
\mu_0(x,z)=\tfrac14x+g_0(z),
\qquad
\ell_0(z)=\tfrac14m_0(z)+g_0(z).
\]
Thus
\[
p_0(z)=P_0(X=1\mid Z=z),
\qquad
\mu_0(x,z)=\E_{P_0}[Y\mid X=x,Z=z],
\qquad
\ell_0(z)=\E_{P_0}[Y\mid Z=z].
\]
Let
\[
r_n=n^{-1/2},
\qquad
k_n=\lceil\sqrt n\rceil,
\qquad
e_n(z)=r_n\{1+\sin(2\pi k_n z)\}.
\]
All three laws keep $Z\sim\operatorname{Unif}[0,1]$.

\noindent\textbf{Construction of $\widehat P_n^{(1)}$.}
Keep the conditional distribution of $X$ unchanged and set
\[
\widehat P_n^{(1)}(X=1\mid Z=z)=p_0(z),
\qquad
\E_{\widehat P_n^{(1)}}[Y\mid X=x,Z=z]
=
\mu_0(x,z)+xe_n(z).
\]
The outcome mean lies in $[-0.9,0.9]$ for $n\geq64$. Recall that we claimed
\[
\int_0^1
W_1\!\left(
P_{0,(X,Y)\mid Z=z},
\widehat P_{n,(X,Y)\mid Z=z}^{(1)}
\right)\,dz
=
O(n^{-1/2}).
\]
The conditional distribution of $X$ is unchanged. Given $X=x$ and $Z=z$, the probability that $Y=1$ changes by $xe_n(z)/2$. Coupling $X$ identically and changing only $Y$ therefore gives
\[
W_1\!\left(
P_{0,(X,Y)\mid Z=z},
\widehat P_{n,(X,Y)\mid Z=z}^{(1)}
\right)
\leq e_n(z).
\]
Hence
\[
\int_0^1
W_1\!\left(
P_{0,(X,Y)\mid Z=z},
\widehat P_{n,(X,Y)\mid Z=z}^{(1)}
\right)\,dz
\leq
\int_0^1 e_n(z)\,dz
=
r_n
=
n^{-1/2}.
\]
Thus $\widehat P_n^{(1)}$ satisfies the conditional-pair condition in \Cref{thm:conditional} at the claimed rate.

\noindent\textbf{Construction of $\widehat P_n^{(2)}$.}
Set
\[
\widehat P_n^{(2)}(X=1\mid Z=z)
=
\operatorname{clip}_{[0.02,0.98]}
\left\{
p_0(z)+0.3\sin(2\pi k_n z)
\right\},
\]
and
\[
\E_{\widehat P_n^{(2)}}[Y\mid X=x,Z=z]
=
\mu_0(x,z)+xe_n(z).
\]
Again, the outcome mean lies in $[-0.9,0.9]$ for $n\geq64$. Recall that we claimed
\[
\left\|
\E_{\widehat P_n^{(2)}}[Y\mid X,Z]
-
\E_{P_0}[Y\mid X,Z]
\right\|_{L^2(\widehat P_{n,XZ}^{(2)})}
=
O(n^{-1/2}),
\]
while the conditional-pair discrepancy does not tend to zero. For the first claim,
\[
\E_{\widehat P_n^{(2)}}[Y\mid X,Z]
-
\E_{P_0}[Y\mid X,Z]
=
Xe_n(Z),
\]
so
\[
\left\|
\E_{\widehat P_n^{(2)}}[Y\mid X,Z]
-
\E_{P_0}[Y\mid X,Z]
\right\|_{L^2(\widehat P_{n,XZ}^{(2)})}
=
\left\{\int_0^1 e_n(z)^2\,dz\right\}^{1/2}
=
\sqrt{\frac32}\,r_n.
\]

For the second claim, write
\[
q_n(z)=\widehat P_n^{(2)}(X=1\mid Z=z).
\]
The joint conditional Wasserstein distance is at least the Wasserstein distance between the corresponding $X$ marginals. Since $X\in\{-1,1\}$,
\[
W_1\!\left(
P_{0,(X,Y)\mid Z=z},
\widehat P_{n,(X,Y)\mid Z=z}^{(2)}
\right)
\geq
2|q_n(z)-p_0(z)|.
\]
Because $p_0(z)\in[0.25,0.75]$, whenever
\[
|\sin(2\pi k_n z)|\geq\frac12,
\]
we have
\[
|q_n(z)-p_0(z)|\geq0.15.
\]
This set has Lebesgue measure $2/3$. Therefore
\[
\int_0^1
W_1\!\left(
P_{0,(X,Y)\mid Z=z},
\widehat P_{n,(X,Y)\mid Z=z}^{(2)}
\right)\,dz
\geq
2(0.15)\frac23
=
0.2.
\]
Thus $\widehat P_n^{(2)}$ satisfies the conditional-mean condition at rate $n^{-1/2}$, while its conditional-pair discrepancy remains bounded away from zero.

\noindent\textbf{Construction of $\widehat P_n^{(3)}$.}
Draw $X$ and $Y$ independently conditional on $Z$, with
\[
\E_{\widehat P_n^{(3)}}[X\mid Z]
=
m_0(Z),
\qquad
\E_{\widehat P_n^{(3)}}[Y\mid Z]
=
\ell_0(Z).
\]

Recall that we claimed that $\widehat P_n^{(3)}$ reproduces $X\mid Z$ and $Y\mid Z$ exactly but has coefficient zero. Since $X,Y\in\{-1,1\}$, their conditional means determine their conditional distributions. Hence
\[
\widehat P_{n,X\mid Z}^{(3)}
=
P_{0,X\mid Z},
\qquad
\widehat P_{n,Y\mid Z}^{(3)}
=
P_{0,Y\mid Z}.
\]
However, $X$ and $Y$ are independent conditional on $Z$, so
\[
\E_{\widehat P_n^{(3)}}\!\left[
\{X-\E_{\widehat P_n^{(3)}}[X\mid Z]\}
\{Y-\E_{\widehat P_n^{(3)}}[Y\mid Z]\}
\right]
=
0.
\]
Therefore
\[
\beta(\widehat P_n^{(3)})=0,
\qquad
|\beta(\widehat P_n^{(3)})-\beta_0|
=
\frac14.
\]
Thus exact preservation of $X\mid Z$ and $Y\mid Z$ separately does not preserve the coefficient.

For \Cref{fig:sim3-main}, population coefficient errors are computed for $n=2^6,\ldots,2^{20}$. The reported slopes are obtained by regressing
\[
\log|\beta(\widehat P_n^{(i)})-\beta_0|
\]
on $\log n$. The slopes are $-0.500$, $-0.500$, and $0.000$ for $\widehat P_n^{(1)}$, $\widehat P_n^{(2)}$, and $\widehat P_n^{(3)}$, respectively. 

\subsection{Simulation 4}\label{app:exp-sim4}

We now give the implementation details for \Cref{sec:sim4}. Population quantities are evaluated on the common grid of $2^{18}$ midpoints described in \Cref{app:exp-common}, and all coefficient estimates use the two-fold cross-fitted residual-regression analysis described there.

The real-data estimate, pilot estimate, and analysis of the calibrated synthetic sample all use the cross-fitted residual-regression analysis. In~\Cref{eq:calibration-map}, $b$ is estimated from the pilot sample by a prediction-tuned spline regression for $\E_{\widehat P}[X\mid Z]$, with $K\in\{1,2,4,8,16,32\}$. Each replication draws new real, pilot, and final synthetic samples.

As described in \Cref{sec:sim4}, each sweep varies one of $n$, $m_{\rm cal}$, and $m$ over $\{2^8,2^{10},\ldots,2^{20}\}$ while fixing the other two at $2^{20}$. The reported slopes are least-squares slopes over $\{2^8,2^{10},\ldots,2^{18}\}$.


\subsection{Simulation 5}\label{app:sim5-support}

We now provide the details for Simulation~5. We first define real populations with specified conditional-mean smoothness, then construct synthetic distributions with rapidly oscillating conditional means. We give a coupling that bounds their distance from the real populations and describe how the two regression procedures are fitted.

\subsubsection{Defining $P_0$ for each $\alpha\in\{1/4,1/2,1,2\}$.}
For $\alpha\in\{1/4,1/2,1,2\}$, define
\[
h_\alpha(z)=
\begin{cases}
|2z-1|^\alpha,&\alpha\in\{1/4,1/2,1\},\\
(2z-1)|2z-1|,&\alpha=2.
\end{cases}
\]
Draw $Z\sim\operatorname{Unif}[0,1]$. Independently of $Z$, draw $(U_X,U_Y)$ equal to $(1,-1)$ or $(-1,1)$ with equal probability, and define a base observation by
\[
X=h_\alpha(Z)+U_X,\qquad
Y=h_\alpha(Z)+U_Y.
\]
Independently of the base observation, draw $(T_X,T_Y)$ equal to $(1,1)$ or $(-1,-1)$ with equal probability. The real population $P_0^{(\alpha)}$ is the distribution of
\[
(X+T_X,\;Y+T_Y,\;Z).
\]
Its conditional means are both $h_\alpha(Z)$. The base residual covariance is $-1$, and the shared perturbation adds covariance $1$, giving $\beta(P_0^{(\alpha)})=0$. In fact, the conditional mean of the real outcome given the real predictor and $Z$ is $h_\alpha(Z)$, so the partially linear model holds with $\beta_0=0$.

For $\alpha<1$, $h_\alpha$ is $\alpha$-Hölder and belongs to no higher Hölder class. For $\alpha=1$, it is Lipschitz but not differentiable at $1/2$. For $\alpha=2$, it has a Lipschitz first derivative but is not twice differentiable at $1/2$; this uses the manuscript's convention $C^2=C^{1,1}$. Both real conditional means have $C^\alpha$ norms bounded by the common constant $L=13$. For $\alpha\leq1$, their norms are at most $1+2^\alpha$. For $\alpha=2$, their norms are at most $1+4+8=13$.

\subsubsection{Defining $P_k^{(\alpha)}$ for each $\alpha\in\{1/4,1/2,1,2\}$.}

For an integer frequency $k$, define
\[
d_k(z)=\operatorname{sign}\{\sin(2\pi kz)\}.
\]
The values at the finitely many zeros of the sine can be assigned arbitrarily. The synthetic population $P_k^{(\alpha)}$ is the distribution of
\[
(X+d_k(Z),\;Y+d_k(Z),\;Z),
\]
using a fresh base observation. Its conditional means are both
\[
h_\alpha(Z)+d_k(Z).
\]
Subtracting these means leaves $U_X,U_Y$, whose covariance is $-1$ and whose variances are $1$. Hence $\beta(P_k^{(\alpha)})=-1$ for every $k$.

\subsubsection{Wasserstein coupling bounds in \Cref{fig:sim5-main}}

In \Cref{fig:sim5-main}, we reported upper bounds on
\[
W_1(P_k^{(\alpha)},P_0^{(\alpha)})
\]
for each value of $\alpha$ and $k$ used in Simulation~5. We now verify these bounds.

Choose a period index $J$ uniformly from $\{0,\ldots,k-1\}$, a variable $V\sim\operatorname{Unif}[0,1]$, and a uniform sign $S$, all independently. Define
\[
Z_0=\frac{J+V}{k},
\qquad
Z_k=
\begin{cases}
(J+V/2)/k,&S=1,\\
(J+(1+V)/2)/k,&S=-1.
\end{cases}
\]
Then $Z_0$ is uniform and independent of $S$, while $Z_k$ is uniform and satisfies $d_k(Z_k)=S$. Therefore, using the same $U_X,U_Y,S$ in the observations from $P_0^{(\alpha)}$ and $P_k^{(\alpha)}$, the only differences between the coupled observations are $Z_0$ versus $Z_k$ and $h_\alpha(Z_0)$ versus $h_\alpha(Z_k)$. Under the ground distance $|x-x'|+|y-y'|+|z-z'|$, this gives
\[
W_1(P_k^{(\alpha)},P_0^{(\alpha)})
\leq
\E|Z_k-Z_0|
+2\E|h_\alpha(Z_k)-h_\alpha(Z_0)|
=
\frac{1}{4k}
+2\E|h_\alpha(Z_k)-h_\alpha(Z_0)|.
\]
The $W_1$ bounds plotted in \Cref{fig:sim5-main} are obtained by evaluating this upper bound.

It remains to calculate
\[
\E|h_\alpha(Z_k)-h_\alpha(Z_0)|.
\]
For the even values $k\in\{8,64,512,4096\}$ used in \Cref{fig:sim5-main}, no period crosses $1/2$. Define
\[
H_\alpha(z)=
\begin{cases}
\dfrac{\operatorname{sign}(2z-1)|2z-1|^{\alpha+1}}{2(\alpha+1)},
&\alpha\leq1,\\[6pt]
\dfrac{|2z-1|^3}{6},&\alpha=2.
\end{cases}
\]
Since $H_\alpha'=h_\alpha$, for these values of $k$,
\[
\E|h_\alpha(Z_k)-h_\alpha(Z_0)|
=
\sum_{j=0}^{k-1}
\left|
H_\alpha\!\left(\frac{j+1}{k}\right)
-2H_\alpha\!\left(\frac{j+1/2}{k}\right)
+H_\alpha\!\left(\frac{j}{k}\right)
\right|.
\]
For the remaining value $k=1$, we evaluate
$\E|h_\alpha(Z_k)-h_\alpha(Z_0)|$
by one-dimensional quadrature. Substituting these values into the preceding bound gives the $W_1$ bounds reported in \Cref{fig:sim5-main}.

\begin{table}[!ht]
\centering\small
\begin{tabular}{@{}rrrrr@{}}
\toprule
& \multicolumn{4}{c}{$W_1$ coupling upper bound}\\
\cmidrule(lr){2-5}
Frequency $k$ & $\alpha=1/4$ & $\alpha=1/2$ & $\alpha=1$ & $\alpha=2$\\
\midrule
1    & 0.6342629 & 0.8135330 & 0.9166667 & 0.9166667\\
8    & 0.1125788 & 0.1423038 & 0.1562500 & 0.1562500\\
64   & 0.0162832 & 0.0189132 & 0.0195312 & 0.0195313\\
512  & 0.0022000 & 0.0024141 & 0.0024414 & 0.0024414\\
4096 & 0.0002872 & 0.0003040 & 0.0003052 & 0.0003052\\
\bottomrule
\end{tabular}
\caption{Costs of the explicit coupling between each synthetic population and its real-population limit.}
\label{tab:sim5-coupling}
\end{table}

\subsubsection{Constrained regression in Simulation~5}

The constrained regression follows the common implementation in \Cref{app:exp-common}: we use continuous piecewise-linear splines on $K$ equal intervals and constrain adjacent knot values according to the smoothness level $\alpha$. The Simulation~5-specific choices are as follows. Since $d_Z=1$, we choose
\[
K=\max\left\{2,\left\lceil
\begin{cases}
\min\{r^{-1/(1+\alpha)},(m/\log m)^{1/(2\alpha+1)}\},&0<\alpha<1,\\
(m/\log m)^{1/(2\alpha+1)},&\alpha\geq1,
\end{cases}
\right\rceil\right\},
\]
where $r$ is the coupling upper bound for the corresponding frequency $k$ and smoothness level $\alpha$ reported in \Cref{fig:sim5-main}. We use $L=13$, so adjacent knot values differ by at most
\[
2L K^{-\min(\alpha,1)}.
\]
We also use $B=3$ and impose the output-range constraint $\|f\|_\infty\leq2B$.


The constrained regressions in Simulation~5 are first fitted by ordinary unpenalized least squares and, when that solution violates the constraints, by ADMM with tridiagonal linear solves and no ridge penalty. The primal tolerance is $10^{-8}$, the scaled stationarity tolerance is $10^{-9}$, and fits that do not converge within 20,000 iterations raise an error.

\section{Additional details for the California Housing experiments}\label{app:housing}
This section provides the implementation details for the California Housing experiment in \Cref{sec:housing}. We describe the sampling and preprocessing, the joint DDPM and conditional generator, the coefficient-estimation and calibration procedures, the constrained spline and constrained NN regressions used for Remedy~3, and the evaluation procedure.

\subsection{Data and sampling}\label{app:housing-data}


We use the scikit-learn California Housing dataset, with the variables and scaling given in \Cref{tab:housing-design-settings}. For each training size $n$ and replication, we draw a training sample of $n$ records and a disjoint evaluation sample of 5,000 real records for $W_1$. The evaluation sample also excludes the 10,000 records used to develop the Remedy~1 generator. A record used for evaluation in one replication can be used for training in another. We use the same 5,000 real records to evaluate both the joint DDPM and the Remedy~1 generator.

No remedy, Remedy 2, and Remedy 3 use the same joint-DDPM sample; Remedy 2 modifies the outcomes in that sample. Remedy 1 uses a separate conditional generator fitted to the same real training sample.

\begin{table}[!h]
\centering\small
\begin{tabular}{@{}ll@{}}
\toprule
Setting & Value\\
\midrule
Dataset size & 20,640\\
$X$ & $\mathrm{MedInc}$\\
$Y$ & $\mathrm{MedHouseVal}$\\
$Z$ & $(\mathrm{Latitude},\mathrm{Longitude},\mathrm{HouseAge})$\\
$X,Y$ scaling & Original units\\
$Z$ centering & $(32.54,-124.35,1)$\\
$Z$ scaling & $(9.41,10.04,51)$\\
Training-sample sizes & $n\in\{500,2000,8000\}$\\
Replications & 30 per $n$\\
Evaluation-sample size & 5,000\\
Main-figure synthetic-sample size & $m=20n$\\
Constrained-regression tuning-sample size & $4{,}000$\\
Development samples used for tuning & $3$ (constrained spline), $1$ (constrained NN)\\
Coefficient-regression tuning-sample size & $8{,}000$ real and $8{,}000$ semisynthetic\\
\bottomrule
\end{tabular}
\caption{California Housing data and sampling settings.}
\label{tab:housing-design-settings}
\end{table}

\subsection{Joint DDPM}\label{app:housing-implementation}

We fit a joint DDPM to $(X,Y,Z)$. Before fitting, each coordinate is standardized using its training-sample mean and standard deviation, and this standardization is inverted after generation. The noise-prediction network is a fully connected neural network with SiLU activations and a sinusoidal embedding of the diffusion time. The DDPM is trained by Gaussian-noise prediction using Adam and a cosine learning-rate schedule, retaining the final iterate.

To generate a synthetic observation, we draw from a standard Gaussian distribution and apply the usual DDPM reverse process using the posterior mean and posterior variance. We omit the final-step noise and do not clip the generated values. \Cref{tab:housing-ddpm-settings} gives the numerical and implementation settings.


We compared three joint-DDPM configurations in a held-out pilot using mean empirical Wasserstein distance between generated and real observations across training sizes and replications.

\begin{table}[!h]
\centering\small
\begin{tabular}{@{}ll@{}}
\toprule
Setting & Value\\
\midrule
Standardization & Training mean and standard deviation; divisor $n$\\
Network dimensions & $37\to128\to128\to128\to5$\\
Hidden activation & SiLU\\
Time embedding & $\{\sin(2\pi f_jt/199),\cos(2\pi f_jt/199)\}_{j=0}^{15}$\\
Embedding frequencies & $f_j=\exp\{j\log(1000)/15\}$\\
Diffusion steps & $200$\\
Variance schedule & Linear, $10^{-4}$ to $0.02$\\
Loss & Gaussian-noise prediction MSE\\
Batch size & $512$\\
Optimizer & Adam\\
Learning rate & $0.002$\\
Weight decay & $0$\\
Updates & $5{,}000$\\
Learning-rate schedule & Cosine decay to $0$\\
Reverse steps & $200$\\
Output clipping & None\\
\bottomrule
\end{tabular}
\caption{Housing joint-DDPM settings.}
\label{tab:housing-ddpm-settings}
\end{table}

\subsection{Conditional generator for Remedy 1}

The conditional accuracy requirement for Remedy 1 concerns the distribution of $(X,Y)$ given $Z$ at covariate values drawn from the fitted marginal distribution of $Z$. We implement this construction by fitting a DDPM for $Z$ and a conditional DDPM for the residuals of $X$ and $Y$ after estimating their conditional means.

We fit the conditional means of $X$ and $Y$ given $Z$ using histogram gradient boosting. We use cross-fitting to obtain residuals, so each residual is computed from a regression fitted without that observation. Independently, we fit the marginal DDPM to the real training covariates. We then fit a conditional DDPM to the two residuals jointly, using the observed real $Z$ as the conditioning variable. Only the residual pair is noised in this conditional model; $Z$ remains fixed. The mean regressions and residual training targets do not depend on the fitted marginal DDPM.

To generate an observation, we draw a new $Z$ from the fitted marginal DDPM, generate the residual pair jointly conditional on that $Z$, undo the residual standardization, and add the conditional means fitted on the full training sample. Both DDPM samplers start from independent standard Gaussian noise. The marginal DDPM clips its clean-vector estimates and final samples to the normalized public covariate range $[0,1]^3$. Tables~\ref{tab:housing-generator-means-settings} and~\ref{tab:housing-conditional-density-settings} give the common fitted-model settings.

\begin{table}[!h]
\centering\small

\begin{tabular}{@{}ll@{}}
\toprule
Setting & Value\\
\midrule
Implementation & scikit-learn \texttt{HistGradientBoostingRegressor}\\
Loss & Squared error\\
Maximum depth & None\\
Bins & $255$\\
Early stopping & Off\\
Cross-fitting folds & $5$\\
Variable settings & Selected separately by response and $n$\\
\bottomrule
\end{tabular}
\caption{Housing conditional-generator mean-regression settings.}
\label{tab:housing-generator-means-settings}
\end{table}

Both DDPMs use the original Gaussian-reference noise predictor plus a learned neural correction. For a standardized noised vector $v_t$, the prediction is
\[
\widehat\varepsilon_\theta(v_t,t,z)
=\sqrt{1-\bar\alpha_t}\,v_t+f_\theta(v_t,t,z),
\]
where $\bar\alpha_t$ is the cumulative noise-schedule coefficient. The vector $v_t$ contains either the three covariates or the two residuals; the marginal DDPM omits the conditioning argument $z$. The correction network has three hidden layers, each with $64$ units and a SiLU activation. The output layer of the correction network is initialized to zero. Training minimizes squared error between the predicted and injected noise. Sampling uses all $200$ reverse steps with the DDPM posterior variance.

\begin{table}[!h]
\centering\small

\begin{tabular}{@{}ll@{}}
\toprule
Setting & Value\\
\midrule
Marginal $Z$ correction network & $35\to64\to64\to64\to3$\\
Conditional residual correction network & $37\to64\to64\to64\to2$\\
Hidden activation & SiLU\\
Time features & $32$ sine and cosine features\\
Time frequencies & $16$ log-spaced values from $1$ to $1{,}000$\\
Diffusion steps & $200$\\
Noise schedule & Cosine, offset $0.008$, maximum $\beta_t=0.999$\\
Loss & Noise-prediction MSE\\
Optimizer & AdamW\\
Learning rate & $0.001$\\
Candidate dropout and weight decay & $(0.1,10^{-3})$, $(0.3,10^{-2})$\\
Maximum updates & $4{,}000$\\
Candidate checkpoints & $500$, $1{,}500$, $4{,}000$ updates\\
Learning-rate schedule & Cosine decay over $4{,}000$ updates\\
Batch size & $512$\\
Gradient-norm bound & $5$\\
Standardization & Training mean and standard deviation; divisor $n$\\
\bottomrule
\end{tabular}
\caption{Housing marginal and conditional DDPM settings. Network input sizes include the time features and, for the residual model, the three conditioning covariates.}
\label{tab:housing-conditional-density-settings}
\end{table}


The construction above requires mean-regression settings at each training size. We select these settings by held-out prediction error, separately for $X$ and $Y$, using the four histogram-gradient-boosting candidates in \Cref{tab:housing-boosting-search}. Each candidate is fitted on $n$ real observations and evaluated on $1{,}000$ validation observations in each of three development splits. Errors are divided by the corresponding training-response variance and averaged over the three splits. We fix the selected settings across the reporting replicates at each $n$. \Cref{tab:housing-mean-selection} gives the selection procedure and the selected candidates.

\begin{table}[!h]
\centering\small

\begin{tabular}{@{}ll@{}}
\toprule
Setting & Value\\
\midrule
Training sizes & $500$, $2{,}000$, $8{,}000$\\
Development splits & $3$\\
Fitting observations per split & $n$\\
Validation observations per split & $1{,}000$\\
Boosting candidates per training size & $4$\\
Selection criterion & Mean standardized validation MSE over splits\\
Response selection & Separate for $X$ and $Y$\\
Selected candidates, $n=500$ & B1 for $X$; B2 for $Y$\\
Selected candidates, $n=2{,}000$ & B2 for both responses\\
Selected candidates, $n=8{,}000$ & B0 for both responses\\
\bottomrule
\end{tabular}
\caption{Housing mean-regression selection settings.}
\label{tab:housing-mean-selection}
\end{table}

\begin{table}[!h]
\centering\small

\begin{tabular}{@{}rlrrrrr@{}}
\toprule
$n$ & Candidate & Leaves & Min. leaf & Penalty & Rate & Trees\\
\midrule
$500$ & B0 & 15 & 20 & 1 & 0.01 & 4000\\
$500$ & B1 & 7 & 50 & 10 & 0.03 & 300\\
$500$ & B2 & 15 & 20 & 3 & 0.03 & 1000\\
$500$ & B3 & 7 & 50 & 10 & 0.03 & 300\\
\midrule
$2{,}000$ & B0 & 15 & 20 & 1 & 0.01 & 4000\\
$2{,}000$ & B1 & 7 & 40 & 3 & 0.03 & 600\\
$2{,}000$ & B2 & 15 & 20 & 3 & 0.03 & 1000\\
$2{,}000$ & B3 & 7 & 50 & 10 & 0.03 & 300\\
\midrule
$8{,}000$ & B0 & 15 & 20 & 1 & 0.01 & 4000\\
$8{,}000$ & B1 & 15 & 20 & 1 & 0.01 & 4000\\
$8{,}000$ & B2 & 15 & 80 & 3 & 0.03 & 1000\\
$8{,}000$ & B3 & 7 & 200 & 10 & 0.03 & 300\\
\bottomrule
\end{tabular}
\caption{Boosting candidates for the housing conditional-generator mean regressions. The penalty is the $\ell_2$ penalty. B1 and B3 coincide at $n=500$, and B0 and B1 coincide at $n=8{,}000$; these duplicate specifications are retained from the original candidate list.}
\label{tab:housing-boosting-search}
\end{table}

The selected mean regressions determine the residual training targets, but they do not select either DDPM. We select the marginal and residual DDPM settings separately at each $n$, using one development split with $n$ fitting observations, $1{,}000$ validation observations, and $1{,}000$ reference observations for calculating $C_T$. For a generated distribution $Q$ and a real observation $v$, the energy score is
\[
\operatorname{ES}(Q,v)
=
\E_{U\sim Q}\|U-v\|_2
-\frac12\E_{U,U'\sim Q}\|U-U'\|_2,
\]
where $U$ and $U'$ are independent draws from $Q$. We estimate the expectations using generated observations and average the resulting scores over the validation observations.

For the marginal DDPM, we minimize the validation energy score comparing generated and real $Z$. For the residual DDPM, we evaluate conditional energy scores using four generated response pairs at each of $512$ validation covariate values, after adding back the fitted means. Response distances are standardized by the training-response standard deviations. Among candidates within $5\%$ of the best conditional energy score, we prefer those whose copying score is at least the real-data control floor and whose recording-tolerance match rate does not exceed the real-data control rate, then select the lowest conditional energy score. \Cref{tab:housing-ddpm-selected-settings} gives the selected settings. Downstream coefficient accuracy is not used to choose the mean regressions, DDPM settings, or checkpoints.

\begin{table}[!h]
\centering\small

\begin{tabular}{@{}rlrrr@{}}
\toprule
$n$ & DDPM & Dropout & Weight decay & Updates\\
\midrule
$500$ & Marginal $Z$ & $0.1$ & $10^{-3}$ & $1{,}500$\\
$500$ & Conditional residual pair & $0.1$ & $10^{-3}$ & $500$\\
\midrule
$2{,}000$ & Marginal $Z$ & $0.1$ & $10^{-3}$ & $4{,}000$\\
$2{,}000$ & Conditional residual pair & $0.1$ & $10^{-3}$ & $4{,}000$\\
\midrule
$8{,}000$ & Marginal $Z$ & $0.3$ & $10^{-2}$ & $500$\\
$8{,}000$ & Conditional residual pair & $0.1$ & $10^{-3}$ & $4{,}000$\\
\bottomrule
\end{tabular}
\caption{Selected housing DDPM settings, fixed across the reporting replicates at each training size.}
\label{tab:housing-ddpm-selected-settings}
\end{table}

\subsection{Coefficient estimation}

For coefficient estimation, we fit the conditional means of $X$ and $Y$ given $Z$ separately using scikit-learn's \texttt{HistGradientBoostingRegressor}. We use five-fold cross-fitting, fitting both conditional means on the other four folds and pooling the resulting out-of-fold residuals. The coefficient is then computed by residual regression as in~\Cref{eq:beta-synthetic}. We use the same procedure for the real training estimate, No remedy, the analysis of Remedy~1, the independent calibration pilot, and the calibrated analysis. Hyperparameters are selected by held-out prediction error on a separate pilot.

\begin{table}[!h]
\centering\small
\begin{tabular}{@{}ll@{}}
\toprule
Setting & Value\\
\midrule
Implementation & \texttt{HistGradientBoostingRegressor}\\
Loss & Squared error\\
Boosting iterations & $4{,}000$\\
Learning rate & $0.01$\\
Maximum leaves & $15$\\
Minimum leaf size & $20$\\
$\ell_2$ penalty & $1$\\
Bins & $255$\\
Early stopping & Off\\
Cross-fitting folds & $5$\\
Target standardization & None\\
\bottomrule
\end{tabular}
\caption{Housing regression settings for coefficient estimation.}
\label{tab:housing-analysis-regression-settings}
\end{table}

\subsection{Calibration for Remedy 2}

We implement Remedy~2 using the calibration procedure in \Cref{sec:calibration} with $b=0$. For each synthetic sample, we draw an independent pilot from the same joint DDPM, with $m_{\rm cal}=m$, and estimate its coefficient using the coefficient-estimation procedure in \Cref{tab:housing-analysis-regression-settings}. The calibration target $\widehat\beta_n$ is the coefficient estimated from the paired real training sample.

We then apply the calibration map to a copy of the No remedy synthetic sample,
\[
Y_i^{\rm cal}
=
Y_i+
(\widehat\beta_n-\widehat\beta^{\rm pilot}_{n,m_{\rm cal}})X_i.
\]
The calibration changes only $Y$. We retain the original $X$, $Z$, observation order, and analysis folds, refit both conditional-mean regressions, and recompute the coefficient using the same coefficient-estimation procedure. We do not clip the calibration adjustment or the calibrated outcomes.

\subsection{Constrained regressions for Remedy 3}

For Remedy~3, we analyze the same unadjusted joint-DDPM sample used for No remedy, with the same five cross-fitting folds. We fit the conditional means of $X$ and $Y$ separately using either constrained spline regressions or constrained NN regressions. Hyperparameters are selected by held-out prediction error, rather than downstream coefficient accuracy, and are fixed before the final experiments. \Cref{app:constrained-selection} gives the selection procedure.

The constrained spline regressions use tensor-product linear splines on $[0,1]^3$. For spline evaluation, each scaled covariate is clipped to $[0,1]$. The fitted coefficients are bounded in absolute value by $40$, and adjacent coefficients along coordinate $j$ differ by at most $L_j/K$. The final Housing settings are given in \Cref{tab:housing-remedy3-spline}.

\begin{table}[!h]
\centering\small
\begin{tabular}{@{}lrrrr@{}}
\toprule
Response & $K$ & $L_1$ & $L_2$ & $L_3$\\
\midrule
$X$ & 8 & 125.015302802 & 104.944252309 & 38.554983862\\
$Y$ & 8 & 70.496629093 & 86.421156493 & 16.663215755\\
\bottomrule
\end{tabular}

\vspace{0.5em}

\begin{tabular}{@{}ll@{}}
\toprule
Setting & Value\\
\midrule
Basis dimension & $(K+1)^3=729$\\
Adjacent-difference bound & $L_j/K$\\
Coefficient bound & $40$\\
Ridge penalty & $10^{-6}$\\
Maximum solver iterations & $100{,}000$\\
\bottomrule
\end{tabular}
\caption{Housing constrained spline settings. The coordinates are latitude, longitude, and house age.}
\label{tab:housing-remedy3-spline}
\end{table}

The constrained NN regressions use separate scalar-output networks for $X$ and $Y$. For network evaluation, each scaled covariate is clipped to $[0,1]$. Each network has four hidden layers with pairwise GroupSort activations. The first-layer weight rows have Euclidean norm at most one, and the weight rows in every subsequent layer, including the output layer, have absolute sum at most one. The network output is multiplied by $L$ and clipped to $[-2B,2B]$, with $B=40$. We use two independent starts in each cross-fitting fold and retain the start with the smaller training MSE. \Cref{tab:housing-remedy3-groupsort} gives the final Housing settings.

\begin{table}[!h]
\centering\small
\begin{tabular}{@{}lll@{}}
\toprule
Setting & $X$ regression & $Y$ regression\\
\midrule
Hidden layers & $4$ & $4$\\
Hidden width & $32$ & $32$\\
$L$ & $256$ & $256$\\
Bias bound & $16$ & $16$\\
Output interval & $[-80,80]$ & $[-80,80]$\\
Optimizer & AdamW & AdamW\\
Learning rate & $0.003$ & $0.003$\\
Weight decay & $0.01$ & $0$\\
Batch size & $1024$ & $1024$\\
Maximum updates & $10{,}750$ & $9{,}250$\\
Automatic stopping & Yes & No\\
Independent starts & $2$ & $2$\\
Gradient clipping & None & None\\
Learning-rate schedule & None & None\\
\bottomrule
\end{tabular}
\caption{Housing constrained NN settings.}
\label{tab:housing-remedy3-groupsort}
\end{table}

For the $X$ regression, training MSE is checked every $250$ updates, and automatic stopping becomes eligible after at least $2{,}000$ updates, stopping after $1{,}500$ updates without an improvement exceeding
\[
\max\{10^{-8},10^{-4}\operatorname{Var}(X)\}.
\]
The $Y$ regression instead uses the fixed update budget in \Cref{tab:housing-remedy3-groupsort}. Within each start, we retain the checkpoint with the smallest training MSE. Predictions from either constrained regression are pooled across the five held-out folds and used in the residual regression~\Cref{eq:beta-regularized}.

\subsection{Calculation of empirical $W_1$ and coefficient MSE}\label{app:housing-evaluation}


We evaluate the joint DDPM by comparing fresh generated observations with the held-out real observations using empirical $W_1$. We repeat the transport comparison three times using 5,000-observation subsets drawn without replacement from the same separate set of 20,000 generated observations and average the resulting distances for each fitted joint DDPM.

For coefficient accuracy, we compare each synthetic-data estimate with $\widehat\beta_n$ from the paired real training sample and report the mean-square difference across replications. Standard errors are computed as described in \Cref{app:experiment-reporting}. \Cref{tab:housing-evaluation-settings} gives the numerical evaluation settings.

\begin{table}[!h]
\centering\small
\begin{tabular}{@{}ll@{}}
\toprule
Setting & Value\\
\midrule
Generated transport sample & $5{,}000$\\
Held-out real sample & $5{,}000$\\
Transport comparisons per fit & $3$\\
Ground distance & $|x-x^\prime|+|y-y^\prime|+\|z-z^\prime\|_2$\\
Empirical weights & Uniform\\
Transport implementation & POT \texttt{ot.emd2}\\
Transport solver & Exact network simplex\\
Maximum solver iterations & $10^7$\\
Coefficient replications & $30$\\
Main-figure synthetic-sample size & $m=20n$\\
\bottomrule
\end{tabular}
\caption{Housing evaluation settings.}
\label{tab:housing-evaluation-settings}
\end{table}

\subsection{Check for overfitting and data memorization}\label{app:housing_memorization}
Because agreement with the real-data coefficient estimate could result from a generator reproducing its training records, we check for overfitting and data memorization using four diagnostics. First, we compare the DDPM's training and test denoising MSE, measured as the mean squared difference between the Gaussian noise added to a record and the network's predicted noise, averaged over diffusion timesteps. Second, we compare the empirical $W_1$ distance from the same generated sample to up to 5,000 training observations and 5,000 held-out real observations. Third, we use the three-sample statistic of \citet{meehan2020non}, which assesses whether generated records lie systematically closer to training records than held-out real records do. Negative scores indicate copying in this comparison. Finally, we count generated records that approximately match a training record: every numeric variable must fall within its specified recording-based tolerance, and every categorical coordinate must match exactly. The tolerances are $0.00005$ for median income in the dataset's recorded income units, $\$0.50$ for median house value, $0.005$ degrees for both latitude and longitude, and $0.5$ years for median house age. We present the results in \Cref{tab:memorization-observed-housing}, which do not indicate major memorization issues.


\begin{table}[!h]
\centering\small
\renewcommand{\arraystretch}{1.15}
\begin{tabular}{|r|rr|rr|r|r|}
\hline
\multicolumn{7}{|c|}{Joint DDPM}\\
\hline
$n$ & \multicolumn{2}{c|}{Denoising MSE} & \multicolumn{2}{c|}{Empirical $W_1$} & $C_T$ & Tolerance matches\\
\cline{2-5}
 & Training & Test & Training & Test & & \\
\hline
500 & 0.4396 & 0.4612 & 0.4378 & 0.3796 & 0.716 & $0/600{,}000$\\
2000 & 0.4467 & 0.4512 & 0.3438 & 0.3334 & 5.001 & $0/600{,}000$\\
8000 & 0.4483 & 0.4492 & 0.3092 & 0.3216 & 8.400 & $0/600{,}000$\\
\hline
\multicolumn{7}{|c|}{Remedy 1: boosted residual conditional DDPM}\\
\hline
$n$ & \multicolumn{2}{c|}{Denoising MSE} & \multicolumn{2}{c|}{Empirical $W_1$} & $C_T$ & Tolerance matches\\
\cline{2-5}
 & Training & Test & Training & Test & & \\
\hline
500 & 0.4492 & 0.4473 & 0.7713 & 0.6969 & 8.822 & $0/600{,}000$\\
2000 & 0.4352 & 0.4325 & 0.6816 & 0.6512 & 9.049 & $0/600{,}000$\\
8000 & 0.4342 & 0.4304 & 0.6023 & 0.5979 & 14.582 & $0/600{,}000$\\
\hline
\end{tabular}
\caption{Housing DDPM overfitting and memorization diagnostics.}
\label{tab:memorization-observed-housing}
\end{table}

\section{Additional details for the NHANES experiments}\label{app:nhanes}

This appendix provides the implementation details for the NHANES experiments in \Cref{sec:nhanes}. We describe the sampling and preprocessing, the joint DDPM and conditional generators, the coefficient-estimation and calibration procedures, the constrained spline and constrained NN regressions used for Remedy~3, and the evaluation procedure.

\subsection{Data and sampling}\label{app:nhanes-data}

We use the NHANES 2007--2018 survey cycles, with the cohort construction, variables, and scaling given in \Cref{tab:nhanes-design-settings}. We merge the required files within survey cycle using \texttt{SEQN}, combine the cycles, and retain adults satisfying the analysis restrictions. Within each replication, the training samples are nested across training-sample sizes and use the same participants for both outcomes. The evaluation sample is excluded from the training pool and is reused across training sizes and methods. A separate development sample is reserved for scaling and initial hyperparameter selection. For Remedy~1, the development sample is expanded to include 6,000 additional participants from the training pool.

For consistency across comparisons, No remedy, Remedy 2, and Remedy 3 use the same joint-DDPM sample; Remedy 2 modifies the outcomes in that sample. Remedy 1 uses a separate conditional generator fitted to the same real training sample.

\begin{table}[!h]
\centering\small
\begin{tabularx}{\linewidth}{@{}p{0.32\linewidth}>{\raggedright\arraybackslash}X@{}}
\toprule
Setting & Value\\
\midrule
Final cohort size & 16,412\\
Cohort restrictions & Age $\geq20$; BMI in $[18.5,35)$; reported pregnancy excluded; complete analysis variables\\
$X$ & BMI, waist circumference\\
$Y$ & HDL cholesterol, systolic blood pressure\\
$Z$ & Age, sex, race/ethnicity, poverty-income ratio, physical activity, smoking, alcohol consumption, survey cycle\\
$X,Y$ scaling & Development-sample mean and standard deviation\\
Continuous $Z$ scaling & Development-sample minimum and range to $[0,1]$\\
Categorical $Z$ scaling & None\\
Training-sample sizes & $n\in\{500,2000,8000\}$\\
Replications & 30 per $n$\\
Evaluation-sample size & 4,000\\
Synthetic-sample size & $m=20n$\\
Original development-sample size & 4,000\\
Joint-DDPM development splits, $n=500,2000$ & 3\\
Joint-DDPM development splits, $n=8000$ & 2\\
\bottomrule
\end{tabularx}
\caption{NHANES data and sampling settings.}
\label{tab:nhanes-design-settings}
\end{table}

\subsection{Joint DDPM}\label{app:nhanes-implementation}

For each outcome, we fit a joint DDPM to $(X,Y,Z)$. Before fitting, each coordinate is standardized using its training-sample mean and standard deviation, and this standardization is inverted after generation. The noise-prediction network is a fully connected neural network with SiLU activations and a sinusoidal embedding of the diffusion time. The DDPM is trained by Gaussian-noise prediction using Adam and a cosine learning-rate schedule, retaining the final iterate.

To generate a synthetic observation, we draw from a standard Gaussian distribution and apply the usual DDPM reverse process using the posterior mean and posterior variance. After inverting the training standardization, continuous covariates are clipped to their scaled support and each categorical indicator group is projected to the nearest valid encoding. The predictors and outcome are not clipped. \Cref{tab:nhanes-ddpm-settings} gives the numerical settings.


DDPM hyperparameters were selected using validation denoising MSE, the copying statistic $C_T$, and validation $W_1$ for $n=500,2000$, and held-out energy score between generated and real observations for $n=8000$. Selection was based only on distributional accuracy at this generation step, not on the downstream coefficient estimates. The selected hyperparameters were then fixed for the final experiments.

\begin{table}[!h]
\centering\small
\begin{tabular}{@{}ll@{}}
\toprule
Setting & Value\\
\midrule
Standardization & Training mean and standard deviation; divisor $n$\\
Network dimensions & $53\to128\to128\to128\to21$\\
Hidden activation & SiLU\\
Dropout, $n=500$ & $0.175$\\
Dropout, $n=2000$ & $0.05$\\
Dropout, $n=8000$ & $0$\\
Time embedding & $\{\sin(2\pi f_jt/199),\cos(2\pi f_jt/199)\}_{j=0}^{15}$\\
Embedding frequencies & $f_j=\exp\{j\log(1000)/15\}$\\
Diffusion steps & $200$\\
Variance schedule & Linear, $10^{-4}$ to $0.02$\\
Loss & Gaussian-noise prediction MSE\\
Batch size & $512$\\
Optimizer & Adam\\
Learning rate & $0.002$\\
Weight decay & $0$\\
Updates, $n=500,2000$ & $40{,}000$\\
Updates, $n=8000$ & $20{,}000$\\
Learning-rate schedule & Cosine decay to $0$\\
Reverse steps & $200$\\
Continuous $Z$ clipping & $[0,1]$\\
Categorical $Z$ decoding & Nearest valid indicator encoding\\
$X,Y$ clipping & None\\
\bottomrule
\end{tabular}
\caption{NHANES joint-DDPM settings.}
\label{tab:nhanes-ddpm-settings}
\end{table}

\subsection{Conditional generator for Remedy 1}

We construct the conditional generator in two stages. First, we fit the conditional means of BMI, waist circumference, and the outcome given $Z$ using histogram gradient boosting. We use cross-fitting to obtain residuals, so each residual is computed from a regression fitted without that observation. Second, we fit a marginal DDPM to $Z$ and a conditional DDPM to the three residuals jointly given $Z$.

To generate an observation, we sample $Z$ from the fitted DDPM, generate the three residuals jointly conditional on $Z$, undo the DDPM standardization and, where applicable, the whitening transformation, and add the conditional means fitted on the full training sample. Tables~\ref{tab:nhanes-generator-means-settings} and~\ref{tab:nhanes-conditional-density-settings} give the fitted-model settings.


\begin{table}[!h]
\centering\small
\begin{tabular}{@{}ll@{}}
\toprule
Setting & Value\\
\midrule
Implementation & scikit-learn \texttt{HistGradientBoostingRegressor}\\
Loss & Squared error\\
Boosting iterations & $300$\\
Learning rate & $0.03$\\
Maximum depth & None\\
Bins & $255$\\
Early stopping & Off\\
Cross-fitting folds & $5$\\
Variable settings & See \Cref{tab:nhanes-boosting-search}\\
\bottomrule
\end{tabular}
\caption{NHANES conditional-generator mean-regression settings.}
\label{tab:nhanes-generator-means-settings}
\end{table}


\begin{table}[!h]
\centering\small
\begin{tabular}{@{}ll@{}}
\toprule
Setting & Value\\
\midrule
Marginal $Z$ network & $50\to64\to64\to64\to18$\\
Residual network & $53\to64\to64\to64\to3$\\
Inputs & $32$ time features; residual network also receives $18$ clean $Z$ coordinates\\
Predictor & $\sqrt{1-\bar\alpha_t}\,v_t+f_\theta(v_t,t,z)$\\
Hidden activation & SiLU with dropout\\
Time embedding & $16$ log-spaced sine/cosine frequencies from $1$ to $1{,}000$\\
Diffusion steps & $200$\\
Variance schedule & Cosine, offset $0.008$, maximum per-step variance $0.999$\\
Loss & Gaussian-noise prediction MSE\\
Optimizer & AdamW\\
Learning rate & $0.001$\\
Learning-rate schedule & $4{,}000$-update cosine decay\\
Batch size & $512$\\
Gradient-norm bound & $5$\\
Standardization & Training mean and standard deviation; divisor $n$\\
Sampling & $200$ reverse steps, fixed-small posterior variance, no final-step noise\\
Variable settings & See \Cref{tab:nhanes-factor-search}\\
\bottomrule
\end{tabular}
\caption{NHANES conditional-generator DDPM settings.}
\label{tab:nhanes-conditional-density-settings}
\end{table}


Mean-regression hyperparameters were selected using held-out prediction error for the mean-regression step, rather than downstream coefficient accuracy. We compared four histogram gradient-boosting specifications. Within each of three development splits, $n$ observations were used for fitting and $1{,}000$ for validation. Validation MSE was divided by the corresponding training-response variance and averaged across the three development splits. Candidate B3 was selected for BMI, waist circumference, and both outcomes at $n\in\{500,2000\}$; at $n=8000$, B0 was selected for BMI and B3 for waist circumference and both outcomes.


Conditional-generator hyperparameters were selected using held-out energy scores. Within each development split, we obtained five-fold residuals on the $n$ fitting observations and fitted the conditional DDPM to the three residuals jointly. The conditional means used to form residuals for the 1,000 validation observations were fitted on all $n$ fitting observations. Validation energy scores were used across the two development splits, with copying and approximate-match checks for the conditional DDPM. The final specifications were selected in part using two pilot replications excluded from the reported comparisons. The selected specifications were then fixed for all final conditional generators. \Cref{tab:nhanes-conditional-selection} gives the selection procedure, and Tables~\ref{tab:nhanes-boosting-search} and~\ref{tab:nhanes-factor-search} give the candidate and selected settings.


\begin{table}[!h]
\centering\small
\begin{tabular}{@{}ll@{}}
\toprule
Setting & Value\\
\midrule
Development pool & $10{,}000$\\
Construction / reporting-training participants & $4{,}000$ / $6{,}000$\\
Mean-regression development splits & $3$\\
Initial DDPM development splits & $2$\\
Fitting observations per split & $n$\\
Validation observations per split & $1{,}000$\\
Additional real copying reference & $1{,}000$\\
Mean-regression candidates & $4$\\
Mean-regression selection criterion & Standardized validation MSE\\
Marginal-DDPM selection criterion & Validation energy score\\
Residual-DDPM selection criterion & Conditional energy with copying and approximate-match checks\\
Later revision pilot & Replications $1,2$\\
Reporting replications & $3$--$32$\\
\bottomrule
\end{tabular}
\caption{NHANES conditional-generator selection settings.}
\label{tab:nhanes-conditional-selection}
\end{table}


\begin{table}[!h]
\centering\small
\begin{tabular}{@{}rllllll@{}}
\toprule
$n$ & Candidate & Rate & Iterations & Leaves & Min. leaf & $\ell_2$\\
\midrule
$500,2000$ & B0 & $0.03$ & $300$ & $15$ & $50$ & $1$\\
$500,2000$ & B1 & $0.02$ & $100$ & $3$ & $100$ & $100$\\
$500,2000$ & B2 & $0.03$ & $600$ & $15$ & $50$ & $3$\\
$500,2000$ & B3 & $0.03$ & $300$ & $7$ & $50$ & $10$\\
$8000$ & B0 & $0.03$ & $300$ & $15$ & $50$ & $1$\\
$8000$ & B1 & $0.03$ & $300$ & $15$ & $50$ & $1$\\
$8000$ & B2 & $0.03$ & $600$ & $15$ & $80$ & $3$\\
$8000$ & B3 & $0.03$ & $300$ & $7$ & $200$ & $10$\\
\bottomrule
\end{tabular}
\caption{Boosting candidates for the NHANES conditional-generator mean regressions.}
\label{tab:nhanes-boosting-search}
\end{table}


\begin{table}[!h]
\centering\small
\begin{tabular}{@{}lrlll@{}}
\toprule
Outcome & $n$ & Marginal $Z$ & Residual triple & Whitening\\
\midrule
HDL & $500$ & $(0.1,0.001,500)$ & $(0.5,0.1,500)$ & Yes\\
SBP & $500$ & $(0.1,0.001,500)$ & $(0.5,0.1,250)$ & Yes\\
HDL & $2000$ & $(0.3,0.01,500)$ & $(0.1,0.001,3000)$ & No\\
SBP & $2000$ & $(0.3,0.01,500)$ & $(0.1,0.001,2000)$ & No\\
HDL & $8000$ & $(0.1,0.001,4000)$ & $(0.1,0.001,4000)$ & Yes\\
SBP & $8000$ & $(0.1,0.001,4000)$ & $(0.1,0.001,4000)$ & No\\
\bottomrule
\end{tabular}
\caption{Selected NHANES conditional-generator DDPM settings. Each tuple gives dropout, AdamW weight decay, and selected update; whitening applies only to the residual triple.}
\label{tab:nhanes-factor-search}
\end{table}


\subsection{Coefficient estimation}

For coefficient estimation, we fit the conditional means of BMI, waist circumference, and the outcome given $Z$ separately using scikit-learn's \texttt{HistGradientBoostingRegressor}. We use five-fold cross-fitting, fitting all three conditional means on the other four folds and pooling the resulting out-of-fold residuals. The coefficient vector is then computed by regressing the outcome residuals on the two predictor residuals, using the vector analogue of~\Cref{eq:beta-synthetic}. We use the same procedure for the real training estimate, No remedy, the analysis of Remedy~1, the independent calibration pilot, and the calibrated analysis. Hyperparameters are selected by held-out prediction error rather than downstream coefficient accuracy and are then fixed for the final experiments.

\begin{table}[!h]
\centering\small
\begin{tabular}{@{}ll@{}}
\toprule
Setting & Value\\
\midrule
Implementation & \texttt{HistGradientBoostingRegressor}\\
Loss & Squared error\\
Boosting iterations & $300$\\
Learning rate & $0.03$\\
Maximum leaves & $15$\\
Minimum leaf size & $50$\\
$\ell_2$ penalty & $1$\\
Bins & $255$\\
Early stopping & Off\\
Cross-fitting folds & $5$\\
Target standardization & None beyond the scaling in \Cref{tab:nhanes-design-settings}\\
\bottomrule
\end{tabular}
\caption{NHANES regression settings for coefficient estimation.}
\label{tab:nhanes-analysis-regression-settings}
\end{table}

Systolic blood pressure is the mean of the available positive values of \texttt{BPXSY1}, \texttt{BPXSY2}, and \texttt{BPXSY3}, requiring at least one valid reading. Smoking is coded as never, former, or current smoking from \texttt{SMQ020} and \texttt{SMQ040}. Physical activity is the logarithm of one plus leisure MET-hours per week, constructed from the vigorous- and moderate-activity questionnaire items. Alcohol consumption is represented by a drinking-frequency category and alcohol quantity, using the corresponding NHANES questionnaire items for each survey cycle. Sex, race/ethnicity, smoking, alcohol-frequency category, and survey cycle are represented by indicator variables with the first level omitted, giving four continuous and fourteen indicator coordinates in $Z$.

\subsection{Calibration for Remedy 2}

We implement Remedy~2 using the calibration procedure in \Cref{sec:calibration} with $b=0$. For each synthetic sample, we draw an independent pilot from the same joint DDPM, with $m_{\rm cal}=m$, and estimate its coefficient vector using the coefficient-estimation procedure in \Cref{tab:nhanes-analysis-regression-settings}. The calibration target $\widehat\beta_n$ is the coefficient vector estimated from the paired real training sample.

We then apply the calibration map to a copy of the No remedy synthetic sample,
\[
Y_i^{\rm cal}
=
Y_i+
\left(
\widehat\beta_n
-
\widehat\beta^{\rm pilot}_{n,m_{\rm cal}}
\right)^\top
X_i.
\]
The calibration changes only $Y$. We retain the original $X$, $Z$, observation order, analysis folds, and predictor conditional-mean predictions, refit the outcome regression, and recompute the coefficient vector using the same coefficient-estimation procedure. We do not clip the calibration adjustment or the calibrated outcomes.

\subsection{Constrained regressions for Remedy 3}

For Remedy~3, we analyze the same unadjusted joint-DDPM sample used for No remedy, with the same five cross-fitting folds. We fit the conditional means of BMI, waist circumference, and the outcome separately using either constrained spline regressions or constrained NN regressions. Hyperparameters are selected by held-out prediction error, rather than downstream coefficient accuracy, and are fixed before the final experiments. \Cref{app:constrained-selection} gives the selection procedure.

The constrained spline regressions use linear hat splines for the four continuous covariates, including their four main effects and all six pairwise interactions, together with main effects for the categorical indicators. No interactions involving categorical indicators are included. The fitted coefficients are bounded in absolute value by $2.5$, and adjacent coefficients involving continuous coordinate $j$ differ by at most $L_j/(4K)$. The final NHANES settings are given in \Cref{tab:nhanes-remedy3-spline}.

\begin{table}[!h]
\centering\small
\begin{tabular}{@{}lrrrrr@{}}
\toprule
Target & $K$ & $L_1$ & $L_2$ & $L_3$ & $L_4$\\
\midrule
BMI & 2 & 13.179706806 & 11.369938781 & 8.086344700 & 6.196140866\\
Waist circumference & 2 & 15.128270004 & 12.923713681 & 5.016645813 & 9.030988324\\
HDL cholesterol & 2 & 12.220752610 & 7.918387809 & 6.833519178 & 11.436289398\\
Systolic blood pressure & 2 & 57.261919974 & 74.775367602 & 34.110211227 & 21.153566671\\
\bottomrule
\end{tabular}

\vspace{0.5em}

\begin{tabular}{@{}ll@{}}
\toprule
Setting & Value\\
\midrule
Basis dimension & $81$\\
Adjacent-difference bound & $L_j/(4K)$\\
Coefficient bound & $2.5$\\
Ridge penalty & $10^{-6}$\\
Maximum solver iterations & $10{,}000$\\
\bottomrule
\end{tabular}
\caption{NHANES constrained spline settings. The continuous coordinates are age, poverty-income ratio, alcohol quantity, and log leisure MET-hours.}
\label{tab:nhanes-remedy3-spline}
\end{table}

The constrained NN regressions use separate scalar-output networks for BMI, waist circumference, and the outcome. Each network uses pairwise GroupSort activations. The first-layer weight rows have Euclidean norm at most one, and the weight rows in every subsequent layer, including the output layer, have absolute sum at most one. The network output is multiplied by $L$ and clipped to $[-2B,2B]$, with $B=40$. We use two independent starts in each cross-fitting fold and retain the start with the smaller training MSE. \Cref{tab:nhanes-remedy3-groupsort} gives the final NHANES settings.

\begin{table}[!h]
\centering\small
\begin{tabular}{@{}lcccc@{}}
\toprule
Setting & BMI & Waist & HDL & Systolic BP\\
\midrule
Hidden layers & $4$ & $4$ & $2$ & $4$\\
Hidden width & $64$ & $64$ & $64$ & $32$\\
$L$ & $4$ & $4$ & $4$ & $4$\\
Bias bound & $32$ & $32$ & $32$ & $16$\\
Output interval & $[-80,80]$ & $[-80,80]$ & $[-80,80]$ & $[-80,80]$\\
Optimizer & AdamW & AdamW & AdamW & AdamW\\
Learning rate & $0.001$ & $0.001$ & $0.003$ & $0.003$\\
Weight decay & $10^{-4}$ & $0$ & $0$ & $0$\\
Batch size & $1024$ & $1024$ & $1024$ & $1024$\\
Maximum updates & $11{,}750$ & $8{,}625$ & $2{,}750$ & $1{,}375$\\
Automatic stopping & Yes & Yes & Yes & Yes\\
Independent starts & $2$ & $2$ & $2$ & $2$\\
Gradient clipping & None & None & None & None\\
Learning-rate schedule & None & None & None & None\\
\bottomrule
\end{tabular}
\caption{NHANES constrained NN settings.}
\label{tab:nhanes-remedy3-groupsort}

\end{table}

Training MSE is checked at initialization, every $250$ updates, and at the final update. Automatic stopping occurs after at least $2{,}000$ updates if there have been $1{,}500$ updates without an improvement exceeding
\[
\max\{10^{-8},10^{-4}\operatorname{Var}(V)\},
\]
where $V$ is the regression target. The update budgets in \Cref{tab:nhanes-remedy3-groupsort} remain upper limits, so a fit whose budget is below $2{,}000$ updates ends before the stopping rule can trigger. Within each start, we retain the checkpoint with the smallest training MSE, and among the two starts we retain the start with the smaller training MSE. Predictions from either constrained regression are pooled across the five held-out folds and used in the vector residual regression corresponding to~\Cref{eq:beta-regularized}.


\subsection{Calculation of empirical $W_1$ and coefficient MSE}\label{app:nhanes-evaluation}

We evaluate the joint DDPM by comparing fresh generated observations with the held-out real observations using empirical $W_1$. We repeat the transport comparison with subsets drawn without replacement from the same 20,000 generated observations and average the resulting distances for each fitted joint DDPM.


For coefficient accuracy, we compare each synthetic-data coefficient vector with $\widehat\beta_n$ from the paired real training sample and report the mean square difference across replications and both coefficient coordinates. Standard errors are computed as described in \Cref{app:experiment-reporting}. \Cref{tab:nhanes-evaluation-settings} gives the numerical evaluation settings.

\begin{table}[!h]
\centering\small
\begin{tabular}{@{}ll@{}}
\toprule
Setting & Value\\
\midrule
Generated transport sample & $4{,}000$\\
Held-out real sample & $4{,}000$\\
Transport comparisons per fit & $3$\\
Ground distance & $\|x-x^\prime\|_2+|y-y^\prime|+\|z-z^\prime\|_2$\\
Empirical weights & Uniform\\
Transport implementation & POT \texttt{ot.emd2}\\
Transport solver & Exact network simplex\\
Maximum solver iterations & $10^7$\\
Coefficient replications & $30$\\
Main-figure synthetic-sample size & $m=20n$\\
\bottomrule
\end{tabular}
\caption{NHANES empirical $W_1$ and coefficient MSE settings.}
\label{tab:nhanes-evaluation-settings}
\end{table}

\subsection{Check for overfitting and data memorization}\label{app:nhanes-memorization}
Because agreement with the real-data coefficient estimate could result from a generator reproducing its training records, we check for overfitting and data memorization using four diagnostics. First, we compare the DDPM's training and test denoising MSE, measured as the mean squared difference between the Gaussian noise added to a record and the network's predicted noise, averaged over diffusion timesteps. For the conditional generators, we compare training and test denoising MSE for the three residuals jointly, conditional on $Z$. Second, we compare the empirical $W_1$ distance from the same generated sample to training and held-out real samples. Third, we use the three-sample statistic of \citet{meehan2020non}, which assesses whether generated records lie systematically closer to training records than held-out real records do. Negative scores indicate copying in this comparison. Finally, we count generated records that approximately match a training record: every numeric variable must fall within its specified recording-based tolerance, and every categorical coordinate must match exactly. The tolerances are $0.005\,\mathrm{kg/m^2}$ for BMI in 2007--2010 and $0.05\,\mathrm{kg/m^2}$ in 2011--2018, $0.05$ cm for waist circumference, $0.5$ mg/dL for HDL cholesterol, $1/6$ mmHg for mean systolic blood pressure, $0.5$ years for age, $0.005$ for the poverty-income ratio, $0.5$ drinks for alcohol quantity, and $2$ MET-minutes per week for leisure physical activity. We present the results in \Cref{tab:memorization-observed-nhanes}. The conditional generators retain training--test loss gaps so we do not interpret these diagnostics as establishing the absence of memorization.

\begin{table}[!h]
\centering
\renewcommand{\arraystretch}{1.15}
\begin{tabular}{|r|rr|rr|r|r|}
\hline
\multicolumn{7}{|c|}{\textbf{Joint DDPM}}\\
\hline
$n$ & \multicolumn{2}{c|}{Denoising MSE}
& \multicolumn{2}{c|}{Empirical $W_1$}
& $C_T$ & Approximate matches\\
\cline{2-5}
 & Training & Test & Training & Test & & \\
\hline
\multicolumn{7}{|c|}{NHANES: HDL cholesterol}\\
\hline
500 & 0.3061 & 0.3197 & 1.9539 & 1.6340 & 0.273 & $0/600{,}000$\\
2000 & 0.2693 & 0.2740 & 1.6540 & 1.5735 & 1.124 & $0/600{,}000$\\
8000 & 0.2623 & 0.2641 & 1.5416 & 1.5532 & 0.918 & $0/600{,}000$\\
\hline
\multicolumn{7}{|c|}{NHANES: Systolic blood pressure}\\
\hline
500 & 0.3066 & 0.3193 & 1.9565 & 1.6322 & 0.384 & $0/600{,}000$\\
2000 & 0.2693 & 0.2738 & 1.6486 & 1.5689 & 1.107 & $0/600{,}000$\\
8000 & 0.2625 & 0.2641 & 1.5369 & 1.5496 & 1.080 & $0/600{,}000$\\
\hline
\multicolumn{7}{|c|}{\textbf{Conditional generator (Remedy 1)}}\\
\hline
$n$ & \multicolumn{2}{c|}{Denoising MSE}
& \multicolumn{2}{c|}{Empirical $W_1$}
& $C_T$ & Approximate matches\\
\cline{2-5}
 & Training & Test & Training & Test & & \\
\hline
\multicolumn{7}{|c|}{NHANES: HDL cholesterol}\\
\hline
500 & 0.4880 & 0.4950 & 2.0315 & 1.7091 & 0.723 & $0/600{,}000$\\
2000 & 0.4180 & 0.4300 & 1.6983 & 1.6207 & 4.296 & $0/600{,}000$\\
8000 & 0.4808 & 0.4847 & 1.5760 & 1.5828 & 3.789 & $0/600{,}000$\\
\hline
\multicolumn{7}{|c|}{NHANES: Systolic blood pressure}\\
\hline
500 & 0.4914 & 0.4946 & 2.0425 & 1.7253 & 1.128 & $0/600{,}000$\\
2000 & 0.4229 & 0.4320 & 1.7036 & 1.6275 & 4.462 & $0/600{,}000$\\
8000 & 0.4272 & 0.4285 & 1.5672 & 1.5742 & 3.851 & $0/600{,}000$\\
\hline
\end{tabular}
\caption{NHANES overfitting and memorization diagnostics for the joint DDPMs and conditional generators. MSE, empirical $W_1$, and $C_T$ are averaged over 30 fitted models at each training size $n$. Each $W_1$ comparison uses 4,000 generated observations and either $\min(n,4{,}000)$ training observations or 4,000 held-out observations. Approximate-match counts pool 600,000 generated records per row. The two panels measure different prediction tasks, so their MSE levels are not directly comparable.}
\label{tab:memorization-observed-nhanes}
\end{table}



\section{Selection of constrained-regression settings and standard errors}
\label{app:constrained-selection}

This section gives the procedures shared by the California Housing and NHANES experiments for selecting the constrained-regression settings and calculating the reported Monte Carlo summaries. The final experiment-specific regression settings are given in their respective appendices.

\subsection{Selection of constrained spline and constrained NN hyperparameters}

The constrained spline and constrained NN settings were selected using only real development data. Selection minimized held-out prediction MSE separately for each response; downstream coefficient estimates were not used. After selection, the settings were fixed across all final training-sample sizes, synthetic-sample sizes, replications, and cross-fitting folds. The regressions themselves were refitted within each final cross-fitting fold using these fixed settings.

For the constrained splines, we selected both the number of spline intervals and a multiplier applied to coordinatewise slope bounds estimated from the development data. To obtain the slope bounds, we first fit boosted conditional-mean regressions to the real development observations. For Housing, each scaled covariate was then varied over a uniform grid while the other covariates were held at combinations of representative quantiles. For NHANES, we instead began from representative observed rows, so the categorical indicators remained valid, and varied one continuous covariate at a time. For response $V$ and continuous coordinate $j$, the resulting development-sample bound was
\[
\widehat L_j(V)
=
\begin{cases}
2\displaystyle\max
\frac{|\Delta\widehat E(V\mid Z)|}{|\Delta Z_j|},
& \text{Housing},\\[10pt]
\displaystyle\max\!\left\{
1,\,
2\max
\frac{|\Delta\widehat E(V\mid Z)|}{|\Delta Z_j|}
\right\},
& \text{NHANES}.
\end{cases}
\]
Each spline candidate multiplied these bounds by its candidate multiplier. After selecting the candidate by validation MSE, we fixed the final slope vector to the coordinatewise median of the corresponding multiplied development-sample bounds. The final spline settings and slope vectors are reported in the Housing and NHANES experiment appendices.

The constrained NN settings were also selected by held-out prediction MSE before coefficient evaluation. An initial development search selected a network architecture for each response. A second development search held that architecture fixed and compared the Lipschitz bound, learning rate, and weight decay. Candidates were screened before the finalists were compared using two independent starts on the same development partition, and the training duration was fixed from the selected development fits. The final constrained NN settings reported in the Housing and NHANES experiment appendices were then used in the completed coefficient experiment without further tuning.

\begin{table}[!h]
\centering\small
\begin{tabular}{@{}ll@{}}
\toprule
Setting & Value\\
\midrule
Constrained spline development splits per reserve & $2$\\
Housing constrained spline development reserves & $3$\\
Constrained NN development splits & $1$\\
Constrained spline fitting observations per split & $3{,}000$\\
Constrained spline validation observations per split & $1{,}000$\\
Constrained spline intervals $K$ & $\{2,4,8\}$\\
Constrained spline bound multipliers & $\{0.5,1,2,4\}$\\
Slope-grid points & $31$\\
Housing representative quantiles & $\{0.25,0.50,0.75\}$\\
Housing slope-bound boosting iterations & $300$\\
Housing slope-bound learning rate & $0.05$\\
Housing slope-bound maximum leaves & $31$\\
Housing slope-bound minimum leaf size & $20$\\
Housing slope-bound $\ell_2$ penalty & $10^{-4}$\\
NHANES representative rows & $3$\\
Constrained NN fitting observations & $2{,}400$\\
Constrained NN stopping observations & $600$\\
Constrained NN validation observations & $1{,}000$\\
Constrained NN independent starts & $2$\\
Constrained NN initial hidden-layer candidates & $\{2,4\}$\\
Constrained NN initial hidden-width candidates & $\{32,64\}$\\
Constrained NN initial $L$ candidates & $\{4,16,64\}$\\
Constrained NN learning rates & $\{0.0003,0.001,0.003\}$\\
Constrained NN weight decays & $\{0,10^{-6},10^{-4},10^{-2}\}$\\
Housing constrained NN $L$ candidates & $\{16,64,256\}$\\
NHANES constrained NN $L$ candidates & $\{1,4,16\}$\\
\bottomrule
\end{tabular}
\caption{Development settings used to select the constrained regressions.}
\label{tab:constrained-selection-settings}
\end{table}

\subsection{Calculation of Standard Errors}\label{app:experiment-reporting}

For replication $r$, let $e_r$ denote the synthetic coefficient estimate minus the paired real training-sample estimate. For Housing, define
\[
q_r=e_r^2,
\]
and for NHANES, with its two coefficient coordinates, define
\[
q_r
=
\frac{e_{r,1}^2+e_{r,2}^2}{2}.
\]
The reported coefficient MSE is
\[
D
=
\frac{1}{R}\sum_{r=1}^R q_r.
\]
For the final coefficient summaries, the standard error of $D$ is
\[
\frac{1}{\sqrt R}
\left\{
\frac{1}{R-1}
\sum_{r=1}^R
(q_r-D)^2
\right\}^{1/2}.
\]


For empirical $W_1$, we first average the repeated transport comparisons for each fitted joint DDPM. We then report the mean of these averages across replications and its standard error, calculated as their sample standard deviation divided by $\sqrt R$.

\end{document}